\pdfoutput=1
\documentclass[10pt]{aart}

\usepackage{arxiv-setting}
\usepackage{booktabs,needspace}
\usepackage{authblk}   % numbered authors and \affil
\counterwithin{table}{section}   % like the figures
\hypersetup{
 bookmarksdepth=2,
 pdftitle={Which Noise Levels Matter in Diffusion on Discrete Data? Learning and Sampling via Log-Sobolev Inequalities},
 pdfauthor={Yi Han and Hai-Xiao Wang},
 pdfsubject={Log-Sobolev inequalities and score errors for diffusion models on discrete data},
 pdfkeywords={diffusion models, score matching, discrete data, log-Sobolev inequality}
}

\renewcommand{\KL}{\operatorname{KL}}
\renewcommand{\Var}{\operatorname{Var}}
\renewcommand{\Cov}{\operatorname{Cov}}
\DeclareMathOperator{\TV}{TV}
\DeclareMathOperator{\Ent}{Ent}
\DeclareMathOperator{\Law}{Law}
\DeclareMathOperator{\osc}{osc}
\DeclareMathOperator{\arctanh}{arctanh}
\DeclareMathOperator{\arcsinh}{arcsinh}
\newcommand{\chisq}{\chi^2}                 % chi-square divergence
\newcommand{\bigO}{\mathrm{O}}
\newcommand{\smallO}{\mathrm{o}}
\newcommand{\err}{\gL_{\mathrm{SM}}}
\newcommand{\errf}{\gL_{\mathrm{SE}}}
\newcommand{\errsg}{\widehat{\gL}_{\mathrm{SM}}}
\newcommand{\errs}{\widehat{\gL}_{\mathrm{SE}}}
\newcommand{\psid}{\psi}                    % psi(u|v)=u log(u/v)-u+v
\newcommand{\Cgrad}{C}                      % log-Sobolev constant
\newcommand{\CgradP}{C_{\mathrm{P}}}        % Poincare constant
\newcommand{\Cmod}{C_{\mathrm{MLS}}}        % modified log-Sobolev constant
\newcommand{\CAT}{C_{\mathrm{AT}}}          % approximate tensorization
\newcommand{\Cst}{C_{\star}}                % the bound in the lower bounds for samplers
\newcommand{\Ppath}{\mathsf P}             % path law of the true reverse process
\newcommand{\Qpath}{\mathsf Q}             % path law of the learned reverse process
\newcommand{\Cbar}{\bar C}                  % max(2 \CgradP(\mu), 1)
\newcommand{\kk}{\kappa_{\sA}}              % log-Sobolev constant of one letter
\newcommand{\CLS}{C_{\mathrm{LS}}}          % log-Sobolev constant
\newcommand{\CP}{C_{\mathrm{P}}}            % Poincare constant
\newcommand{\Abd}{A}                        % the bound on \CLS(q_\sigma)
\newcommand{\En}{\gE}                       % energy
\newcommand{\EnM}{\gF}                      % energy of the modified inequality
\newcommand{\glo}{\alpha}                   % lower end, Gaussian levels
\newcommand{\ghi}{\beta}                    % upper end, Gaussian levels
\newcommand{\tlo}{\tau}                     % lower end, times of uniform noise
\newcommand{\thi}{T}                        % upper end, times of uniform noise
\newcommand{\price}{\Lambda}                % price of a band
\newcommand{\Rmax}{R}                       % largest distance between two letters
\newcommand{\Rmin}{R_{\min}}                % smallest distance between two letters
\newcommand{\Thf}{\Theta}                   % the function in the Poincare constant of q_\sigma
\newcommand{\gen}{\mathsf{L}}               % generator
\newcommand{\cexp}{\mathsf{T}}              % conditional mean given the noisy sequence
\newcommand{\keep}{\rho}                    % probability that a letter is kept, \keep_t=e^{-2t}
\newcommand{\keepst}{\rho^{*}}              % \keepst_t: not replaced, given that it is unchanged
\newcommand{\surv}{\zeta}                   % survival factor
\newcommand{\strg}[1][\star]{\chi_{#1}^2}   % strength of a channel: largest chi-square divergence
\newcommand{\K}{\mathcal K}                 % factorization constant
\newcommand{\contr}{\eta_{\mathrm{KL}}}      % contraction coefficient of a channel
\newcommand{\rate}{\omega}                  % true rate
\newcommand{\rateh}{\hat\omega}             % learned rate
\newcommand{\muh}{\hat\mu}                  % law of the sampler, uniform noise
\newcommand{\ph}{\hat p}                    % law of the sampler, Gaussian noise
\newcommand{\bh}{\hat b}                    % learned score
\newcommand{\smu}{s_{\mu}}               % \CLS(p_\sigma)<=2(\sigma^2+\smu) for \sigma>=\Rmax
\newcommand{\snu}{s_{\nu}}                % the same for the model law
\newcommand{\sct}{\sigma_{\mathrm{c}}}      % errors below this level count in full
\newcommand{\tf}{t_{\mathrm{f}}}            % forgetting time
\newcommand{\tct}{t_{\mathrm{c}}}           % errors before this time count in full
\newcommand{\tfb}{\bar t_{\mathrm{f}}}      % forgetting time in total variation
\newcommand{\wgt}{w}                        % weight of an error
\newcommand{\wgtb}{\bar w}
\newcommand{\bias}{\eta}                    % probability of a rare bit
\newcommand{\bmass}{\gamma}                 % mass of the bridge

\let\epsilon\varepsilon
\providecommand{\citep}{\cite}
\providecommand{\citet}{\textcite}
\providecommand{\citealp}{\cite}

\newcommand{\appendixcontents}{}   % the contents list after the abstract covers the appendix
\newcommand{\appendixpart}[2]{%
  \clearpage
  \noindent\rule{\textwidth}{0.4pt}\par\vspace{0.3\baselineskip}%
  {\noindent\large\bfseries #1.\quad #2\par}%
  \vspace{0.2\baselineskip}\noindent\rule{\textwidth}{0.4pt}\par\vspace{0.4\baselineskip}%
  \addtocontents{toc}{\protect\vspace{7pt}\protect\noindent\protect\textbf{#1.\ #2}\protect\par\protect\nobreak\protect\vspace{2pt}}%
}

\title{Which Noise Levels Matter in Diffusion on Discrete Data?\\
Learning and Sampling via Log-Sobolev Inequalities}

\author[1]{Yi Han\thanks{Email: \texttt{hanyi16@mit.edu}.}}

\author[2]{
Hai-Xiao Wang \orcidlink{0000-0003-2730-1439}\thanks{Email: \texttt{haixwang@uw.edu}. HXW is partially supported by NSF DMS-2605423.}
}

\affil[1]{Department of Mathematics, Massachusetts Institute of Technology}
\affil[2]{Department of Applied Mathematics, University of Washington}

\date{\today}
\begin{document}

\maketitle
\begin{NoHyper}\blfootnote{Author names are listed in alphabetical order.}\end{NoHyper}

\begin{abstract}
Diffusion models denoise data across many noise levels. Which levels must be learned accurately, and how do errors at different levels affect generation? We answer both questions for discrete sequences satisfying a discrete log-Sobolev inequality (LSI) with constant $C$. When scores come from a single model law, we prove that Gaussian score error at one low level can be exponentially small while model and data remain far apart, whereas integrating it over a finite band controls the KL divergence at its lower end. Guaranteeing total variation control of the clean laws requires reaching the rounding scale, with variance inversely logarithmic in sequence length, while the upper end stops at the single-letter scale independently of length, with truncation cost linear in $C$. Under uniform replacement noise, we prove that any single sufficiently low level suffices. For reverse samplers with arbitrary scores, we prove that errors above a dimension-free scale receive decaying weights and that, at any fixed positive stopping level, uniformly bounded sampler-side errors add KL error at most logarithmic in $C$, uniformly over starting levels. The single-level exponent is sharp in high dimension; for bits, the band endpoints, truncation cost, and leading logarithmic KL constants are optimal.

Our Gaussian bounds rest on a dimension-free Euclidean LSI for Gaussian convolutions of any sequence law with finite $C$. Although nontrivial discrete laws satisfy no Euclidean LSI and their support diameters can grow as the square root of sequence length, noise at the single-letter scale already couples the mixture. We prove this via a universal channel comparison: for every sequence law, Gaussian noise reveals no more in mean-squared estimation than uniform replacement noise at a matching level, reducing Euclidean entropy contraction to the discrete space.
\end{abstract}


\newpage
% Relaxed spacing that still keeps the contents cleanly on two pages
\begingroup
\small\linespread{1.08}\selectfont
\makeatletter\patchcmd{\l@section}{1.0em}{0.65em}{}{}\makeatother
\tableofcontents
\endgroup

%%%%%%%%%%%%%%%%%%%%%%%%%%%%%%%%%%%%%%%%%%%%%%
%%                Main text                 %%
%%%%%%%%%%%%%%%%%%%%%%%%%%%%%%%%%%%%%%%%%%%%%%
\newpage
% Main text of the diffusion-LSI paper, shared by diffusion-LSI-arxiv.tex and diffusion-LSI-colt.tex.

%%%%%%%%%%%%%%%%%%%%%%%%%%%%%%%%%%%%%%%%%%%%%%
%% Introduction
%%%%%%%%%%%%%%%%%%%%%%%%%%%%%%%%%%%%%%%%%%%%%%
\section{Introduction}\label{sec:intro}

\begin{figure}[!ht]
\centering
\includegraphics[width=\textwidth]{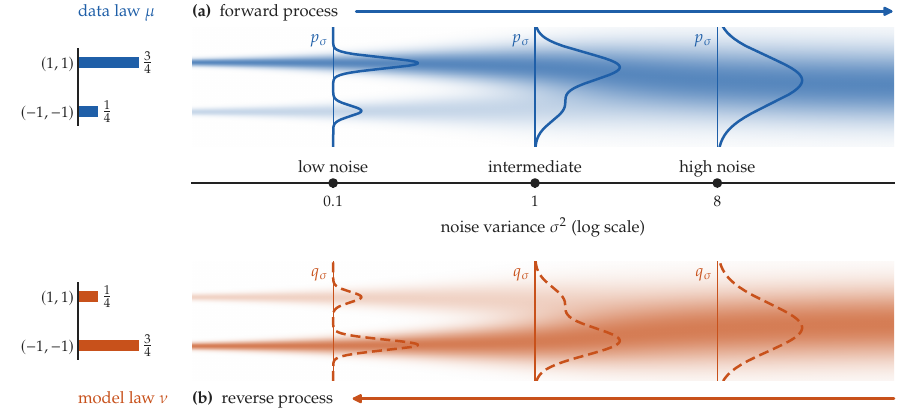}
\caption{\emph{The forward process adds noise to the data, and the reverse process removes it with the learned scores.} (a)~The data law $\mu$, and the laws $p_\sigma$ of the noisy data. (b)~The model law $\nu$, and the laws $q_\sigma$ through which the reverse process reaches it. The densities are rescaled at each level (Appendix~\ref{app:conventions}). In all figures blue stands for the data and orange for the model.}
\label{fig:scheme}
\end{figure}

Diffusion models, now widely used for both images \citep{SD,HJA,SE} and discrete data \citep{Austin,LiLM,Lou}, generate samples by pairing a \emph{forward process} that gradually corrupts data with noise, with a \emph{reverse process} that denoises step by step using learned \emph{scores}, the gradients of the noisy log-densities in Euclidean space or neighbouring probability ratios on discrete sequences.
Figure~\ref{fig:scheme} illustrates both processes on a two-bit example. Although score errors can arise at every noise level, from almost clean data to almost pure noise, training in practice concentrates its weight on intermediate levels \citep{Karras,Choi,CDCD}, whose boundaries are based largely on heuristics or empirical tuning \citep{Amb}. This raises our central question:
\begin{quote}
\emph{Which noise levels matter for learning and sampling from discrete data, and does the required noise scale grow with the sequence length $d$?}
\end{quote}
We answer both questions for discrete sequences satisfying a discrete log-Sobolev inequality: both the upper end of the Gaussian learning band and the forgetting scale of reverse samplers are independent of $d$, whereas clean recovery forces the lower endpoint to shrink with $d$.

\subsection{Why intermediate noise matters}\label{sec:practice}
The two-bit example of Figure~\ref{fig:scheme} illustrates how Gaussian noise affects the sensitivity of scores to mixture weights. Here $\mu$ assigns probabilities $\frac34$ and $\frac14$ to $(1,1)$ and $(-1,-1)$, while $\nu$ reverses these weights; adding Gaussian noise of variance $\sigma^2$ yields $p_\sigma$ and $q_\sigma$. Figure~\ref{fig:levels} compares their densities and scores across three noise regimes:

\begin{figure}[t]
\centering
\includegraphics[width=\textwidth]{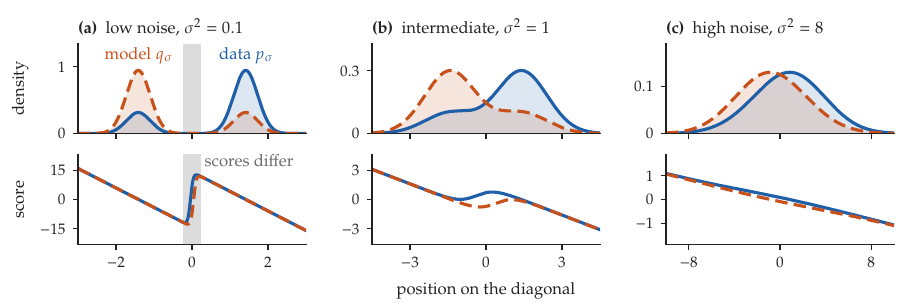}
\caption{\emph{The weighted score error peaks at intermediate noise.} Upper row: densities $p_\sigma$ and $q_\sigma$; lower row: their scores along the diagonal through $(-1,-1)$ and $(1,1)$, for the two laws of Figure~\ref{fig:scheme}. (a)~Low noise ($\sigma^2=0.1$): scores differ by more than $0.1$ only in the grey strip, which carries $p_\sigma$-mass below $10^{-4}$. (b)~Intermediate noise ($\sigma^2=1$): modes overlap and scores differ where density is high. (c)~High noise ($\sigma^2=8$): modes merge and both laws nearly agree.}
\label{fig:levels}
\end{figure}

\begin{itemize}[leftmargin=*]
\item \emph{Low noise} (Figure~\ref{fig:levels}(a)). Near either isolated mode, the score points towards that sequence regardless of its weight. Hence a model with the wrong probabilities still incurs nearly zero score error \citep{SE,WK}. This mirrors text diffusion, where denoising ``becomes trivial'' at very low noise \citep[Section~3.3]{CDCD} and small-scale losses are ``unexpectedly small'' \citep[Observation~2]{Ye}.
\item \emph{High noise} (Figure~\ref{fig:levels}(c)). Once the modes merge, the optimal denoiser collapses towards the data mean \citep{Karras} or marginal token law \citep{CDCD}, leaving little to distinguish $\mu$ from $\nu$. Accordingly, practical schedules such as EDM and CDCD downweight the highest noise levels \citep{Karras,CDCD}.
\item \emph{Intermediate noise} (Figure~\ref{fig:levels}(b)). Between these extremes, mode overlap allows the relative weights to shape the score across high-density regions while the noisy laws remain distinct.
\end{itemize}

\subsection{Two questions: learning and sampling}\label{sec:question}
A noise level can matter in two distinct ways: its scores may be needed to identify the data law during training, and an error made there may degrade generated samples during reverse diffusion. We study discrete sequences $\rmX=(\rX_1,\dots,\rX_d)\in\sS=\sA^d$ of length (dimension) $d$, where a finite alphabet $\sA$ of $|\sA|\ge2$ letters is embedded as distinct points in $\R^m$ at pairwise distance at most $\Rmax$ \citep{LiLM,CDCD}. We analyse two forward processes: \emph{Gaussian noise}, which adds $\sigma\rmG$ ($\rmG$ standard Gaussian) to the embedded sequence (noisy data law $p_\sigma$) so that denoising estimates the score $\nabla\log p_\sigma$, and \emph{uniform replacement noise} \citep{Austin,Cam,Lou} (noisy data law $\mu_t$), which independently replaces letters by uniformly random ones so that learning matches neighbouring probability ratios via score entropy.

\paragraph{Question 1: Learning}
To isolate statistical identifiability, suppose the learned scores arise from a single \emph{model law} $\nu$ on $\sS$, with noisy laws $q_\sigma$ (Gaussian) or $\nu_t$ (uniform), and let $\err(\sigma)=\E_{p_\sigma}|\nabla\log p_\sigma-\nabla\log q_\sigma|^2$ be the Gaussian \emph{score error}. Over any \emph{band} $[\glo,\ghi]$, de Bruijn's identity \citep{Lyu,Ver} splits the KL divergence at the lower end into what the band sees and what remains above it:
\begin{equation}\label{eq:intro-split}
\KL(p_{\glo}\|q_{\glo})=\underbrace{\frac12\int_{\glo^2}^{\ghi^2}\err(\sigma)\,\de\sigma^2}_{\text{seen by the band}}+\underbrace{\KL(p_{\ghi}\|q_{\ghi})}_{\text{left at its upper end}} .
\end{equation}
We ask, which restricted subsets of levels, a finite band $[\glo,\ghi]$, or even a single level, still control this KL divergence (and its uniform-noise analogue) up to a dimension-free multiplicative factor, and how large that factor must be.

\paragraph{Question 2: Sampling}
Without the single-law assumption, a sampler starts near pure noise and runs the reverse process using arbitrary learned scores. Standard convergence analyses accumulate score errors across the entire trajectory without contraction \citep{CCLLSZ,BDDD,Conf}. We ask, above which noise level does the reverse process forget early mistakes, and how much lower-level errors accumulate in the final KL divergence and total variation distance. 

\subsection{Main results on learning: bands versus single levels}\label{sec:solves}

\begin{figure}[t]
\centering
\includegraphics[width=\textwidth]{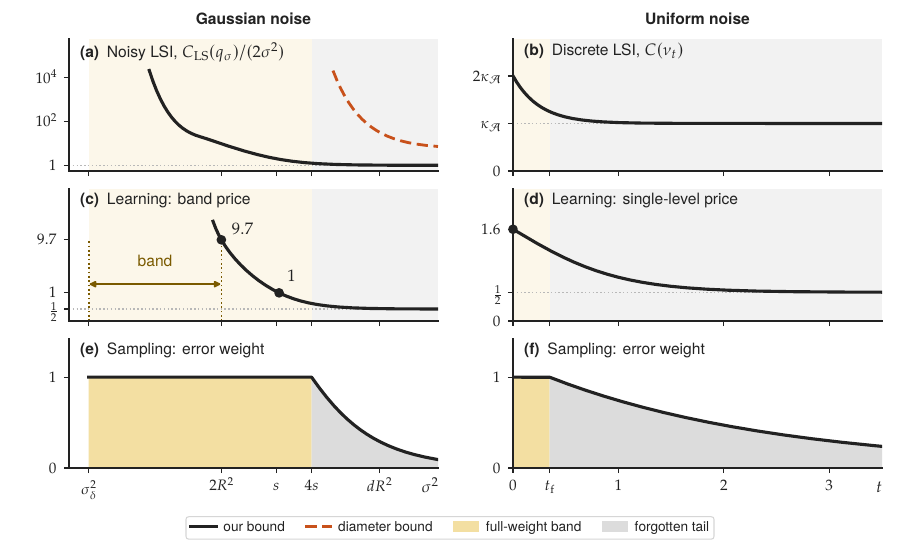}
\caption{\emph{Dimension-free log-Sobolev bounds govern both learning cutoffs and high-noise forgetting.} Bounds for $d=1000$ bits with $\Cgrad(\mu)=\Cgrad(\nu)=\log3$ ($s=\smu=\snu$ from \eqref{eq:gs-a}); the left column shares a log-scale variance axis $\sigma^2$, the right shares noise time $t$. (a,\,b)~Normalized Gaussian bound $\CLS(q_\sigma)/(2\sigma^2)$ and general-alphabet uniform-noise bound $\Cgrad_t$ approaching their floors $1$ and the single-letter constant $\kk$ of \eqref{eq:kappa} (dotted), versus the diameter bound of \citet{CCN} (dashed, scale $d\Rmax^2$). (c,\,d)~Learning price versus truncation variance $\sigma^2>\Rmax^2$ (arrow: sufficient variance interval $[\sigma_\delta^2,2\Rmax^2]$; dots at $2\Rmax^2$ and $2\Rmax^2+s$) or single time~$t$, with baseline $\frac12$ (dotted). (e,\,f)~Sampling weight of a score error across the full-weight band and forgotten tail.}
\label{fig:answer}
\end{figure}

\paragraph{Gaussian noise: a band suffices, a single level fails}
We prove that under Gaussian noise, a band with upper end independent of sequence length $d$ suffices whenever the model law $\nu$ has a finite discrete log-Sobolev constant $\Cgrad(\nu)$. At the lower end, we show that recovering the clean laws in total variation requires reaching the coordinatewise rounding threshold $\sigma_\delta$ of \eqref{eq:rounding} (Theorem~\ref{thm:band}\ref{it:band-clean} and Proposition~\ref{prop:lower-end}). At the upper end, however, we prove that every level above $\sqrt2\,\Rmax$ can be omitted (Theorem~\ref{thm:band}): for every $d$, every data law $\mu$, and any $0<\glo\le\Rmax$, the band $[\glo,\sqrt2\,\Rmax]$ suffices with a dimension-free multiplicative factor (or \emph{price}, Section~\ref{sec:learning}) growing linearly in $\Cgrad(\nu)$ and logarithmically in $|\sA|$, and widening the band drives the price towards $\frac12$ (Figure~\ref{fig:answer}(c)). By contrast, we show that no single low level suffices: the two-bit example already rules out dimension-free control at $\sigma_\delta$ (Proposition~\ref{prop:two-spin}), and when $d\ge e^{2\Rmax^2/\sigma^2}$, we prove that the exponential single-level price $e^{\Rmax^2/\sigma^2}$ of Theorem~\ref{thm:band}\ref{it:band-cut} is optimal up to polynomial factors even when both $\Cgrad(\mu)$ and $\Cgrad(\nu)$ stay bounded by any fixed positive constant (Theorem~\ref{thm:lower}).

\paragraph{Uniform noise: any single level suffices}
Under uniform noise, we prove that score blindness disappears: any single time $t>0$ suffices at price $\Cgrad(\nu)+\frac12$ (Theorem~\ref{thm:cut-flip}, Figure~\ref{fig:answer}(d)), including times small enough to recover the clean sequence. Because uniform noise assigns positive mass to every sequence and score entropy compares probability ratios across neighbouring sequences, distant regions remain coupled at arbitrarily small times.

\paragraph{Sharpness and the limits of Poincar\'e control}
For binary sequences, we establish that both the Gaussian band price and the single-level uniform-noise price have optimal worst-case order over bounded $\Cgrad(\nu)$ (Theorem~\ref{thm:price-sharp}), and we obtain a local fixed-$\nu$ lower bound via the covariance norm (Appendix~\ref{app:price-sharp}, following \citet{KO}). Weakening the discrete log-Sobolev inequality to a Poincar\'e inequality, we prove that the band guarantee survives in total variation but fails for KL divergence (Theorem~\ref{thm:poincare}).

\subsection{Main results on sampling: forgetting and logarithmic accumulation}\label{sec:intro-sampling}

\paragraph{Forgetting high-noise errors}
We prove that both Gaussian and uniform samplers forget score errors made above a dimension-free scale governed by $\Cgrad(\mu)$. For Gaussian noise, we show that past the \emph{connection scale} $\smu$ of order $\Rmax^2(\Cgrad(\mu)+\log|\sA|)$, the noisy log-Sobolev constant $\CLS(p_\sigma)$ stays within a factor of two of pure noise (Figure~\ref{fig:answer}(a)), and we prove that errors at variances above $4\smu$ enter the final KL divergence with weight decaying as $1/\sigma$ (Theorem~\ref{thm:gauss-sampler}, Figure~\ref{fig:answer}(e)). For uniform noise, we show that error weights decay exponentially after a forgetting time $\tf$ (Theorem~\ref{thm:forget-KL}, Figure~\ref{fig:answer}(f)). The sampling cutoff lies above the learning cutoff because consistent scores from one model law let a single upper level control everything above it, whereas arbitrary scores can make independent errors at every level that the reverse process must contract away one by one.

\paragraph{Logarithmic accumulation at lower noise}
Below the forgetting scale, we prove that score errors accumulate only logarithmically in $\Cgrad(\mu)$, with sharp leading constants. When the per-level sampler-side error ($\sigma^2\errsg(\sigma)$ for Gaussian noise, or $\errs(t)$ for uniform noise) is at most $\epsilon^2$ along the trajectory, we show that for a fixed alphabet and positive stop level the score-error contribution to the final KL divergence is at most (Theorems~\ref{thm:gauss-sampler} and~\ref{thm:forget-KL})
\[
\epsilon^2\big[c\log(2+\Cgrad(\mu))+\bigO(1)\big],\qquad
c=\tfrac12\ \text{(Gaussian)},\quad c=\tfrac14\ \text{(uniform)},
\]
independently of how high the sampler starts, and we prove that both leading constants are optimal even for bits (Theorem~\ref{thm:log}). For uniform noise, adapting \citet{GMRR}, we also prove a total variation bound of order $\epsilon\sqrt{\log(2+\Cgrad(\mu))}$ directly under the training score-entropy error, under a mild lower bound on learned transition ratios (Theorem~\ref{thm:forget-TV}). We show that its leading order-$\epsilon$ term is likewise independent of run length---leaving only a second-order $\bigO(\epsilon^2)$ term proportional to run length---and that its logarithmic factor is necessary (Theorem~\ref{thm:log}).

\paragraph{Implications for practice}
These bounds shed light on a familiar pattern in diffusion sampling. A sampler must initialize at high noise---growing with $d$ as in \citet[Technique~1]{SE20}---to suppress global initialization bias \citep{Lin}, yet coarsening or skipping the earliest reverse steps rarely harms sample quality \citep{ND,RA}. Both effects align in our bounds: high initialization reduces starting bias, while reverse contraction rapidly discounts score errors above the forgetting scale (Appendix~\ref{app:choose-band}).

\subsection{Key ingredient: a dimension-free log-Sobolev inequality}\label{sec:new}
Both our learning and sampling bounds for Gaussian noise hinge on the log-Sobolev constants $\CLS(q_\sigma)$ and $\CLS(p_\sigma)$ of the noisy laws. To control them, we develop a new dimension-free log-Sobolev inequality for mixtures of up to $|\sA|^d$ Gaussians centred on $\sS$. Existing mixture bounds \citep{BGMZ,CCN,Sch,AKS} deteriorate with support diameter or inter-component divergences (both growing with $d$), while \citet{Sri} requires a Euclidean log-Sobolev inequality for the mixing law, which no non-degenerate discrete distribution satisfies.

Exploiting the product structure of $\sS$, where single-letter edits have Euclidean length at most $\Rmax$, Theorem~\ref{thm:lsi} proves that for every $d$, every law $\nu$ on $\sS$, and every $\sigma>0$,
\[
\CLS(q_\sigma)\le 4\sigma^2\Big[1+\big(e^{\Rmax^2/\sigma^2}+1\big)\big(\Cgrad(\nu)+\kk\big)\Big],
\]
where $\kk\le\log(2|\sA|)$ is the single-letter constant \eqref{eq:kappa}, and Corollary~\ref{lem:gs-lsi} shows that beyond $\Rmax$, additional variance $\sigma^2-\Rmax^2$ contributes only its pure-noise increment $2(\sigma^2-\Rmax^2)$ (Figure~\ref{fig:answer}(a)). To bridge $\sS$ and Euclidean space, Section~\ref{sec:proof} routes the proof through uniform noise in three steps: \emph{survival} of the discrete log-Sobolev constant under uniform noise (Proposition~\ref{prop:survival}, Figure~\ref{fig:answer}(b)), a universal \emph{domination} showing that Gaussian noise never reveals more in mean-squared estimation than uniform noise at a matching level (Proposition~\ref{prop:domination}), and \emph{entropy contraction} for memoryless channels of bounded $\chisq$ strength (Theorem~\ref{thm:transfer}).

\paragraph{When is $\Cgrad$ controlled?}
A law $\lambda$ on $\sS$ has dimension-free $\Cgrad(\lambda)$ for product laws, weak-interaction Ising models, uniform even-parity strings, and any law satisfying approximate tensorization of entropy with dimension-free constant $\CAT$---meaning total entropy is at most $\CAT$ times the sum of single-letter conditional entropies, which implies $\Cgrad(\lambda)\le\kk\CAT$ (Appendix~\ref{app:examples}, Proposition~\ref{prop:examples}\ref{it:ex-tensor} and Table~\ref{tab:examples}); in particular, high-temperature weak dependence yields dimension-free $\CAT$ \citep{CMT}. By contrast, $\Cgrad(\lambda)=\infty$ if the support splits into components at Hamming distance at least three. Even when $\Cgrad(\mu)$ grows polynomially in $d$---as holds with high probability for large-disorder random-field Ising models on bounded-degree graphs \citep[Section~4]{HanRFIM}---the logarithmic sampler bounds above incur only an $\bigO(\epsilon^2\log d)$ score-error term.

\subsection{Related work and organization}\label{sec:intro-related}

\paragraph{Score matching and noise levels} \citet{KHR} characterize the single-level price for unrestricted densities through the log-Sobolev constant, leaving multi-level annealing open. For two-component Gaussian mixtures, \citet{DMWC} require noise levels up to the component separation (potentially growing with $d$); exploiting the product structure of $\sS$ lowers this ceiling to the single-letter scale. Under uniform noise, generic Markov-chain log-Sobolev bounds \citep{HMS} scale with the inverse minimum probability mass (at least $|\sA|^d$), which our bound replaces by $\Cgrad(\nu)$. Complementary studies examine training-objective weightings \citep{KG,Amb} and feature emergence along the exact reverse flow \citep{Biroli,LC,Taka}, addressing questions distinct from score-error propagation.

\paragraph{Sampling} \citet{YW} and \citet{Dup} derive weighted KL bounds for Gaussian samplers from a log-Sobolev inequality along the noisy path; Theorem~\ref{thm:lsi} supplies that dimension-free input for discrete data. For discrete diffusion, existing error bounds either accumulate across the full trajectory without contraction \citep{ChY,ZCG} or obtain contraction rates that degenerate with $d$ unless coordinate dependence is controlled \citep{YJA}, a role played here by $\Cgrad(\mu)$. Our uniform-noise total variation bound and correlated-bit lower bounds extend the variance-decay and multi-scale Gaussian constructions of \citet{GMRR} to discrete sequences.

\paragraph{Functional inequalities} \citet{GMP} pioneered the transfer of discrete functional inequalities to Gaussian mixtures for Ising models via a modified log-Sobolev inequality for Glauber dynamics. We handle arbitrary sequence laws---including models with hard constraints---by combining the single-letter replacement energy with a universal channel comparison; \citet{MP} establish a related comparison for transition kernels bounded away from zero, a condition that excludes Gaussian noise. Appendix~\ref{app:related} provides a more detailed comparison with related work.

\paragraph{Organization} Section~\ref{sec:setting} formalizes both noise models, their score errors, and the functional inequalities; Sections~\ref{sec:learning} and~\ref{sec:sampling} present our learning and sampling theorems (including the self-contained proof of Theorem~\ref{thm:band}); Section~\ref{sec:proof} proves Theorem~\ref{thm:lsi} and Corollary~\ref{lem:gs-lsi}; and Section~\ref{sec:discussion} discusses limitations and open questions. All remaining proofs appear in the appendix.

%%%%%%%%%%%%%%%%%%%%%%%%%%%%%%%%%%%%%%%%%%%%%%
%% Setting
%%%%%%%%%%%%%%%%%%%%%%%%%%%%%%%%%%%%%%%%%%%%%%
\section{Preliminaries}\label{sec:setting}
Throughout, $\mu$ is the data law, $\nu$ is the model law, and $\lambda$ is an arbitrary law on the set $\sS=\sA^d$ of sequences of length $d$. Table~\ref{tab:notation} in Appendix~\ref{app:notation} summarizes the recurring notation.

\subsection{Noise models, bands, and rounding}\label{sec:noise}
\paragraph{Gaussian noise} Represent each letter $a\in\sA$ by a distinct point $\vv_a\in\R^m$, so that a sequence is embedded in $\R^{dm}$, with smallest and largest pairwise distances $\Rmin=\min_{a\ne b}|\vv_a-\vv_b|>0$ and $\Rmax=\max_{a\ne b}|\vv_a-\vv_b|$ (e.g., pixel values, token embeddings \citep{LiLM}, or bit codes \citep{ChenAB}; for \emph{bits} $\pm1$, $\Rmin=\Rmax=2$). With independent standard Gaussian vectors $\rmG_i$ in $\R^m$, the noisy data and model laws at level $\sigma>0$ are
\begin{align}
p_\sigma&=\Law\big((\vv_{\rX_i}+\sigma\rmG_i)_{i\le d}\big)\qquad\text{for }\rmX\sim\mu,\label{eq:p}\\
q_\sigma&=\Law\big((\vv_{\rX_i}+\sigma\rmG_i)_{i\le d}\big)\qquad\text{for }\rmX\sim\nu .\label{eq:q}
\end{align}

\paragraph{Uniform noise} Acting directly on $\sS$, each letter is independently replaced by a uniformly random letter at rate two, with time $t\ge0$ playing the role of the noise level. Writing $\keep_t=e^{-2t}$ for the probability that a letter is not replaced up to time $t$, a clean law $\lambda$ evolves to
\begin{equation}\label{eq:unif-law}
\lambda_t(\vy)=\sum_{\vx\in\sS}\lambda(\vx)\prod_{i=1}^d\Big(\keep_t\,\indi{\evy_i=\evx_i}+\frac{1-\keep_t}{|\sA|}\Big),\qquad\keep_t=e^{-2t},
\end{equation}
with $\mu_t$ and $\nu_t$ for the noisy data and model laws.

\paragraph{Bands and rounding} A \emph{band} of levels is an interval written
\begin{equation}\label{eq:band-ends}
[\glo,\ghi]\quad\text{with }0<\glo<\ghi\qquad\text{or}\qquad[\tlo,\thi]\quad\text{with }0\le \tlo<\thi ,
\end{equation}
where $\sigma,t$ denote single levels and $\glo,\ghi,\tlo,\thi$ are reserved for endpoints (allowing $\glo=\ghi$ or $\tlo=\thi$ for a single level). To recover the clean sequence from Gaussian noise by coordinatewise \emph{rounding} (replacing each noisy letter by its nearest $\vv_a$), define for $d\ge2$ and $0<\delta\le1$ the \emph{rounding level}
\begin{equation}\label{eq:rounding}
\sigma_\delta^2=\frac{\Rmin^2}{8\log\big((|\sA|-1)\,d/\delta\big)} .
\end{equation}
For every $\sigma\le\sigma_\delta$, rounding recovers the entire sequence with probability at least $1-\frac\delta2$ (proved in Theorem~\ref{thm:band}\ref{it:band-clean}). Under uniform noise, $t=\delta/(4d)$ plays the same role, since no letter is replaced up to that time with probability at least $1-\frac\delta2$.

\subsection{Divergences and score errors}\label{sec:entropy}
For a law $q$ and a function $f\ge0$, the \emph{entropy} of $f$ is
\begin{equation}\label{eq:ent}
\Ent_q(f)=\E_q[f\log f]-\E_q[f]\,\log\E_q[f].
\end{equation}
The \emph{KL divergence} and \emph{total variation distance} between two laws $P$ and $Q$ are
\begin{equation}\label{eq:kl}
\KL(P\|Q)=\Ent_Q\Big(\frac{\de P}{\de Q}\Big)=\E_P\Big[\log\frac{\de P}{\de Q}\Big],\qquad \TV(P,Q)=\sup_E|P(E)-Q(E)|,
\end{equation}
with $\KL(P\|Q)=\infty$ when $P\not\ll Q$; by Pinsker's inequality, $\TV(P,Q)\le\sqrt{\frac12\KL(P\|Q)}$.

For Gaussian noise, the \emph{score error} (relative Fisher information) at level $\sigma$ is the excess score-matching loss of $\nabla\log q_\sigma$ under $p_\sigma$,
\begin{equation}\label{eq:err-gauss}
\err(\sigma)=\E_{p_\sigma}\big|\nabla\log p_\sigma-\nabla\log q_\sigma\big|^2 .
\end{equation}
Since $\E[\rmG\mid\rmY_\sigma]=-\sigma\nabla\log p_\sigma(\rmY_\sigma)$ for $\rmY_\sigma=(\vv_{\rX_i}+\sigma\rmG_i)_{i\le d}$, the weighted error $\sigma^2\err(\sigma)$ is the excess mean squared error of predicting $\rmG$ by $-\sigma\nabla\log q_\sigma(\rmY_\sigma)$, and $\frac12\de\sigma^2=\sigma^2\de\log\sigma$ weights levels uniformly in $\log\sigma$.
For uniform noise on $\sS$, the concrete score is given by the probability ratios $\mu_t(\vy^{i,a})/\mu_t(\vy)$ of neighbouring sequences, where $\vy^{i,a}$ replaces letter $i$ of $\vy$ by $a$. The \emph{score error} at time $t$ is the excess score-entropy loss \citep{Lou} of $\nu_t$ under $\mu_t$,
\begin{equation}\label{eq:errf}
\errf(t)=\frac2{|\sA|}\sum_{i=1}^d\E_{\vy\sim\mu_t}\bigg[\sum_{a\ne\evy_i}\psid\Big(\frac{\mu_t(\vy^{i,a})}{\mu_t(\vy)}\,\Big|\,\frac{\nu_t(\vy^{i,a})}{\nu_t(\vy)}\Big)\bigg],
\end{equation}
with $\psid(u|v)=u\log\frac uv-u+v\ge0$.

Along both processes, the score error is the exact decay rate of KL divergence (de Bruijn's identity \citep{Lyu,Ver} and its Markov-chain analogue \citep{HMS}):
\begin{equation}\label{eq:rates}
\frac{\de}{\de\sigma^2}\KL(p_\sigma\|q_\sigma)=-\tfrac12\,\err(\sigma),\qquad\frac{\de}{\de t}\KL(\mu_t\|\nu_t)=-\errf(t).
\end{equation}
Since both divergences vanish as the noise level tends to infinity, integrating \eqref{eq:rates} yields, for all $\glo,\tlo>0$ (Lemmas~\ref{lem:gauss-derivative} and~\ref{lem:unif-derivative}),
\begin{equation}\label{eq:all-levels}
\KL(p_{\glo}\|q_{\glo})=\frac12\int_{\glo^2}^\infty\err(\sigma)\,\de\sigma^2,\qquad\KL(\mu_{\tlo}\|\nu_{\tlo})=\int_{\tlo}^\infty\errf(t)\,\de t .
\end{equation}
Taking differences at two levels recovers the band decomposition \eqref{eq:intro-split} and its uniform-noise counterpart.

\subsection{Log-Sobolev and Poincar\'e inequalities}\label{sec:lsi-def}
\needspace{7\baselineskip}% the definition stays on one page, not cut by a figure
\begin{definition}[Log-Sobolev constant]\label{def:ls}
Let $q$ be a law on a Euclidean space. Its \emph{log-Sobolev constant} $\CLS(q)$ is the smallest constant such that, for all smooth compactly supported functions $f$,
\begin{equation}\label{eq:cont-ineq}
\Ent_q(f^2)\le\CLS(q)\,\E_q|\nabla f|^2 .
\end{equation}
\end{definition}

For a Gaussian law with covariance $\sigma^2\id$, $\CLS=2\sigma^2$ in every dimension \citep{Gro}. On the discrete space $\sS$, we replace $|\nabla f|^2$ by the mean squared change under uniform single-letter replacements (rate $2/|\sA|$ per target letter at each coordinate).

\needspace{12\baselineskip}% the same
\begin{definition}[Log-Sobolev and Poincar\'e constants on sequences]\label{def:C}
Let $\lambda$ be a law on $\sS$. The \emph{energy} of a function $g$ on $\sS$ is
\begin{equation}\label{eq:energy}
\En_\lambda(g)=\sum_{i=1}^d\E_{\vx\sim\lambda}\Big[\frac2{|\sA|}\sum_{a\in\sA}\big(g(\vx^{i,a})-g(\vx)\big)^2\Big].
\end{equation}
The \emph{log-Sobolev constant} $\Cgrad(\lambda)$ and \emph{Poincar\'e constant} $\CgradP(\lambda)$ are the smallest constants such that, for all functions $g$ on the \emph{entire} set $\sS$ (with $\Var_\lambda(g)=\E_\lambda[g^2]-\E_\lambda[g]^2$),
\begin{equation}\label{eq:grad}
\Ent_\lambda(g^2)\le\Cgrad(\lambda)\,\En_\lambda(g),\qquad \Var_\lambda(g)\le\CgradP(\lambda)\,\En_\lambda(g).
\end{equation}
\end{definition}

Every law satisfies $2\CgradP(\lambda)\le\Cgrad(\lambda)$ (Lemma~\ref{lem:linearize}). Applying \eqref{eq:cont-ineq} to $f^2=p_\sigma/q_\sigma$ and \eqref{eq:grad} to $g^2=\mu_t/\nu_t$ (using $\psid(u|v)\ge(\sqrt u-\sqrt v)^2$) gives the one-level KL bounds (Lemma~\ref{lem:one-level})
\begin{equation}\label{eq:one-level}
\KL(p_\sigma\|q_\sigma)\le\tfrac14\,\CLS(q_\sigma)\,\err(\sigma),\qquad\KL(\mu_t\|\nu_t)\le\Cgrad(\nu_t)\,\errf(t).
\end{equation}
Section~\ref{sec:proof} bounds $\CLS(q_\sigma)$ and $\Cgrad(\nu_t)$ in terms of $\Cgrad(\nu)$ (and identically for $p_\sigma,\mu_t$ in terms of $\Cgrad(\mu)$) and the single-letter product constant (Lemma~\ref{lem:one-letter})
\begin{equation}\label{eq:kappa}
\kk=\frac{|\sA|\log(2|\sA|-1)}{2(|\sA|-1)},\qquad1\le\kk\le\log(2|\sA|).
\end{equation}

%%%%%%%%%%%%%%%%%%%%%%%%%%%%%%%%%%%%%%%%%%%%%%
%% The cost of learning
%%%%%%%%%%%%%%%%%%%%%%%%%%%%%%%%%%%%%%%%%%%%%%
\section{Learning from selected noise levels}\label{sec:learning}
We now answer the learning question of Section~\ref{sec:question} when the learned scores come from a model law $\nu$. We say that a band $[\glo,\ghi]$ or a single level $\sigma$ is sufficient at the \emph{price} $\price$ if, respectively,
\[
\KL(p_{\glo}\|q_{\glo})\le\price\int_{\glo^2}^{\ghi^2}\err(\sigma)\,\de\sigma^2
\qquad\text{or}\qquad
\KL(p_\sigma\|q_\sigma)\le\price\,\err(\sigma),
\]
and analogously for uniform noise with $\mu_t,\nu_t$ and $\errf(t)$; keeping all levels has price $\frac12$ for Gaussian noise and $1$ for uniform noise by \eqref{eq:all-levels}. Every upper bound below follows one mechanism: \eqref{eq:rates} accounts for the drop in KL divergence across the band, and \eqref{eq:one-level} bounds the remainder at the upper end through the noisy model law's log-Sobolev constant.

\subsection{Gaussian noise: a sufficient band}\label{sec:results-gauss}
\begin{theorem}[Gaussian truncation and the band bound]\label{thm:band}
For a model law $\nu$, let $\Abd(\sigma)$ be the bound in \eqref{eq:lsi-noisy} (Theorem~\ref{thm:lsi}) and let $\snu$ be the connection scale \eqref{eq:gs-a} (Corollary~\ref{lem:gs-lsi}). For every $d$ and data law $\mu$ the following hold, with parts~\ref{it:band-cut}--\ref{it:band-noisy} assuming $\Cgrad(\nu)<\infty$.
\begin{enumerate}[label=(\alph*)]
\item\label{it:band-cut} For $0<\glo\le\ghi$,
\begin{equation}\label{eq:cut}
\KL(p_{\glo}\|q_{\glo})\le\frac12\int_{\glo^2}^{\ghi^2}\err(\sigma)\,\de\sigma^2+\tfrac14\Abd(\ghi)\,\err(\ghi) .
\end{equation}
\item\label{it:band-noisy} \emph{A band.} For every $0<\glo\le\Rmax<\ghi$,
\begin{equation}\label{eq:band}
\KL(p_{\glo}\|q_{\glo})\le\price(\ghi)\int_{\glo^2}^{\ghi^2}\err(\sigma)\,\de\sigma^2,\qquad\price(\ghi)=\frac{\ghi^2+\snu}{2(\ghi^2-\Rmax^2)}.
\end{equation}
For $\ghi^2=2\Rmax^2$ the price is $\frac32+(e+1)\big(\Cgrad(\nu)+\kk\big)$, and for $\ghi^2=2\Rmax^2+\snu$ it is one.
\item\label{it:band-clean} \emph{Clean laws.} Let $d\ge2$ and $0<\delta\le1$. For every level $0<\glo\le\sigma_\delta$, with the rounding level $\sigma_\delta$ of \eqref{eq:rounding},
\[
\TV(\mu,\nu)\le\sqrt{\tfrac12\KL(p_{\glo}\|q_{\glo})}+\delta .
\]
\end{enumerate}
\end{theorem}

\begin{figure}[t]
\centering
\includegraphics[width=\textwidth]{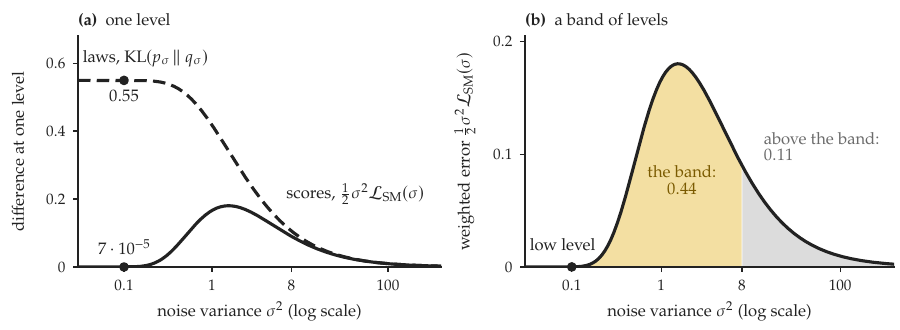}
\caption{\emph{One low level sees almost nothing of the difference between the two laws, and a band of levels sees most of it.} The example is that of Figure~\ref{fig:scheme} ($\Rmax=2$). (a)~The KL divergence between the noisy laws (dashed) and the weighted score error $\frac12\sigma^2\err(\sigma)$ (solid) at each level: at $\sigma^2=0.1$, the KL divergence is $0.55$ while that single level sees only $7\cdot10^{-5}$. (b)~By \eqref{eq:intro-split}, the gold and grey areas sum to the KL divergence at $\glo^2=0.1$; the variance band $[\glo^2,2\Rmax^2]=[0.1,8]$ captures $0.44$ (leaving $0.11$ at its upper end), giving an actual price near $0.62$ against Theorem~\ref{thm:band}'s universal bound of $9.7$.}
\label{fig:blind}
\end{figure}

For the band from $\sigma_\delta$ to $\sqrt2\,\Rmax$, parts~\ref{it:band-noisy} and~\ref{it:band-clean} together give
\[
\TV(\mu,\nu)\le\bigg(\frac12\,\price\big(\sqrt2\,\Rmax\big)\int_{\sigma_\delta^2}^{2\Rmax^2}\err(\sigma)\,\de\sigma^2\bigg)^{1/2}+\delta .
\]
Neither the upper end nor the price depends on $d$, and the lower end depends on $d$ only logarithmically (e.g., for bits at $d=1000$ and $\delta=0.01$, $[\sigma_\delta,\sqrt2\,\Rmax]\approx[0.21,2\sqrt2]$); extending the band further lowers the price towards $\frac12$. Figure~\ref{fig:blind} illustrates the decomposition \eqref{eq:intro-split} for the two laws of Figure~\ref{fig:scheme}, and Appendix~\ref{app:choose-band} tabulates the band endpoints for both noises.

\begin{proof}[Proof of Theorem~\ref{thm:band}]
Let $H(\sigma)=\KL(p_\sigma\|q_\sigma)$, and let a prime denote the derivative in the variance $\sigma^2$. By \eqref{eq:rates}, $H'=-\frac12\err$. Combining \eqref{eq:one-level} with Theorem~\ref{thm:lsi} gives $H(\ghi)\le\frac14\Abd(\ghi)\,\err(\ghi)$, and integrating $H'$ gives \eqref{eq:cut} (Figure~\ref{fig:blind}(b)).

For \ref{it:band-noisy}, use Corollary~\ref{lem:gs-lsi} instead of Theorem~\ref{thm:lsi} to contract the KL divergence along the noise path \citep{CCSW,KO}. For $\sigma\ge\Rmax$ it gives $H\le\frac12(\sigma^2+\snu)\,\err=-(\sigma^2+\snu)H'$, so $(\sigma^2+\snu)H(\sigma)$ decreases for $\sigma\ge\Rmax$. As $H$ decreases too,
\[
H(\ghi)\le\frac{\Rmax^2+\snu}{\ghi^2+\snu}\,H(\Rmax)\le\frac{\Rmax^2+\snu}{\ghi^2+\snu}\,H(\glo),
\]
and therefore
\[
\frac12\int_{\glo^2}^{\ghi^2}\err(\sigma)\,\de\sigma^2=H(\glo)-H(\ghi)\ge\frac{\ghi^2-\Rmax^2}{\ghi^2+\snu}\,H(\glo).
\]

For \ref{it:band-clean}, let $0<\glo\le\sigma_\delta$ and $\rmY=(\vv_{\rX_i}+\glo\rmG_i)_{i\le d}$ with $\rmX\sim\mu$ or $\rmX\sim\nu$. Coordinatewise rounding fails at index $i$ only if, for some letter $b\ne\rX_i$, the component of $\glo\rmG_i$ along $\vv_b-\vv_{\rX_i}$ is at least $\frac12|\vv_b-\vv_{\rX_i}|\ge\frac12\Rmin$. For a standard normal $\rG$, a union bound gives
\begin{align*}
\P(\text{rounding fails at }i)&\le(|\sA|-1)\,\P\big(\glo\rG\ge\tfrac12\Rmin\big)\\
&\le\frac{|\sA|-1}2\,e^{-\Rmin^2/(8\glo^2)}\le\frac{|\sA|-1}2\,e^{-\Rmin^2/(8\sigma_\delta^2)}=\frac\delta{2d}.
\end{align*}
Hence rounding returns $\rmX$ with probability at least $1-\frac\delta2$ under each law. Because rounding is a map, it does not increase total variation distance, so Pinsker's inequality yields
\[
\TV(\mu,\nu)\le\TV(p_{\glo},q_{\glo})+2\cdot\frac\delta2\le\sqrt{\tfrac12\KL(p_{\glo}\|q_{\glo})}+\delta .\qedhere
\]
\end{proof}

\subsection{Gaussian noise: failure of a single level}\label{sec:one-level}
If only one level is learned, it must be low enough to separate the clean laws, yet Theorem~\ref{thm:band}\ref{it:band-cut} with $\ghi=\glo$ gives a single-level price $\frac14\Abd(\sigma)$ growing exponentially in $\Rmax^2/\sigma^2$. This exponential decay already appears for the two laws of Figure~\ref{fig:scheme}.

\begin{figure}[t]
\centering
\includegraphics[width=\textwidth]{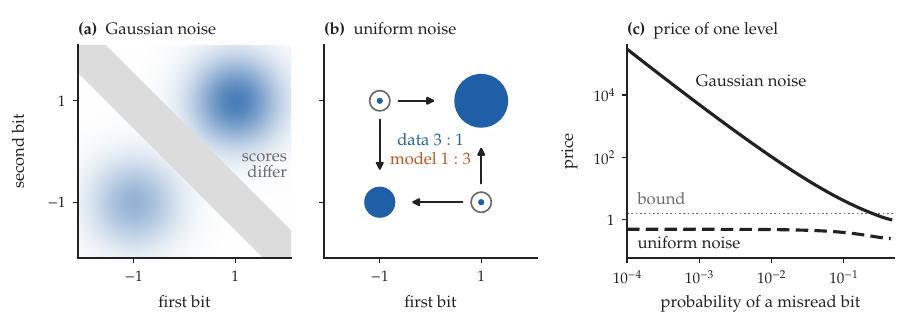}
\caption{\emph{A single level is enough for uniform noise, but not for Gaussian noise.} The two laws are those of Figure~\ref{fig:scheme}. In (a) and (b) the noise is so low that one bit is misread with probability $1\%$. (a)~The density of $p_\sigma$: the scores of data and model differ by more than $0.1$ only in the grey strip, which carries probability below $1\%$. (b)~The law $\mu_t$, with areas proportional to probabilities: the two circled sequences lie outside the support of $\mu$, so their neighbour ratios expose the weights at scale $1/t$ and contribute at full strength to $\errf(t)$. (c)~The KL divergence at one level divided by the score error at that level (in units of $\sigma^2/2$ for Gaussian noise); dotted line: the bound $\Cgrad(\nu)+\frac12$ for uniform noise.}
\label{fig:one-level}
\end{figure}

\begin{proposition}[Two bits and the rounding level]\label{prop:two-spin}
Let $\mu$ put the masses $3/4$ and $1/4$ on $(1,1)$ and $(-1,-1)$, and let $\nu$ exchange them. For $d>2$ append $d-2$ independent fair bits to both laws. Then $\Cgrad(\mu)=\Cgrad(\nu)=\log3$ and for $0<\sigma\le1$,
\[
\err(\sigma)\le2\,\sigma^{-3}e^{-1/\sigma^2},\qquad\text{while}\qquad
\TV(p_\sigma,q_\sigma)\ge\tfrac12\big(1-e^{-1/\sigma^2}\big).
\]
At the rounding level, $\sigma_\delta^2=1/(2\log(d/\delta))$ with $0<\delta\le1$, this gives
\[
\err(\sigma_\delta)\le2\,\big(2\log(d/\delta)\big)^{3/2}\Big(\frac\delta d\Big)^2,\qquad\KL(p_{\sigma_\delta}\|q_{\sigma_\delta})\ge\tfrac12\Big(1-\Big(\frac\delta d\Big)^2\Big)^2\ge\tfrac9{32}.
\]
\end{proposition}

Thus at $\sigma_\delta$, $\err(\sigma_\delta)$ decays polynomially in $1/d$ while $\KL(p_{\sigma_\delta}\|q_{\sigma_\delta})$ remains bounded away from zero (Figure~\ref{fig:one-level}(a)). Because $\Rmax=2$ for bits, this exponent $1/\sigma^2$ is only one quarter of the $\Rmax^2/\sigma^2$ in Theorem~\ref{thm:band}\ref{it:band-cut}; in high dimension the full exponent is attained.

\needspace{11\baselineskip}%
\begin{theorem}[Sharp exponent at one Gaussian level]\label{thm:lower}
Fix letters $a,b\in\sA$ at distance $\Rmax$. There is an absolute constant $c_0$ such that for each $\Cst>0$, all sufficiently small $\sigma/\Rmax>0$ depending only on $\Cst$ and $|\sA|$, and every $d\ge e^{2\Rmax^2/\sigma^2}$, there are laws $\mu,\nu$ on $\{a,b\}^d$ with
\begin{gather*}
 \max\{\Cgrad(\mu),\Cgrad(\nu)\}\le \Cst,\qquad
 \err(\sigma)\le\frac{c_0\,|\sA|}{\Cst\,\Rmax^2}\Big(\frac{\Rmax}{\sigma}\Big)^8 e^{-\Rmax^2/\sigma^2},\\
 \TV(p_\sigma,q_\sigma)\ge\tfrac12-\smallO(1),\qquad \KL(p_\sigma\|q_\sigma)\ge\tfrac12-\smallO(1),
\end{gather*}
where the remainders vanish uniformly in $d$ as $\sigma/\Rmax\downarrow0$ for fixed $\Cst$ and $|\sA|$.
\end{theorem}

In the construction (Appendix~\ref{app:score}, Figure~\ref{fig:hidden-bias}(a)), letters are independent given a common hidden bias: the two laws exchange the weights of the extreme bias values while sharing a thin bridge of intermediate values that keeps $\Cgrad$ bounded. A single letter reveals little about the bias, whereas the full sequence identifies the extreme bias with high probability, confining score differences to the small uncertain region. For bits this construction requires $d\ge e^{8/\sigma^2}$, whereas Proposition~\ref{prop:two-spin} already attains the smaller exponent $1/\sigma^2$ at $d=2$.

\subsection{Uniform noise: sufficiency of a single level}\label{sec:results-unif}
Under uniform noise, Proposition~\ref{prop:survival} keeps $\Cgrad(\nu_t)$ bounded as $t\to0$, already giving a single-level price of $\Cgrad(\nu)+\kk$ by \eqref{eq:one-level}. A modified log-Sobolev inequality whose energy matches $\errf$ directly (Lemma~\ref{lem:entropy-energy}; proved with the smaller modified log-Sobolev constant $\Cmod(\nu)$ of \eqref{eq:Cmod} in Appendix~\ref{app:cut-flip}) sharpens the additive term from $\kk$ to $\frac12$.

\needspace{9\baselineskip}% no page break after the first lines of the theorem
\begin{theorem}[One level of uniform noise]\label{thm:cut-flip}
Let $\nu$ be a model law with $\Cgrad(\nu)<\infty$, and let
\begin{equation}\label{eq:factors}
\keepst_t=\frac{|\sA|\keep_t}{1+(|\sA|-1)\keep_t},
\end{equation}
which decreases from $1$ to $0$ as $t$ grows. For every $d$ and every data law $\mu$ the following holds.
\begin{enumerate}[label=(\alph*)]
\item\label{it:cf-cut} \emph{Cutting the levels above $\thi$.} For all $0\le \tlo\le \thi$ with $\thi>0$,
\begin{equation}\label{eq:cut-flip}
\KL(\mu_{\tlo}\|\nu_{\tlo})\le\int_{\tlo}^{\thi}\errf(t)\,\de t+\big(\keepst_{\thi}\Cgrad(\nu)+\tfrac12\big)\,\errf(\thi) .
\end{equation}
\item\label{it:cf-one} \emph{One level.} For every $t>0$, $\KL(\mu_t\|\nu_t)\le(\Cgrad(\nu)+\frac12)\,\errf(t)$.
\item\label{it:cf-clean} \emph{Clean laws.} For $0<\delta\le1$ and $t=\delta/(4d)$, $\TV(\mu,\nu)\le\sqrt{\frac12(\Cgrad(\nu)+\frac12)\,\errf(t)}+\delta$.
\end{enumerate}
\end{theorem}

Because the price in part~\ref{it:cf-one} stays bounded as $t\to0$, taking $t=\delta/(4d)$ yields part~\ref{it:cf-clean} directly (Figure~\ref{fig:one-level}(b)).

\subsection{Sharpness of endpoints and prices}\label{sec:band-sharp}
For bits, both band endpoints and the truncation price have the optimal order, beginning with the lower end.

\begin{proposition}[The lower end of the band]\label{prop:lower-end}
Let $d\ge2$, and let $\mu$ and $\nu$ be the uniform laws on the sequences of $d$ bits with an even and with an odd number of $-1$. Then $\Cgrad(\mu)=\Cgrad(\nu)\le\frac54$ and $\TV(\mu,\nu)=1$. For $\sigma>0$, let $e_\sigma=\P(\rG>1/\sigma)$ be the single-bit rounding error probability ($\rG\sim\Normal(0,1)$). Then
\[
\TV(p_\sigma,q_\sigma)=(1-2e_\sigma)^d,\qquad\KL(p_\sigma\|q_\sigma)\le\frac{2(1+\sigma)}{\sigma^2}\,(1-2e_\sigma)^{d-1}.
\]
If $\sigma^2=(1+\eta)/(2\log d)$ with a fixed $\eta>0$, both tend to zero as $d\to\infty$. For uniform noise, $\KL(\mu_t\|\nu_t)=\theta\log\frac{1+\theta}{1-\theta}$ with $\theta=e^{-2dt}$.
\end{proposition}

Proposition~\ref{prop:lower-end} shows that the rounding level $\sigma_\delta$ of \eqref{eq:rounding} is optimal to leading order for bits: at any variance $(1+\eta)/(2\log d)$ with $\eta>0$, two well-connected laws with disjoint supports become indistinguishable, and by \eqref{eq:all-levels} the score errors of all higher levels vanish together. For the same reason, the time $\delta/(4d)$ in Theorem~\ref{thm:cut-flip}\ref{it:cf-clean} has the optimal order in $d$.

Raising the upper end of a band lowers its price; the next theorem determines the optimal worst-case price over all model laws with $\Cgrad(\nu)\le\Cst$.

\begin{theorem}[The order of the prices, for bits]\label{thm:price-sharp}
Let $\Cst\ge1$, and consider all $d\ge1$ and all pairs of laws $\mu,\nu$ on $\{-1,1\}^d$ with $\Cgrad(\nu)\le\Cst$.
\begin{enumerate}[label=(\alph*)]
\item\label{it:ps-band} \emph{A band of Gaussian levels.} Let $0<\glo\le2$ and $\ghi^2\ge8$. The smallest $\price$ such that $\KL(p_{\glo}\|q_{\glo})\le\price\int_{\glo^2}^{\ghi^2}\err(\sigma)\,\de\sigma^2$ for all these pairs satisfies
\[
\frac12\Big(1+0.78\,\frac{\Cst}{\ghi^2}\Big)\le\price\le30\,\Big(1+\frac{\Cst}{\ghi^2}\Big).
\]
\item\label{it:ps-flip} \emph{One level of uniform noise.} Let $t>0$. The smallest $\price$ such that $\KL(\mu_t\|\nu_t)\le\price\,\errf(t)$ for all these pairs satisfies
\[
\frac1{70}\big(1+\keep_t^2\,\Cst\big)\le\price\le1+\keep_t^2\,\Cst .
\]
\end{enumerate}
\end{theorem}

Thus a Gaussian band achieves a price bounded independently of $\Cst$ only when $\ghi^2$ reaches the connection scale, while under uniform noise the influence of $\Cst$ decays as $\keep_t^2$. In fact, Step~2 of Appendix~\ref{app:price-sharp} gives the lower bound $\price\ge\frac12(1+0.78\,\Cst/\ghi^2)$ for every $0<\glo<\ghi$ (and Proposition~\ref{prop:two-spin} forces an exponential price once $\ghi\ll\Rmax$). Both lower bounds use blocks of bits with a hidden bias (Figure~\ref{fig:hidden-bias}(b), Appendix~\ref{app:log}), where all bits share the bias while the score sees it only through their average; these blocks also prove that linear dependence on $\Cgrad(\nu)$ in Theorem~\ref{thm:lsi} and in the connection scale is necessary. Moreover, Step~2 of Appendix~\ref{app:price-sharp} yields a fixed-model converse following \citet{KO}: for every model law $\nu$ on $\{-1,1\}^d$ that is not a point mass, with largest covariance eigenvalue $V_\nu$, the band price satisfies $\price\ge\frac12(1+V_\nu/\ghi^2)$ even for data laws $\mu$ arbitrarily close to $\nu$.

\subsection{Poincar\'e assumptions: total variation versus KL}\label{sec:results-poincare}
The bounds so far assume a finite log-Sobolev constant $\Cgrad(\nu)$. Under the weaker Poincar\'e inequality \eqref{eq:grad} (recall $2\CgradP\le\Cgrad$), a band of Gaussian levels is still sufficient in total variation, but KL divergence is no longer controlled.

\begin{theorem}[Poincar\'e estimates and a counterexample]\label{thm:poincare}
\begin{enumerate}[label=(\alph*)]
\item\label{it:poincare-tv} Let $\nu$ be a model law with $\CgradP(\nu)<\infty$. For every $d$, every data law $\mu$ and every level $0<\glo\le \Rmax$,
\begin{equation}\label{eq:tv-band}
\TV(p_{\glo},q_{\glo})\le\frac12\Big(1+\sqrt{2+2.64\,\CgradP(\nu)}\Big)\Big(\int_{\glo^2}^{2\Rmax^2}\err(\sigma)\,\de\sigma^2\Big)^{1/2}.
\end{equation}
\item\label{it:poincare-kl} There are laws $\mu,\nu$ on $\{-1,1\}^d$, along a sequence $d\to\infty$, with $\CgradP(\nu)\le\frac54$ such that, as $d\to\infty$,
\begin{enumerate}[label=(\roman*)]
\item $\TV(\mu,\nu)\to0$;
\item the errors over every bounded band vanish: $\int_0^{\ghi^2}\err(\sigma)\,\de\sigma^2\to0$ and $\int_0^{\thi}\errf(t)\,\de t\to0$ for all $0<\ghi,\thi<\infty$;
\item $\KL(p_{\ghi}\|q_{\ghi})\to\infty$ and $\KL(\mu_{\thi}\|\nu_{\thi})\to\infty$ for all $0<\ghi,\thi<\infty$;
\item $\err(\sigma)\to0$ for almost every $\sigma>0$, and $\errf(t)\to0$ for almost every $t>0$.
\end{enumerate}
\end{enumerate}
\end{theorem}

Part~\ref{it:poincare-tv} combines a Poincar\'e inequality for the noisy law (Proposition~\ref{prop:poincare-noisy}) with the Fisher information bound of \citet{GLWY}; Proposition~\ref{prop:tv-one} gives analogous single-level bounds. By part~\ref{it:poincare-kl}, no such bound exists for KL divergence over any bounded band or almost any single level: the counterexample uses a hidden bias with a truncated exponential law (keeping $\CgradP(\nu)\le\frac54$) and shifts a tiny mass far into the tail (Figure~\ref{fig:hidden-bias}(c)), barely changing score errors while driving KL divergence to infinity. Between the two assumptions lies the modified log-Sobolev inequality; Appendix~\ref{app:tv-poincare} (Table~\ref{tab:assumptions}) compares all three.

%%%%%%%%%%%%%%%%%%%%%%%%%%%%%%%%%%%%%%%%%%%%%%
%% Samplers
%%%%%%%%%%%%%%%%%%%%%%%%%%%%%%%%%%%%%%%%%%%%%%
\section{Sampling with learned scores}\label{sec:sampling}
We now answer the sampling question of Section~\ref{sec:question}: above which level a sampler forgets its errors, and how much the remaining errors accumulate. Because learned scores need not come from a single law, we compare the generated law directly with the data law $\mu$, applying the log-Sobolev bounds of Section~\ref{sec:proof} to $\mu$.

\subsection{Reverse samplers and score errors}\label{sec:sampler-def}
A sampler runs the reverse process from a high \emph{start level} down to a low \emph{stop level} using learned scores in place of the exact ones.

\paragraph{Gaussian noise}\phantomsection\label{sec:gauss-sampler} The exact reverse process runs $\sigma$ downward with drift $\nabla\log p_\sigma$ for the noisy data law \eqref{eq:p}. A \emph{sampler} replaces this drift by a learned score $\bh_\sigma(\vy)$, starting at level $\ghi$ from $\ph_{\ghi}$ on $\R^{dm}$ and stopping at $\glo$. With clock $u=\ghi^2-\sigma^2$ and $\sigma(u)=(\ghi^2-u)^{1/2}$, it follows
\begin{equation}\label{eq:gs-sde}
\de \rmZ_u=\bh_{\sigma(u)}(\rmZ_u)\,\de u+\de \rmW_u,\qquad0\le u\le\ghi^2-\glo^2,\qquad \rmZ_0\sim\ph_{\ghi},
\end{equation}
where $\rmW$ is a Brownian motion. We write $\ph_\sigma$ for the law of $\rmZ_u$ at level $\sigma=\sigma(u)$, so the output has law $\ph_{\glo}$. Our \emph{standing assumptions} are that $\bh_\sigma(\vy)$ is measurable in $(\sigma,\vy)$ with at most linear growth in $\vy$ uniformly on $[\glo,\ghi]$, and that $\ph_{\ghi}$ has finite second moment and $\KL(\ph_{\ghi}\|p_{\ghi})<\infty$.

\paragraph{Uniform noise} At noise time $t$, the exact reverse process moves from $\vy$ to $\vy^{i,a}$ ($a\ne\evy_i$) at rate
\begin{equation}\label{eq:sampler-def}
\rate_{i,a}(t,\vy)=\frac2{|\sA|}\,\frac{\mu_t(\vy^{i,a})}{\mu_t(\vy)} .
\end{equation}
A sampler uses measurable, bounded learned rates $\rateh_{i,a}(t,\vy)\ge0$ on $[\tlo,\thi]$ ($\tlo>0$), starting at time $\thi$ from $\muh_\thi$ on $\sS$ and stopping at $\tlo$; we write $\muh_t$ for its law at noise time $t$, with output law $\muh_{\tlo}$.

\paragraph{Score errors} Training averages errors under the noisy data law, whereas a sampler visits its own samples. For Gaussian noise we use the error \emph{on the sampler's own samples},
\begin{equation}\label{eq:errsg}
\errsg(\sigma)=\E_{\ph_\sigma}\big|\bh_\sigma-\nabla\log p_\sigma\big|^2 ,
\end{equation}
and for uniform noise we use both the sampler-side error and the \emph{training error} (the excess score-entropy loss \citep{Lou}, extending \eqref{eq:errf}),
\begin{equation}\label{eq:errs}
\errs(t)=\E_{\vy\sim\muh_t}\sum_{i,\,a\ne\evy_i}\psid(\rateh_{i,a}\,|\,\rate_{i,a}),\qquad
\errf(t)=\E_{\vy\sim\mu_t}\sum_{i,\,a\ne\evy_i}\psid(\rate_{i,a}\,|\,\rateh_{i,a}),
\end{equation}
with rates evaluated at $(t,\vy)$. Sampler-side errors yield KL bounds, while the training error yields a total variation bound.

\subsection{Forgetting in KL divergence: Gaussian noise}\label{sec:own-samples}
The connection scale $\smu$ of the data law (Corollary~\ref{lem:gs-lsi}, \eqref{eq:gs-a}) sets the variance above which errors are forgotten. For a run from $\ghi$ down to $\glo$, define the cutoff $\sct$ and weight $\wgt$ by
\begin{equation}\label{eq:gs-cut}
\sct^2=\min\big\{\max\{\glo^2,4\smu\},\,\ghi^2\big\},\qquad \wgt(\sigma)=\min\Big\{1,\sqrt{\frac{\sct^2+\smu}{\sigma^2+\smu}}\Big\}.
\end{equation}

\begin{theorem}[KL divergence, Gaussian noise]\label{thm:gauss-sampler}
Suppose $\Cgrad(\mu)<\infty$. Then in every dimension, with $\sct$ and $\wgt$ of \eqref{eq:gs-cut},
\begin{equation}\label{eq:gs-weighted}
\KL(\ph_{\glo}\|p_{\glo})\le\wgt(\ghi)\,\KL(\ph_{\ghi}\|p_{\ghi})+\frac12\int_{\glo^2}^{\sct^2}\errsg(\sigma)\,\de\sigma^2+\int_{\sct^2}^{\ghi^2}\wgt(\sigma)\,\errsg(\sigma)\,\de\sigma^2 .
\end{equation}
If in addition $\sigma^2\,\errsg(\sigma)\le\epsilon^2$ for all $\sigma\in[\glo,\ghi]$, then
\begin{equation}\label{eq:gs-unified}
 \KL(\ph_{\glo}\|p_{\glo})\le \wgt(\ghi)\,\KL(\ph_{\ghi}\|p_{\ghi})+\epsilon^2\left[\log\frac{\sct}{\glo}+\frac52\big(1-\wgt(\ghi)\big)\right].
\end{equation}
\end{theorem}

\begin{figure}[t]
\centering
\includegraphics[width=\textwidth]{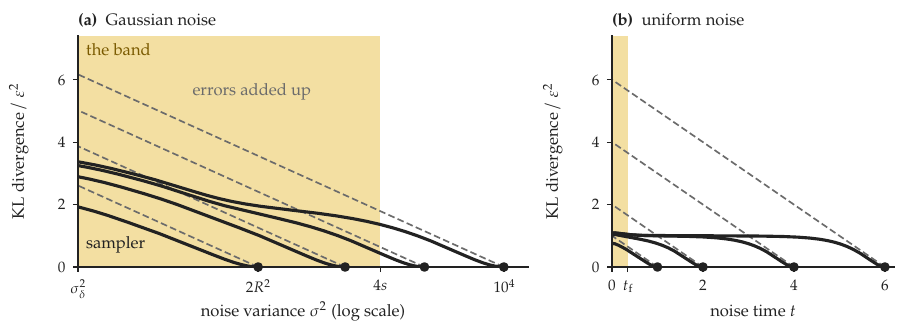}
\caption{\emph{A sampler forgets high-noise errors.} The data law is that of Figure~\ref{fig:scheme}; learned scores push towards the rare sequence with $\sigma^2\errsg(\sigma)=\epsilon^2$ in (a) and $\errs(t)=\epsilon^2$ in (b) at every level. (a,\,b)~Solid: KL divergence between the sampler law and the noisy data along runs started without error at four levels (dots), moving right to left; dashed: cumulative score errors along the same runs. Longer runs incur more total error yet end at nearly the same KL divergence. Gold shading marks the sampling bands of Figure~\ref{fig:answer}(e,\,f).}
\label{fig:accumulation}
\end{figure}

In \eqref{eq:gs-weighted}, errors inside $[\glo,\sct]$ count in full, whereas errors above $\sct$ and the starting error are discounted by $2\wgt(\sigma)\asymp1/\sigma$ and $\wgt(\ghi)$ (Figures~\ref{fig:answer}(e) and~\ref{fig:accumulation}(a)). Under the uniform error bound \eqref{eq:gs-unified} with $\glo^2\le4\smu\le\ghi^2$, the band contributes $\epsilon^2\log(2\sqrt{\smu}/\glo)$ and all higher levels together at most $\frac52\epsilon^2$, replacing the $\epsilon^2\log(\ghi/\glo)$ of naive summation; raising $\ghi$ to suppress the $d\Rmax^2/(2\ghi^2)$ initialization error (Appendix~\ref{app:gs-start}) therefore does not inflate the score-error bound. The proof (Appendix~\ref{app:gauss-sampler}) adapts \citet{YW} and \citet[Theorem~4.3]{Dup}, supplying the noisy log-Sobolev inequality via Corollary~\ref{lem:gs-lsi}.

\subsection{Forgetting in KL divergence: uniform noise}\label{sec:own-samples-unif}
The same argument applies to uniform noise via Proposition~\ref{prop:survival}\ref{it:surv-lsi}, where the survival factor $\surv_t$ (defined in Proposition~\ref{prop:survival}) reduces the data term $\surv_t^2\,\Cgrad(\mu)$ below $\kk$ after the \emph{forgetting time} $\tf$. For a run from $\thi$ down to $\tlo$, define $\tf$, the band endpoint $\tct$, and the weight $\wgt$ by
\begin{equation}\label{eq:weight}
\begin{gathered}
\tf=\tfrac12\log\Big(1+\tfrac{|\sA|}2\sqrt{\Cgrad(\mu)/\kk}\Big),\\
\tct=\min\{\tlo+\tf,\,\thi\},\qquad \wgt(t)=\min\big\{1,\,e^{-(t-\tlo-\tf)/(2\kk)}\big\}.
\end{gathered}
\end{equation}
If $\Cgrad(\mu)=\infty$, then $\tf=\infty$ and $\wgt=1$.

\needspace{12\baselineskip}%
\begin{theorem}[KL divergence, uniform noise]\label{thm:forget-KL}
Let $\muh_\thi$ have full support. Then, with $\tct$ and $\wgt$ of \eqref{eq:weight},
\begin{equation}\label{eq:forget-KL}
\KL(\muh_{\tlo}\|\mu_{\tlo})\le \wgt(\thi)\,\KL(\muh_\thi\|\mu_\thi)+\int_{\tlo}^{\tct}\errs(t)\,\de t+2\int_{\tct}^\thi\wgt(t)\,\errs(t)\,\de t .
\end{equation}
If $\Cgrad(\mu)<\infty$ and $\errs(t)\le\epsilon^2$ for all $t\in[\tlo,\thi]$, the two integrals add up to at most
\[
(\tf+4\kk)\,\epsilon^2\le\Big(\tfrac14\log\big(1+\Cgrad(\mu)\big)+\tfrac92\log(2|\sA|)\Big)\,\epsilon^2 ,
\]
however large $\thi$ is.
\end{theorem}

Errors inside $[\tlo,\tct]$ count in full, while earlier errors are discounted by $2\wgt(t)$ (Figures~\ref{fig:answer}(f) and~\ref{fig:accumulation}(b)) and contribute at most $4\kk\,\epsilon^2$ overall, avoiding the naive $\epsilon^2\thi$ growth with $\thi\asymp\log d$ \citep{Conf}. Appendix~\ref{app:forget-KL} gives the proof, and Lemma~\ref{lem:start-stop} (Appendix~\ref{app:start-stop}) bounds uniform initialization and early stopping.

\subsection{Total variation under the training error}\label{sec:training-error}
To bound sampling error directly under the training error rather than along the sampler's trajectory, we pass from KL divergence to total variation. For Gaussian noise, \citet{GMRR} obtain such a bound, which becomes dimension-free for discrete data via Proposition~\ref{prop:poincare-noisy} (Appendix~\ref{app:gs-start}, Corollary~\ref{prop:gs-tv}); for uniform noise we prove an analogous bound requiring only the Poincar\'e inequality \eqref{eq:grad}.

\needspace{11\baselineskip}%
\begin{theorem}[Total variation, under the training error]\label{thm:forget-TV}
Let $\CgradP(\mu)<\infty$ and $\Cbar=\max\{2\,\CgradP(\mu),1\}$. Suppose that for some $\epsilon,M\ge0$ and all $t\in[\tlo,\thi]$
\[
\errf(t)\le\epsilon^2\qquad\text{and}\qquad\rateh_{i,a}(t,\cdot)\ge e^{-M}\,\rate_{i,a}(t,\cdot)\ \text{ for all }i,a.
\]
Then
\[
\TV(\muh_{\tlo},\mu_{\tlo})\le\TV(\muh_\thi,\mu_\thi)+\frac\epsilon2\sqrt{(2+M)\big(\tfrac12\log\Cbar+\tfrac52\big)}+\epsilon^2(\thi-\tlo).
\]
\end{theorem}

Here the leading term is independent of run length---with forgetting time $\frac12\log\Cbar$ ($\Cbar\le\max\{\Cgrad(\mu),1\}$) arising from variance decay of test functions along the reverse process via Proposition~\ref{prop:survival}\ref{it:surv-poincare} (Appendix~\ref{app:forget-TV}, following \citet{GMRR})---whereas naive summation gives $\epsilon\sqrt{(\thi-\tlo)/2}$. Only the second-order term $\epsilon^2(\thi-\tlo)$ grows with run length. Table~\ref{tab:sampler-errors} summarizes all three sampler bounds.

\begin{table}[!ht]
\centering\small\renewcommand{\arraystretch}{1.25}\setlength{\tabcolsep}{4pt}
\begin{tabular}{@{}lllll@{}}
\toprule
Bound & Noise & Error on & Assumption & Logarithmic term\\
\midrule
$\KL$ (Thm.~\ref{thm:gauss-sampler}) & Gaussian & sampler samples & $\Cgrad(\mu)<\infty$ & $\tfrac12\epsilon^2\log(4\smu/\glo^2)$\\
$\KL$ (Thm.~\ref{thm:forget-KL}) & uniform & sampler samples & $\Cgrad(\mu)<\infty$ & $\tfrac14\epsilon^2\log(1+\Cgrad(\mu))$\\
$\TV$ (Thm.~\ref{thm:forget-TV}) & uniform & noisy data (training) & $\CgradP(\mu)<\infty$ & $\bigO(\epsilon\sqrt{(2+M)(1+\log\Cbar)})$\\
\bottomrule
\end{tabular}
\caption{The bounds of this section. The error is $\errsg$ of \eqref{eq:errsg} in the first row, and $\errs$ and $\errf$ of \eqref{eq:errs} in the other two. The last column shows how the bound depends on the data law if the error is at most $\epsilon^2$ at every level. For Gaussian noise this error is multiplied by $\sigma^2$, and $\glo^2\le4\smu\le\ghi^2$. The logarithm is necessary in all three rows (Theorem~\ref{thm:log}).}
\label{tab:sampler-errors}
\end{table}

% The figure stands before the subsection, so that it does not cut the long statement of the theorem.
\begin{figure}[t]
\centering
\includegraphics[width=\textwidth]{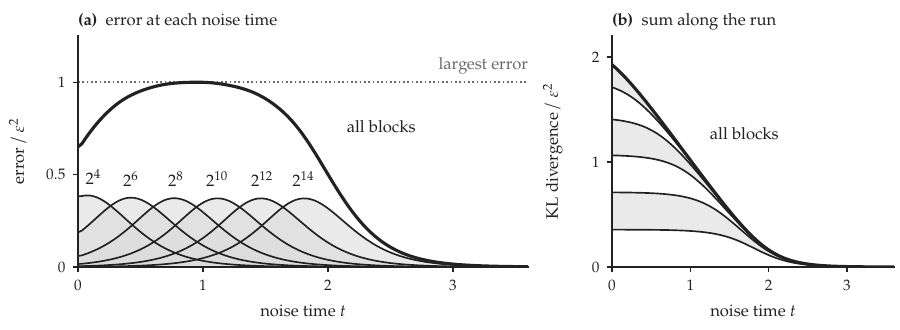}
\caption{\emph{The error is small at every noise time, but the errors of all blocks add up.} The data law has six independent blocks of $2^4,2^6,\dots,2^{14}$ bits, each with its own hidden bias, and the sampler has the exact rates of a model law with slightly different biases (Definition~\ref{def:block} with tilt parameter $a=0.1$). (a)~The error $\errs(t)$ of each block (thin, with its number of bits) and of all blocks together (thick), divided by its largest value $\epsilon^2$. A block of $b$ bits shows its bias around one noise time, which grows like $\frac14\log b$. (b)~The KL divergence along the run, from right to left. Each layer is one block, the largest at the bottom. All but the smallest blocks add about the same amount, and their number is of order $\log\Cgrad(\mu)$.}
\label{fig:logarithm}
\end{figure}

\subsection{Necessity of logarithmic accumulation}\label{sec:log}
The logarithm in the three theorems reflects the width of the active noise band and cannot be removed: different coordinates can reveal their errors at different noise scales. In Figures~\ref{fig:logarithm} and~\ref{fig:hidden-bias}(b), each block exhibits its bias around a scale set by its length, so only a few blocks contribute at any single level, yet their errors accumulate across the full run.

\needspace{7\baselineskip}%
\begin{theorem}[The logarithm is necessary]\label{thm:log}
Let the letters be bits.
\begin{enumerate}[label=(\alph*)]
\item\label{it:log-gauss} \emph{KL divergence, Gaussian noise.} For all $\epsilon,\glo,\delta>0$ there are constants $c_1=c_1(\epsilon,\delta)$ and $c_2=c_2(\epsilon,\delta,\glo)$ such that for every $\Cst\ge c_2$ there are laws $\mu,\nu$ on $\{-1,1\}^d$ with $\Cgrad(\mu)\le\Cst$, $d\le c_1\Cst$ and the following property. For every $\ghi>\glo$ the sampler with the exact scores of $\nu$ and the start $\ph_{\ghi}=q_{\ghi}$ satisfies
\[
\sigma^2\,\errsg(\sigma)\le\epsilon^2\ \text{ for all }\sigma\in[\glo,\ghi],\qquad\KL(\ph_{\glo}\|p_{\glo})\ge\big(\tfrac12-\delta\big)\,\epsilon^2\log\Cst .
\]
\item\label{it:log-kl} \emph{KL divergence, uniform noise.} For all $\epsilon,\tlo,\delta>0$ there are constants $c_1=c_1(\epsilon,\delta)$ and $c_2=c_2(\epsilon,\delta,\tlo)$ such that for every $\Cst\ge c_2$ there are laws $\mu,\nu$ on $\{-1,1\}^d$ with $\Cgrad(\mu)\le\Cst$, $d\le c_1\Cst$ and the following property. For every $\thi>\tlo$ the sampler with the exact rates of $\nu$ and the start $\muh_\thi=\nu_\thi$ satisfies
\[
\errs(t)\le\epsilon^2\ \text{ for all }t\in[\tlo,\thi],\qquad\KL(\muh_{\tlo}\|\mu_{\tlo})\ge\big(\tfrac14-\delta\big)\,\epsilon^2\log\Cst .
\]
\item\label{it:log-tv} \emph{Total variation, uniform noise.} There is an absolute constant $c>0$ such that for all $0<\epsilon\le1$, $\tlo>0$ and $\Cst\ge2$ there are laws $\mu,\nu$ on $\{-1,1\}^d$ with $\Cgrad(\mu)\le\Cst$, $d\le20\,\Cst$ and the following property. For all $\thi\ge \tlo+\frac14\log\Cst+2.4$ the sampler with the exact rates of $\nu$ and the start $\muh_\thi=\mu_\thi$ satisfies $\rateh_{i,a}\ge\frac56\,\rate_{i,a}$ for all $i,a$ and
\[
\errf(t)\le\epsilon^2\ \text{ for all }t\in[\tlo,\thi],\qquad\TV(\muh_{\tlo},\mu_{\tlo})\ge c\,\min\big\{1,\,e^{-2\tlo}\epsilon\sqrt{\log\Cst}\big\}.
\]
\end{enumerate}
\end{theorem}

Parts~\ref{it:log-gauss} and~\ref{it:log-kl} show that the leading logarithmic coefficients $\frac12$ in Theorem~\ref{thm:gauss-sampler} and $\frac14$ in Theorem~\ref{thm:forget-KL} are optimal, while part~\ref{it:log-tv} matches the leading order of Theorem~\ref{thm:forget-TV}. These correlated-bit blocks carry the multi-scale Gaussian construction of \citet[Proposition~1.5]{GMRR} over to discrete data (Appendix~\ref{app:log-necessary}).

%%%%%%%%%%%%%%%%%%%%%%%%%%%%%%%%%%%%%%%%%%%%%%
%% The new inequality
%%%%%%%%%%%%%%%%%%%%%%%%%%%%%%%%%%%%%%%%%%%%%%
\section{Dimension-free log-Sobolev inequalities for noisy discrete data}\label{sec:proof}
The results of Sections~\ref{sec:learning} and~\ref{sec:sampling} rest on our dimension-free log-Sobolev bounds for the noisy law. We now state these bounds in full and prove them by comparing Gaussian noise with uniform noise in three steps; the longer proofs are in Appendices~\ref{app:alphabet} and~\ref{app:contraction-gauss}.

\needspace{13\baselineskip}% the theorem stays on one page, not cut by a table
\subsection{Gaussian log-Sobolev bound and connection scale}\label{sec:lsi}
\begin{theorem}[Log-Sobolev inequality for noisy discrete data]\label{thm:lsi}
Let $\nu$ be a law on $\sS$ with $\Cgrad(\nu)<\infty$, and let $q_\sigma$ be the law of $(\vv_{\rX_i}+\sigma\rmG_i)_{i\le d}$ with $\rmX\sim\nu$. For every level $\sigma>0$ and every smooth compactly supported function $f$,
\begin{equation}\label{eq:lsi-noisy}
\Ent_{q_\sigma}(f^2)\le \Abd(\sigma)\,\E_{q_\sigma}|\nabla f|^2,\qquad
\Abd(\sigma)=4\sigma^2\,\Big[1+\big(e^{\Rmax^2/\sigma^2}+1\big)\big(\Cgrad(\nu)+\kk\big)\Big].
\end{equation}
\end{theorem}

In high dimension, neither the exponent $\Rmax^2/\sigma^2$ (Theorem~\ref{thm:lower}) nor the linear dependence on $\Cgrad(\nu)$ (Section~\ref{sec:band-sharp}) can be improved. For larger $\sigma$, subadditivity under Gaussian convolution yields the \emph{connection scale} $\smu$ (and identically $\snu$ for $\nu$), beyond which $\CLS(p_\sigma)\le4\sigma^2$.

\begin{corollary}[The connection scale]\label{lem:gs-lsi}
For $0<\bar\sigma\le\sigma$ we have $\CLS(p_\sigma)\le\CLS(p_{\bar\sigma})+2(\sigma^2-\bar\sigma^2)$. Hence, if $\mu$ is a law on $\sS$ with $\Cgrad(\mu)<\infty$, then for every $d$ and every $\sigma\ge \Rmax$
\begin{equation}\label{eq:gs-a}
\CLS(p_\sigma)\le2(\sigma^2+\smu),\qquad \smu=\Rmax^2\big[1+2(e+1)(\Cgrad(\mu)+\kk)\big],
\end{equation}
and identically $\CLS(q_\sigma)\le2(\sigma^2+\snu)$ with $\snu=\Rmax^2[1+2(e+1)(\Cgrad(\nu)+\kk)]$ for a model law $\nu$.
\end{corollary}

A dimension-free bound on $\CLS(q_\sigma)$ requires a log-Sobolev inequality for the clean law---a Poincar\'e inequality does not suffice (Theorem~\ref{thm:poincare}\ref{it:poincare-kl}); Table~\ref{tab:examples} in Appendix~\ref{app:examples} lists examples with finite $\Cgrad$.

\subsection{Proof strategy: from entropy contraction to channel comparison}\label{sec:outline}
Let $\rmX\sim\nu$ and let $\rmY$ be $\rmX$ after Gaussian noise of level $\sigma$, so that $\rmY\sim q_\sigma$, a Gaussian mixture with one component per sequence. Writing $\Ent(\rU)$ and $\Var(\rU)$ for the entropy and variance of a random variable $\rU$, the chain rule splits the entropy of any function $f(\rmY)\ge0$ into within-component and between-component terms:
\[
\Ent\big(f(\rmY)\big)=\E\big[\Ent(f(\rmY)\mid\rmX)\big]+\Ent\big(\E[f(\rmY)\mid\rmX]\big).
\]
Each component is Gaussian with log-Sobolev constant $2\sigma^2$, so the first term is controlled directly by the gradient. It therefore suffices to bound the between-component entropy by a strict fraction of the total,
\begin{equation}\label{eq:outline-entropy}
\Ent\big(\E[f(\rmY)\mid\rmX]\big)\le\contr\,\Ent\big(f(\rmY)\big),
\end{equation}
for some $\contr<1$ depending only on $\sigma$, the alphabet and $\Cgrad(\nu)$. Applied to $f^2$, this gives $\CLS(q_\sigma)\le2\sigma^2/(1-\contr)$.

Applying the discrete inequality \eqref{eq:grad} of $\nu$ directly to the left side of \eqref{eq:outline-entropy} loses a factor depending on the ratios $\nu(\vx)/\nu(\vx^{i,a})$ of neighbouring masses. These ratios are bounded for the Ising models of \citet{GMP}, but can be infinite in general, excluding laws with hard constraints.

\begin{figure}[t]
\centering
\includegraphics[width=\textwidth]{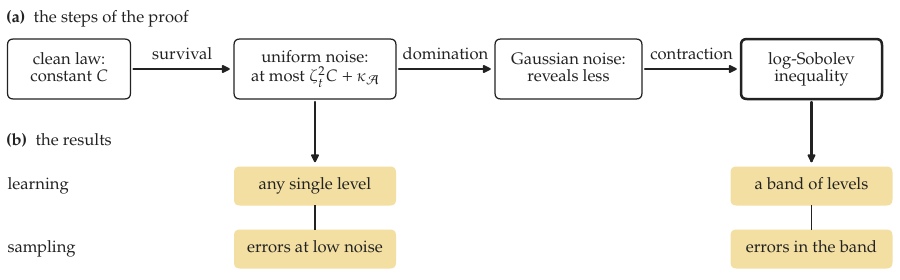}
\caption{\emph{Three steps give the log-Sobolev inequality, and for uniform noise the first step is enough.} (a)~Survival bounds the constant after uniform noise, domination compares the two noises, and contraction turns the comparison into an inequality for Gaussian noise. (b)~The levels that are enough for learning, and the errors that count in full for a sampler, as in Figure~\ref{fig:answer}. The results for uniform noise use only the first step, for the constant that each of them needs (Theorems~\ref{thm:cut-flip}, \ref{thm:forget-KL} and~\ref{thm:forget-TV}). Those for Gaussian noise use all three (Theorems~\ref{thm:band} and~\ref{thm:gauss-sampler}).}
\label{fig:roadmap}
\end{figure}

We therefore pass to a dual form of \eqref{eq:outline-entropy}. Writing $\|\rZ\|_p=(\E|\rZ|^p)^{1/p}$, duality (Appendix~\ref{app:alpha-contraction}, Lemma~\ref{lem:duality}) shows that \eqref{eq:outline-entropy} follows once every function $g\ge0$ on $\sS$ satisfies
\begin{equation}\label{eq:outline-norm}
\big\|\E[g(\rmX)\mid\rmY]\big\|_2\le\|g(\rmX)\|_{p_0}\qquad\text{with}\quad p_0=2\contr<2.
\end{equation}
In this form, the noise enters only through the second moment of the posterior mean $\E[g(\rmX)\mid\rmY]$, which can be compared across channels. Let $\rmX_t$ be $\rmX$ after uniform noise for time $t$, with law $\nu_t$. As shown in Figure~\ref{fig:roadmap}(a), Section~\ref{sec:steps} proves \eqref{eq:outline-norm} in three steps---survival of the discrete log-Sobolev constant along $\nu_t$, domination of Gaussian noise by uniform noise at a matching time $t_r$, and contraction along the uniform channel---giving
\begin{equation}\label{eq:outline-chain}
\big\|\E[g(\rmX)\mid\rmY]\big\|_2\le\big\|\E[g(\rmX)\mid\rmX_{t_r}]\big\|_2\le\|g(\rmX)\|_{p_0} .
\end{equation}

\subsection{Survival, domination, and entropy contraction}\label{sec:steps}
\paragraph{Survival} All three steps hold for an arbitrary law $\lambda$ on $\sS$. Under uniform noise, both $\lambda$ and $\lambda_t$ live on $\sS$, and the constants $\Cgrad$ and $\CgradP$ survive the noise.

\needspace{10\baselineskip}% the statement stays on one page, not cut by a figure
\begin{proposition}[Survival]\label{prop:survival}
Let $\lambda$ be a law on $\sS$ and $t>0$, and set $\surv_t=|\sA|/(|\sA|-2+2e^{2t})$ (which decreases from $1$ to $0$ as $t\to\infty$).
\begin{enumerate}[label=(\alph*)]
\item\label{it:surv-lsi} If $\Cgrad(\lambda)<\infty$, then
\begin{equation}\label{eq:B}
\Cgrad(\lambda_t)\le \Cgrad_t,\qquad \Cgrad_t:=\surv_t^2\,\Cgrad(\lambda)+\kk\le \Cgrad(\lambda)+\kk .
\end{equation}
For bits ($|\sA|=2$), $\surv_t=\keep_t$ and $\kk$ improves to $\frac12$, giving $\Cgrad(\lambda_t)\le\keep_t^2\,\Cgrad(\lambda)+\frac12$.
\item\label{it:surv-poincare} If $\CgradP(\lambda)<\infty$, then $\CgradP(\lambda_t)\le\keep_t\surv_t\,\CgradP(\lambda)+\frac12(1-\keep_t)\le\max\{\CgradP(\lambda),\frac12\}$.
\end{enumerate}
\end{proposition}

Such bounds hold because uniform noise and the energy \eqref{eq:energy} both act coordinate by coordinate (Appendix~\ref{app:alpha-survival}); part~\ref{it:surv-lsi} is the origin of the factor $\Cgrad(\nu)+\kk$ in Theorem~\ref{thm:lsi}.

\paragraph{Domination} The argument for survival does not apply to Gaussian noise, because the noisy points are no longer sequences. The two noises can be compared, however, through the information that their outputs contain about the clean sequence $\rmX$. Both are examples of a \emph{memoryless channel}: given $\rmX$, the outputs $\rY_1,\dots,\rY_d$ are independent, and $\rY_i$ has a law $Q_{i,a}$ that depends only on the letter $a=\rX_i$. The output is informative about the letter if these laws differ much from one letter to another. We therefore define the \emph{strength} of the coordinate $i$ as the largest $\chisq$ divergence between two of its output laws,
\begin{equation}\label{eq:strength}
\max_{a\ne b}\chisq(Q_{i,a}\|Q_{i,b}),\qquad\text{where}\quad\chisq(P\|Q)=\E_Q\Big[\Big(\frac{\de P}{\de Q}-1\Big)^2\Big] .
\end{equation}
For Gaussian noise of level $\sigma$, a direct calculation gives $\chisq(\Normal(\vv_a,\sigma^2\id)\,\|\,\Normal(\vv_b,\sigma^2\id))=e^{|\vv_a-\vv_b|^2/\sigma^2}-1\le e^{\Rmax^2/\sigma^2}-1$ (Appendix~\ref{app:two-noises}, Lemma~\ref{lem:gauss-chi}), which is the origin of the exponential in Theorem~\ref{thm:lsi}.

We compare a channel of bounded strength with uniform noise that keeps a letter with probability $r$ and otherwise replaces it by a uniform one. If every coordinate has strength at most $\strg$, a suitable probability is
\begin{equation}\label{eq:r}
r=2\big/\big(1+\sqrt{1+4/\strg}\,\big).
\end{equation}

\needspace{8\baselineskip}% the statement stays on one page, not cut by a figure
\begin{proposition}[Domination]\label{prop:domination}
Let every coordinate have strength at most $\strg\in(0,\infty)$, and let $\rmX'$ be $\rmX$ after uniform noise that keeps each letter with probability $r$, as in \eqref{eq:r}.
Then for every law $\lambda$ of $\rmX$ and every function $g$, $\E\,\Var(g(\rmX)\mid\rmY)\ge\E\,\Var(g(\rmX)\mid\rmX')$, that is,
\begin{equation}\label{eq:main-compare}
\big\|\E[g(\rmX)\mid\rmY]\big\|_2\le\big\|\E[g(\rmX)\mid\rmX']\big\|_2 .
\end{equation}
\end{proposition}

\begin{figure}[t]
\centering
\includegraphics[width=\textwidth]{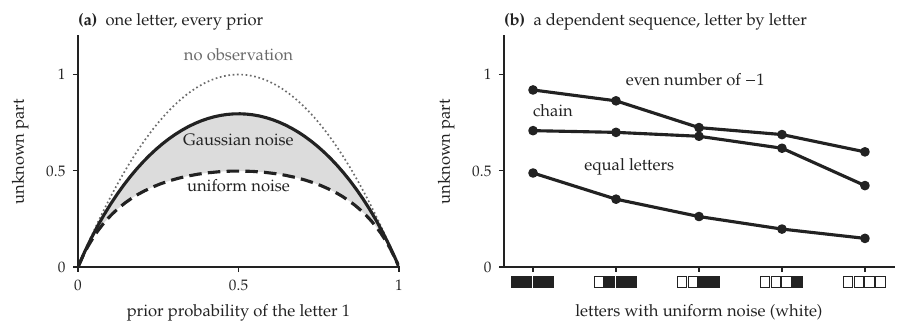}
\caption{\emph{Uniform noise at a suitable level reveals more than Gaussian noise, whatever the law.} Gaussian noise has the variance $\sigma^2=4$, and uniform noise keeps a bit with the probability $r=0.71$ of \eqref{eq:r}. (a)~One bit $\xi$, for every prior: the mean conditional variance of $\xi$ given its noisy copy (Appendix~\ref{app:alpha-domination}, Lemma~\ref{lem:onebit}). (b)~Four dependent bits: the share of the variance of a function $g(\rmX)$ that stays unknown when the letters are switched from Gaussian noise (black) to uniform noise (white) one at a time. Every step lowers it, as in the proof of Proposition~\ref{prop:domination}. The three laws are described in Appendix~\ref{app:conventions}.}
\label{fig:domination}
\end{figure}

Because $\rmX'$ has the law of $\rmX_{t_r}$ at $t_r=-\frac12\log r$, \eqref{eq:main-compare} gives the first inequality in \eqref{eq:outline-chain}. Appendix~\ref{app:alpha-domination} proves Proposition~\ref{prop:domination} by establishing the one-letter comparison for every prior (Lemma~\ref{lem:onebit}, Figure~\ref{fig:domination}(a)) and switching one coordinate at a time via the ``less noisy'' order (\citealp[Proposition~5]{SR}; \citealp[Proposition~16]{PW}; Figure~\ref{fig:domination}(b)).

\paragraph{Contraction} The last step combines survival and domination to yield the contraction \eqref{eq:outline-entropy} for every memoryless channel of bounded strength.

\needspace{12\baselineskip}% the theorem stays on one page, not cut by a figure
\begin{theorem}[Entropy contraction]\label{thm:transfer}
Let $\rmX$ have a law $\lambda$ with $\Cgrad(\lambda)<\infty$, and let $\rmY$ be the output of a memoryless channel whose coordinates have strength at most $\strg\in(0,\infty)$. There is a constant
\[
\K\le2+2\,(\strg+2)\,\big(\Cgrad(\lambda)+\kk\big)
\]
such that for every $f\ge0$ with $\Ent(f(\rmY))<\infty$,
\begin{align}
\Ent\big(f(\rmY)\big)&\le\K\;\E\big[\Ent(f(\rmY)\mid\rmX)\big],\label{eq:factorization}\\
\Ent\big(\E[f(\rmY)\mid\rmX]\big)&\le\contr\;\Ent\big(f(\rmY)\big),\qquad\contr=1-\frac1\K.\label{eq:contraction}
\end{align}
\end{theorem}

Appendix~\ref{app:alpha-contraction} proves the second inequality in \eqref{eq:outline-chain} by raising the norm exponent from $p_0$ to $2$ along the uniform noise via the argument of \citet{Gro}, controlled by \eqref{eq:B}, and completes Theorem~\ref{thm:transfer} by duality and the chain rule.

\subsection{Proofs of Theorem~\ref{thm:lsi} and Corollary~\ref{lem:gs-lsi}}\label{sec:lsi-proof}
\begin{proof}[Proof of Theorem~\ref{thm:lsi}]
Let $\rmX\sim\nu$ and $\rmY=(\vv_{\rX_i}+\sigma\rmG_i)_{i\le d}$, so that $\rmY\sim q_\sigma$. As noted in Section~\ref{sec:steps}, Gaussian noise is a memoryless channel of strength at most $\strg=e^{\Rmax^2/\sigma^2}-1$, so Theorem~\ref{thm:transfer} gives \eqref{eq:factorization} with
\begin{equation}\label{eq:K-gauss}
\K\le2+2\,\big(e^{\Rmax^2/\sigma^2}+1\big)\big(\Cgrad(\nu)+\kk\big).
\end{equation}
Let $f$ be smooth with compact support. Conditionally on $\rmX$, $\rmY$ is Gaussian with covariance $\sigma^2\id$ and log-Sobolev constant $2\sigma^2$, so \eqref{eq:factorization} yields
\[
\Ent\big(f(\rmY)^2\big)\le\K\,\E\big[\Ent(f(\rmY)^2\mid\rmX)\big]\le2\sigma^2\,\K\,\E_{q_\sigma}|\nabla f|^2 .
\]
Substituting \eqref{eq:K-gauss} gives $2\sigma^2\,\K\le\Abd(\sigma)$.
\end{proof}

\begin{proof}[Proof of Corollary~\ref{lem:gs-lsi}]
\emph{Step 1: more noise adds its own constant.} Let $s=\sigma^2-\bar\sigma^2$. Then $p_\sigma$ is the law of $\rmY+\sqrt s\,\rmG$ with $\rmY\sim p_{\bar\sigma}$ and an independent standard Gaussian vector $\rmG$. Let $f$ be smooth with compact support, and put $F(\vy,\vg)=f(\vy+\sqrt s\,\vg)$. By tensorization of entropy for the independent pair $(\rmY,\rmG)$,
\[
\Ent(F^2)\le\E\big[\Ent_\rmY(F^2)\big]+\E\big[\Ent_\rmG(F^2)\big]\le\CLS(p_{\bar\sigma})\,\E|\nabla_\vy F|^2+2\,\E|\nabla_\vg F|^2 ,
\]
where $\Ent_\rmY$ and $\Ent_\rmG$ denote entropies in one variable with the other fixed. Since $\nabla_\vy F=\nabla f(\vy+\sqrt s\,\vg)$ and $\nabla_\vg F=\sqrt s\,\nabla f(\vy+\sqrt s\,\vg)$, this yields $\Ent_{p_\sigma}(f^2)\le(\CLS(p_{\bar\sigma})+2s)\,\E_{p_\sigma}|\nabla f|^2$.

\emph{Step 2: the connection scale.} Taking $\bar\sigma=\Rmax$, Theorem~\ref{thm:lsi} for $\mu$ gives $\CLS(p_\Rmax)\le4\Rmax^2[1+(e+1)(\Cgrad(\mu)+\kk)]=2\Rmax^2+2\smu$. Hence $\CLS(p_\sigma)\le2\Rmax^2+2\smu+2(\sigma^2-\Rmax^2)=2(\sigma^2+\smu)$ for every $\sigma\ge\Rmax$, and identically for $\nu$.
\end{proof}

%%%%%%%%%%%%%%%%%%%%%%%%%%%%%%%%%%%%%%%%%%%%%%
%% Discussion
%%%%%%%%%%%%%%%%%%%%%%%%%%%%%%%%%%%%%%%%%%%%%%
\section{Discussion}\label{sec:discussion}
We have determined which noise levels matter for diffusion on discrete data. For learning under Gaussian noise, they form a band from the rounding scale to the diameter of the alphabet; for sampling, the upper end is the connection scale, above which errors are forgotten. Under uniform noise, any single level suffices for learning. All of these results stem from one phenomenon: once single-letter replacements connect the clean law, the log-Sobolev constant of the noisy law stays dimension-free from the single-letter scale upward.

\section*{AI usage}
Large language models were used to assist with developing mathematical arguments, checking proof correctness and clarity, plotting figures and literature searches.

%%%%%%%%%%%%%%%%%%%%%%%%%%%%%%%%%%%%%%%%%%%%%%
%%               Bibliography               %%
%%%%%%%%%%%%%%%%%%%%%%%%%%%%%%%%%%%%%%%%%%%%%%
\clearpage
\printbibliography

@article{BGMZ, author={Bardet, Jean-Baptiste and Gozlan, Natha{\"e}l and Malrieu, Florent and Zitt, Pierre-Andr{\'e}}, title={Functional inequalities for {G}aussian convolutions of compactly supported measures: explicit bounds and dimension dependence}, journal={Bernoulli}, volume={24}, year={2018}, pages={333--353}}

@article{CCN, author={Chen, Hong-Bin and Chewi, Sinho and Niles-Weed, Jonathan}, title={Dimension-free log-{S}obolev inequalities for mixture distributions}, journal={J. Funct. Anal.}, volume={281}, year={2021}, note={Paper No. 109236}}

@article{DSC, author={Diaconis, Persi and Saloff-Coste, Laurent}, title={Logarithmic {S}obolev inequalities for finite {M}arkov chains}, journal={Ann. Appl. Probab.}, volume={6}, year={1996}, pages={695--750}}

@article{BB, author={Bauerschmidt, Roland and Bodineau, Thierry}, title={A very simple proof of the {LSI} for high temperature spin systems}, year={2019}, journal={Journal of Functional Analysis}, volume={276}, number={8}, pages={2582--2588}, eprint={1712.03676}, eprinttype={arxiv}}

@article{CMT, author={Caputo, Pietro and Menz, Georg and Tetali, Prasad}, title={Approximate tensorization of entropy at high temperature}, journal={Ann. Fac. Sci. Toulouse Math. (6)}, volume={24}, number={4}, pages={691--716}, year={2015}, doi={10.5802/afst.1460}}

@article{HanRFIM, author={Han, Yi}, title={Glauber dynamics for random field {Ising} models on bounded degree graphs and {MLSI}}, journal={Random Structures \& Algorithms}, volume={69}, number={4}, pages={e70125}, year={2026}, doi={10.1002/rsa.70125}}

@article{GMP, author={Genovese, Giuseppe and Mikulincer, Dan and Piana, Arianna}, title={Functional inequalities for spin systems via the {H}ubbard--{S}tratonovich transformation}, year={2026}, journal={arXiv preprint arXiv:2612.32699}}

@article{Gro, author={Gross, Leonard}, title={Logarithmic {S}obolev inequalities}, journal={Amer. J. Math.}, volume={97}, year={1975}, pages={1061--1083}}

@article{KV, author={Kook, Yunbum and Vempala, Santosh S.}, title={Zeroth-order logconcave sampling}, year={2026}, journal={arXiv preprint arXiv:2507.18021}}

@article{MP, author={Makur, Anuran and Polyanskiy, Yury}, title={Comparison of channels: criteria for domination by a symmetric channel}, journal={IEEE Trans. Inform. Theory}, volume={64}, year={2018}, pages={5704--5725}}

@article{Sch, author={Schlichting, Andr{\'e}}, title={Poincar{\'e} and log-{S}obolev inequalities for mixtures}, journal={Entropy}, volume={21}, year={2019}, note={Paper No. 89}}

@article{AG, author={Ahlswede, Rudolf and G{\'a}cs, Peter}, title={Spreading of sets in product spaces and hypercontraction of the {M}arkov operator}, journal={Ann. Probab.}, volume={4}, year={1976}, pages={925--939}}

@article{Rag, author={Raginsky, Maxim}, title={Strong data processing inequalities and {$\Phi$}-{S}obolev inequalities for discrete channels}, journal={IEEE Trans. Inform. Theory}, volume={62}, number={6}, year={2016}, pages={3355--3389}}

@article{RP, author={Roozbehani, Hajir and Polyanskiy, Yury}, title={Low density majority codes and the problem of graceful degradation}, year={2019}, journal={arXiv preprint arXiv:1911.12263}}

@inproceedings{CE, author={Chen, Yuansi and Eldan, Ronen}, title={Localization schemes: a framework for proving mixing bounds for {M}arkov chains (extended abstract)}, booktitle={2022 IEEE 63rd Annual Symposium on Foundations of Computer Science}, year={2022}, pages={110--122}, note={Full version: arXiv:2203.04163}}

@article{AKS, author={Adamczak, Rados{\l}aw and Kutek, Dominik and Strzelecki, Micha{\l}}, title={Stability under mixtures of transportation inequalities and restricted log-{S}obolev inequalities}, year={2026}, journal={arXiv preprint arXiv:2609.28234}}

@article{CCP, author={Caputo, Pietro and Chen, Zongchen and Parisi, Daniel}, title={Factorizations of relative entropy using stochastic localization}, journal={Stochastic Process. Appl.}, volume={201}, year={2026}, note={Paper No. 105049}}

@article{WK, author={Wenliang, Li K. and Kanagawa, Heishiro}, title={Blindness of score-based methods to isolated components and mixing proportions}, year={2021}, journal={arXiv preprint arXiv:2008.10087}}

@article{KHR, author={Koehler, Frederic and Heckett, Alexander and Risteski, Andrej}, title={Statistical efficiency of score matching: the view from isoperimetry}, year={2022}, journal={arXiv preprint arXiv:2210.00726}}

@inproceedings{SD, author={Sohl-Dickstein, Jascha and Weiss, Eric A. and Maheswaranathan, Niru and Ganguli, Surya}, title={Deep unsupervised learning using nonequilibrium thermodynamics}, booktitle={Proceedings of the 32nd International Conference on Machine Learning}, series={Proceedings of Machine Learning Research}, volume={37}, pages={2256--2265}, year={2015}}

@inproceedings{HJA, author={Ho, Jonathan and Jain, Ajay and Abbeel, Pieter}, title={Denoising diffusion probabilistic models}, booktitle={Advances in Neural Information Processing Systems}, volume={33}, pages={6840--6851}, year={2020}}

@inproceedings{SE, author={Song, Yang and Ermon, Stefano}, title={Generative modeling by estimating gradients of the data distribution}, booktitle={Advances in Neural Information Processing Systems}, volume={32}, year={2019}}

@inproceedings{SE20, author={Song, Yang and Ermon, Stefano}, title={Improved techniques for training score-based generative models}, booktitle={Advances in Neural Information Processing Systems}, volume={33}, year={2020}}

@inproceedings{Lyu, author={Lyu, Siwei}, title={Interpretation and generalization of score matching}, booktitle={Proceedings of the 25th Conference on Uncertainty in Artificial Intelligence}, year={2009}, pages={359--366}}

@article{DMWC, author={Dennehy, Andrew and Muthukumar, Ramchandran and Willett, Rebecca and Chandramoorthy, Nisha}, title={Diffusion models recover accurate mixture weights despite score function insensitivity}, year={2026}, journal={arXiv preprint arXiv:2607.15485}}

@article{Bal, author={Baliga, Kundan}, title={Learning a distribution can be exponentially easier than learning its score}, year={2026}, journal={arXiv preprint arXiv:2612.27425}}

@article{LeeMa, author={Lee, Jeonghwan and Ma, Cong}, title={Dimension-free comparison inequalities between $f$-divergences for {G}aussian location mixtures}, year={2026}, journal={arXiv preprint arXiv:2610.25070}}

@article{NW, author={Niles-Weed, Jonathan}, title={Reweighted information inequalities}, year={2026}, journal={arXiv preprint arXiv:2603.13135}}

@article{CCLLSZ, author={Chen, Sitan and Chewi, Sinho and Li, Jerry and Li, Yuanzhi and Salim, Adil and Zhang, Anru R.}, title={Sampling is as easy as learning the score: theory for diffusion models with minimal data assumptions}, year={2022}, journal={arXiv preprint arXiv:2209.11215}}

@article{BDDD, author={Benton, Joe and De Bortoli, Valentin and Doucet, Arnaud and Deligiannidis, George}, title={Nearly $d$-linear convergence bounds for diffusion models via stochastic localization}, year={2023}, journal={arXiv preprint arXiv:2308.03686}}

@article{CCGP, author={Caputo, Pietro and Chen, Zongchen and Gu, Yuzhou and Polyanskiy, Yury}, title={Entropy contractions in {M}arkov chains: half-step, full-step and continuous-time}, journal={Electron. J. Probab.}, volume={30}, year={2025}, pages={1--29}}

@incollection{PW, author={Polyanskiy, Yury and Wu, Yihong}, title={Strong data-processing inequalities for channels and {B}ayesian networks}, booktitle={Convexity and Concentration}, series={IMA Vol. Math. Appl.}, volume={161}, publisher={Springer}, year={2017}, pages={211--249}}

@inproceedings{SR, author={Sutter, David and Renes, Joseph M.}, title={Universal polar codes for more capable and less noisy channels and sources}, booktitle={2014 IEEE International Symposium on Information Theory}, year={2014}, pages={1461--1465}, note={Numbering of the longer version, arXiv:1312.5990}}

@article{GMRR, author={Giapitzakis, George and Moitra, Ankur and Risteski, Andrej and Rohatgi, Dhruv}, title={Error accumulation in reverse diffusion with an imperfect score: beyond path-space analyses}, year={2026}, journal={arXiv preprint arXiv:2611.23617}}

@inproceedings{YJA, author={Yuan, William and Jeong, Sungwon and Aghazadeh, Amirali}, title={On the error-correcting effects of stochasticity in discrete diffusion}, booktitle={Advances in Neural Information Processing Systems}, year={2026}, note={arXiv:2605.26582}}

@article{Kan, author={Kan, Kelvin and Li, Xingjian and Zhang, Benjamin J. and Sahai, Tuhin and Osher, Stanley and Katsoulakis, Markos A.}, title={Vocabulary-size-independent convergence of discrete diffusion models: adjoint equations induce the right space}, year={2026}, journal={arXiv preprint arXiv:2605.17232}}

@article{Conf, author={Conforti, Giovanni and Durmus, Alain and Pham, Le-Tuyet-Nhi and Raoul, Ga{\"e}l}, title={Non-asymptotic convergence of discrete diffusion models: masked and random walk dynamics}, year={2026}, journal={arXiv preprint arXiv:2512.00580}}

@inproceedings{Dup, author={Dupuis, Benjamin and Farghly, Tyler and Haddouche, Maxime and Durmus, Alain and Simsekli, Umut}, title={Tightening the score matching gap for diffusion models}, booktitle={Proceedings of the 43rd International Conference on Machine Learning}, year={2026}}

@inproceedings{Cam, author={Campbell, Andrew and Benton, Joe and De Bortoli, Valentin and Rainforth, Tom and Deligiannidis, George and Doucet, Arnaud}, title={A continuous time framework for discrete denoising models}, booktitle={Advances in Neural Information Processing Systems}, volume={35}, year={2022}}

@inproceedings{Lou, author={Lou, Aaron and Meng, Chenlin and Ermon, Stefano}, title={Discrete diffusion modeling by estimating the ratios of the data distribution}, booktitle={Proceedings of the 41st International Conference on Machine Learning}, year={2024}}

@article{Ver, author={Verd{\'u}, Sergio}, title={Mismatched estimation and relative entropy}, journal={IEEE Trans. Inform. Theory}, volume={56}, number={8}, year={2010}, pages={3712--3720}}

@inproceedings{HS, author={Hirche, Christoph and Shaya, Oxana}, title={Partial orders and contraction for {BISO} channels}, booktitle={2025 IEEE International Symposium on Information Theory}, year={2025}, note={arXiv:2504.16726}}

@article{HMS, author={Hilder, Bastian and van Meurs, Patrick and Sharma, Upanshu}, title={Non-equilibrium functional inequalities for finite {M}arkov chains}, year={2026}, journal={arXiv preprint arXiv:2602.17579}}

@article{Cao, author={Cao, Daniel Yiming and Chen, August Y. and Sridharan, Karthik and Wu, Yuchen}, title={On the robustness of {L}angevin dynamics to score function error}, year={2026}, journal={arXiv preprint arXiv:2603.11319}}

@article{Gu, author={Gu, Anming and Tian, Kevin and Yang, Hubert and Zhu, Yusong}, title={The tractability landscape of sampling with inexact scores}, year={2026}, journal={arXiv preprint arXiv:2607.19004}}

@inproceedings{DHW, author={Dmitriev, Daniil and Huang, Zhihan and Wei, Yuting}, title={Efficient sampling with discrete diffusion models: sharp and adaptive guarantees}, booktitle={Conference on Learning Theory}, year={2026}, note={arXiv:2602.15008}}

@article{LTSL, author={Liang, Yuchen and Tan, Zhiheng and Shroff, Ness and Liang, Yingbin}, title={Sharp convergence rates for masked diffusion models}, year={2026}, journal={arXiv preprint arXiv:2602.22505}}

@inproceedings{Austin, author={Austin, Jacob and Johnson, Daniel D. and Ho, Jonathan and Tarlow, Daniel and van den Berg, Rianne}, title={Structured denoising diffusion models in discrete state-spaces}, booktitle={Advances in Neural Information Processing Systems}, volume={34}, year={2021}}

@inproceedings{LiLM, author={Li, Xiang Lisa and Thickstun, John and Gulrajani, Ishaan and Liang, Percy and Hashimoto, Tatsunori B.}, title={Diffusion-{LM} improves controllable text generation}, booktitle={Advances in Neural Information Processing Systems}, volume={35}, year={2022}}

@inproceedings{ChenAB, author={Chen, Ting and Zhang, Ruixiang and Hinton, Geoffrey}, title={Analog bits: generating discrete data using diffusion models with self-conditioning}, booktitle={International Conference on Learning Representations}, year={2023}}

@article{BT, author={Bobkov, Sergey G. and Tetali, Prasad}, title={Modified logarithmic {S}obolev inequalities in discrete settings}, journal={J. Theoret. Probab.}, volume={19}, number={2}, year={2006}, pages={289--336}}

@article{YW, author={Yang, Kaylee Yingxi and Wibisono, Andre}, title={Convergence of the inexact {L}angevin algorithm in {KL} divergence with application to score-based generative models}, year={2022}, journal={arXiv preprint arXiv:2211.01512}}

@incollection{Leo, author={L{\'e}onard, Christian}, title={Girsanov theory under a finite entropy condition}, booktitle={S{\'e}minaire de Probabilit{\'e}s XLIV}, series={Lecture Notes in Mathematics}, volume={2046}, publisher={Springer}, year={2012}, pages={429--465}}

@article{CCGL, author={Cattiaux, Patrick and Conforti, Giovanni and Gentil, Ivan and L{\'e}onard, Christian}, title={Time reversal of diffusion processes under a finite entropy condition}, year={2021}, journal={arXiv preprint arXiv:2104.07708}}

@article{GLWY, author={Guillin, Arnaud and L{\'e}onard, Christian and Wu, Liming and Yao, Nian}, title={Transportation-information inequalities for {M}arkov processes}, journal={Probab. Theory Related Fields}, volume={144}, year={2009}, pages={669--695}}

@inproceedings{Karras, author={Karras, Tero and Aittala, Miika and Aila, Timo and Laine, Samuli}, title={Elucidating the design space of diffusion-based generative models}, booktitle={Advances in Neural Information Processing Systems}, volume={35}, year={2022}}

@inproceedings{Choi, author={Choi, Jooyoung and Lee, Jungbeom and Shin, Chaehun and Kim, Sungwon and Kim, Hyunwoo and Yoon, Sungroh}, title={Perception prioritized training of diffusion models}, booktitle={Proceedings of the IEEE/CVF Conference on Computer Vision and Pattern Recognition}, pages={11472--11481}, year={2022}}

@inproceedings{ND, author={Nichol, Alexander Quinn and Dhariwal, Prafulla}, title={Improved denoising diffusion probabilistic models}, booktitle={Proceedings of the 38th International Conference on Machine Learning}, series={Proceedings of Machine Learning Research}, volume={139}, pages={8162--8171}, year={2021}}

@article{CDCD, author={Dieleman, Sander and Sartran, Laurent and Roshannai, Arman and Savinov, Nikolay and Ganin, Yaroslav and Richemond, Pierre H. and Doucet, Arnaud and Strudel, Robin and Dyer, Chris and Durkan, Conor and Hawthorne, Curtis and Leblond, R{\'e}mi and Grathwohl, Will and Adler, Jonas}, title={Continuous diffusion for categorical data}, year={2022}, journal={arXiv preprint arXiv:2211.15089}}

@article{Ye, author={Ye, Jiasheng and Zheng, Zaixiang and Bao, Yu and Qian, Lihua and Wang, Mingxuan}, title={{DINOISER}: diffused conditional sequence learning by manipulating noises}, year={2023}, journal={arXiv preprint arXiv:2302.10025}}

@inproceedings{RA, author={Raya, Gabriel and Ambrogioni, Luca}, title={Spontaneous symmetry breaking in generative diffusion models}, booktitle={Advances in Neural Information Processing Systems}, volume={36}, year={2023}}

@inproceedings{Lin, author={Lin, Shanchuan and Liu, Bingchen and Li, Jiashi and Yang, Xiao}, title={Common diffusion noise schedules and sample steps are flawed}, booktitle={Proceedings of the IEEE/CVF Winter Conference on Applications of Computer Vision}, pages={5404--5411}, year={2024}}

@article{Amb, author={Ambrogioni, Luca and Franzese, Giulio and Foresti, Alberto and Raya, Gabriel and Nguyen, Bac and Batzolis, Georgios and Takida, Yuhta and Murata, Naoki and Lai, Chieh-Hsin and Mitsufuji, Yuki}, title={From atoms to entropy: optimal noise allocation for diffusion training in the convex regime}, year={2026}, journal={arXiv preprint arXiv:2607.20540}}

@article{SCLLO, author={Strasman, Stanislas and Cardoso, Gabriel Victorino and Le Corff, Sylvain and Lemaire, Vincent and Ocello, Antonio}, title={On forgetting and stability of score-based generative models}, year={2026}, journal={arXiv preprint arXiv:2601.21868}}

@article{Sri, author={Srinivasan, Vishwak}, title={Two-scale criteria for {P}oincar{\'e} and log-{S}obolev inequalities with applications to {M}arkov chain {M}onte {C}arlo}, year={2025}, journal={arXiv preprint arXiv:2509.15410}}

@inproceedings{SDME, author={Song, Yang and Durkan, Conor and Murray, Iain and Ermon, Stefano}, title={Maximum likelihood training of score-based diffusion models}, booktitle={Advances in Neural Information Processing Systems}, volume={34}, year={2021}}

@inproceedings{LLT, author={Lee, Holden and Lu, Jianfeng and Tan, Yixin}, title={Convergence for score-based generative modeling with polynomial complexity}, booktitle={Advances in Neural Information Processing Systems}, volume={35}, year={2022}, pages={22870--22882}}

@article{ChY, author={Chen, Hongrui and Ying, Lexing}, title={Convergence analysis of discrete diffusion model: exact implementation through uniformization}, year={2024}, journal={arXiv preprint arXiv:2402.08095}}

@inproceedings{ZCG, author={Zhang, Zikun and Chen, Zixiang and Gu, Quanquan}, title={Convergence of score-based discrete diffusion models: a discrete-time analysis}, booktitle={International Conference on Learning Representations}, year={2025}}

@article{Restart, author={Xu, Yilun and Deng, Mingyang and Cheng, Xiang and Tian, Yonglong and Liu, Ziming and Jaakkola, Tommi}, title={Restart sampling for improving generative processes}, year={2023}, journal={arXiv preprint arXiv:2306.14878}}

@article{KO, author={Klartag, Bo'az and Ordentlich, Or}, title={The strong data processing inequality under the heat flow}, journal={IEEE Trans. Inform. Theory}, volume={71}, number={5}, year={2025}, pages={3317--3333}}

@inproceedings{CCSW, author={Chen, Yongxin and Chewi, Sinho and Salim, Adil and Wibisono, Andre}, title={Improved analysis for a proximal algorithm for sampling}, booktitle={Proceedings of the 35th Conference on Learning Theory}, series={Proceedings of Machine Learning Research}, volume={178}, year={2022}, pages={2984--3014}}

@article{GWSV, author={Guo, Dongning and Wu, Yihong and Shamai, Shlomo and Verd{\'u}, Sergio}, title={Estimation in {G}aussian noise: properties of the minimum mean-square error}, journal={IEEE Trans. Inform. Theory}, volume={57}, number={4}, year={2011}, pages={2371--2385}}

@article{Biroli, author={Biroli, Giulio and Bonnaire, Tony and De Bortoli, Valentin and M{\'e}zard, Marc}, title={Dynamical regimes of diffusion models}, journal={Nature Communications}, volume={15}, year={2024}, note={Paper No. 9957}}

@inproceedings{LC, author={Li, Marvin and Chen, Sitan}, title={Critical windows: non-asymptotic theory for feature emergence in diffusion models}, booktitle={Proceedings of the 41st International Conference on Machine Learning}, series={Proceedings of Machine Learning Research}, volume={235}, pages={27474--27498}, year={2024}}

@article{Taka, author={Takahashi, Tomoei and Takahashi, Takashi and Kabashima, Yoshiyuki}, title={Dynamical regimes of discrete diffusion models}, journal={J. Stat. Mech. Theory Exp.}, year={2026}, note={Paper No. 083402}}

@inproceedings{Shab, author={Shabalin, Alexander and Elistratov, Simon and Meshchaninov, Viacheslav and Sadrtdinov, Ildus and Vetrov, Dmitry}, title={Why {G}aussian diffusion models fail on discrete data and how to prevent it?}, booktitle={Conference on Language Modeling}, year={2026}, note={arXiv:2604.02028}}

@inproceedings{KG, author={Kingma, Diederik P. and Gao, Ruiqi}, title={Understanding diffusion objectives as the {ELBO} with simple data augmentation}, booktitle={Advances in Neural Information Processing Systems}, volume={36}, year={2023}, pages={65484--65516}}

@article{PMM, author={Pedrotti, Francesco and Maas, Jan and Mondelli, Marco}, title={Improved convergence of score-based diffusion models via prediction-correction}, journal={Transactions on Machine Learning Research}, year={2024}}

%%%%%%%%%%%%%%%%%%%%%%%%%%%%%%%%%%%%%%%%%%%%%%
%%                 Appendix                 %%
%%%%%%%%%%%%%%%%%%%%%%%%%%%%%%%%%%%%%%%%%%%%%%
\newpage
\appendix
% Appendix of the diffusion-LSI paper, shared by diffusion-LSI-arxiv.tex and diffusion-LSI-colt.tex.
% Do not name the authors here: the COLT version is anonymous.
% One part for each topic of the paper, then the side results and related work.
\appendixcontents % defined in the root file

%%%%%%%%%%%%%%%%%%%%%%%%%%%%%%%%%%%%%%%%%%%%%%
%% Related work
%%%%%%%%%%%%%%%%%%%%%%%%%%%%%%%%%%%%%%%%%%%%%%
\section{Further comparison with related work}\label{app:related}
This section supplements Section~\ref{sec:intro-related} with additional references and technical comparisons.

\paragraph{Score errors at one or several levels} \citet{NW} proves that mixing weights are all that low-noise score matching can lose: if the relative Fisher information with respect to a mixture is small and each component satisfies a functional inequality, the law is close to a mixture of the same components. Whereas \citet{KHR} show necessity of the log-Sobolev constant with arbitrary data laws, Theorem~\ref{thm:lower} pins down the exact low-noise exponent even when both clean laws have bounded $\Cgrad$. \citet{LeeMa} bound the KL divergence between Gaussian mixtures by a multiple of squared Hellinger distance; on $\sS$ that multiple is of order $d\,\Rmax^2/\sigma^2$, which diverges in Theorem~\ref{thm:poincare}\ref{it:poincare-kl}. Sampling from an arbitrary inexact score at one level can also fail \citep{Cao,Gu}, and \citet{Bal} shows that estimating the low-noise score of a smooth log-density can require exponentially more samples than estimating the law itself. Across multiple levels, integrating de Bruijn's identity yields the score-matching KL bound of \citet{SDME}, while KL contraction along the Gaussian channel under a Euclidean log-Sobolev inequality appears in \citet{CCSW,KO}.

\paragraph{Samplers for Gaussian and discrete diffusion} For smooth densities, \citet{LLT} obtain Gaussian-sampler bounds polynomial in the data log-Sobolev constant, whereas \citet{YW} (via exponential moments under noisy data) and \citet[Theorem~4.3]{Dup} (on sampler samples, with weight $(s/(s+\sigma^2))^{1/2}$ when $\CLS=2s$) achieve logarithmic dependence. Under a Euclidean Poincar\'e constant $\CP$, \citet{GMRR} obtain total variation error $\bigO(\epsilon\sqrt{1+\log(1+\CP)}+\epsilon^2 T_{\mathrm{OU}})$ for OU run length $T_{\mathrm{OU}}$, where the radius of $\sS$ alone gives $\log d$ while Proposition~\ref{prop:poincare-noisy} removes $d$. \citet{PMM} stop the forward process once the noisy log-Sobolev constant approaches pure noise---at variance of order $d\,\Rmax^2$ on $\sS$---whereas Corollary~\ref{lem:gs-lsi} achieves this at the dimension-free connection scale $\smu$. Other Gaussian forgetting bounds degrade with dimension \citep{SCLLO} or data diameter \citep{Restart}. For discrete diffusion, path-space bounds also cover uniform noise \citep{DHW}, masking \citep{LTSL,DHW,Conf}, and cycles \citep{Conf}, while \citet{Kan} bound integral probability metrics independently of $|\sA|$ without functional inequalities.

\paragraph{Functional inequalities and channel comparison} For a law in a ball of radius $r_0\asymp\sqrt d\,\Rmax$, the mixture bounds of \citet{CCN,BGMZ,Sch,AKS} require $\sigma\gtrsim r_0$ or scale exponentially in $r_0^2/\sigma^2\asymp d\Rmax^2/\sigma^2$. For Ising models, the transfer of \citet{GMP} carries a factor exponential in the operator norm of the interaction matrix; the reverse transfer (continuous to discrete) appears in \citet{BB} and localization schemes \citep{CE,CCP}. For uniform noise, the modified log-Sobolev inequality goes back to \citet{BT} and \citet{HMS}. For a single bit, random flips are the least informative channels at a given contraction coefficient \citep{RP,HS}, whereas Proposition~\ref{prop:domination} dominates every channel of bounded $\chisq$ strength \eqref{eq:strength} by uniform noise. Contraction coefficients go back to \citet{AG}, with connections to discrete functional inequalities in \citet{Rag} and discrete-versus-continuous comparisons in \citet{CCGP}.

\paragraph{Noise levels in training and generation} Extending the discussion in Section~\ref{sec:intro-related}, \citet{RA} also observe narrow feature-emergence windows in generation; for two-class data, \citet{Biroli} locate class commitment at variance $\sigma^2\approx V_\mu$ (the top covariance eigenvalue). Since linear test functions in \eqref{eq:grad} give $V_\mu\le\Rmax^2\,\Cgrad(\mu)$, class commitment occurs below the connection scale $\smu$, where errors count in full, echoing the low-noise sensitivity observed empirically for discrete data by \citet{Shab}.

\appendixpart{Part I}{Preliminaries and shared tools}
%%%%%%%%%%%%%%%%%%%%%%%%%%%%%%%%%%%%%%%%%%%%%%
%% Notation, conventions, and reference summaries
%%%%%%%%%%%%%%%%%%%%%%%%%%%%%%%%%%%%%%%%%%%%%%
\section{Notation, conventions, and reference summaries}\label{app:prelim}

\subsection{Notation}\label{app:notation}
Bold capitals such as $\rmX$ denote random sequences or vectors, with coordinates $\rX_i$; bold lowercase letters such as $\vx$ denote deterministic ones, with coordinates $\evx_i$. A bold letter carrying an index, such as $\rmG_i$ or $\vv_a$, is a vector; for general memoryless channels in Section~\ref{sec:steps}, coordinate outputs are written $\rY_i$ or $\rW_i$. The symbol $C_{\mathrm{P}}$ denotes either the discrete or Euclidean Poincar\'e constant according to its argument ($\lambda$ on $\sS$ versus $q$ on Euclidean space). Table~\ref{tab:notation} collects the recurring notation of the paper.

\begin{table}[ht]
\centering\footnotesize\setlength{\tabcolsep}{4pt}
\begin{tabular}{@{}l>{\raggedright\arraybackslash}p{0.44\textwidth}l@{}}
\toprule
Symbol & Meaning & Reference\\
\midrule
\multicolumn{3}{@{}l}{\emph{Spaces, laws, and divergences}}\\
$\sA,\;|\sA|,\;d,\;m$ & alphabet, size, sequence length, embedding dimension & Sec.~\ref{sec:setting}, \ref{sec:noise}\\
$\sS=\sA^d$ & space of discrete sequences & Sec.~\ref{sec:setting}\\
$\mu,\;\nu,\;\lambda$ & data law, model law, arbitrary law on $\sS$ & Sec.~\ref{sec:setting}\\
$\vv_a,\;\vv_\vx,\;\Rmax,\;\Rmin$ & embedded letters/sequences, extremal separations & Sec.~\ref{sec:noise}, App.~\ref{app:two-noises}\\
$\KL,\;\TV,\;\chisq$ & KL divergence, total variation, $\chisq$ divergence & \eqref{eq:kl}, \eqref{eq:strength}\\
\addlinespace[3pt]
\multicolumn{3}{@{}l}{\emph{Noise processes and score errors}}\\
$\sigma,\;p_\sigma,\;q_\sigma$ & Gaussian noise level, noisy data and model laws & \eqref{eq:p}, \eqref{eq:q}\\
$t,\;\keep_t=e^{-2t}$ & uniform-noise time, probability a letter is kept & \eqref{eq:unif-law}\\
$\rmX_t,\;\mu_t,\;\nu_t,\;\lambda_t$ & noisy sequence and laws after uniform noise & \eqref{eq:unif-law}, App.~\ref{app:two-noises}\\
$\vy^{i,a},\;D_j$ & single-letter replacement, difference operator & Sec.~\ref{sec:entropy}, App.~\ref{app:two-noises}\\
$[\glo,\ghi],\;[\tlo,\thi],\;\sigma_\delta$ & Gaussian/uniform bands (or endpoints), rounding level & \eqref{eq:band-ends}, \eqref{eq:rounding}\\
$\err(\sigma),\;\errf(t),\;I_{\mathrm{F}}$ & score-matching/score-entropy error, Fisher info. & \eqref{eq:err-gauss}, \eqref{eq:errf}, Lem.~\ref{lem:one-level}\\
\addlinespace[3pt]
\multicolumn{3}{@{}l}{\emph{Functional inequalities and constants}}\\
$\Ent,\;\CLS(q),\;\CP(q)$ & entropy, Euclidean LSI and Poincar\'e constants & \eqref{eq:ent}, Def.~\ref{def:ls}, \eqref{eq:cont-poincare}\\
$\En_\lambda,\;\Cgrad(\lambda),\;\CgradP(\lambda),\;\CAT$ & discrete energy, LSI, Poincar\'e, tensorization const. & Def.~\ref{def:C}, Prop.~\ref{prop:examples}\\
$\EnM_\lambda,\;\Cmod(\lambda),\;\psid(u|v)$ & modified LSI energy, constant, Bregman divergence & \eqref{eq:Cmod}, \eqref{eq:errf}\\
$\kk,\;\Cbar,\;\Cst$ & single-letter const., $\max\{2\CgradP(\mu),1\}$, uniform $\Cgrad$ bound & \eqref{eq:kappa}, Thm.~\ref{thm:forget-TV}, Sec.~\ref{sec:band-sharp}\\
$\Abd(\sigma),\;\Cgrad_t,\;\price$ & bounds on $\CLS(q_\sigma)$ and $\Cgrad(\lambda_t)$, learning price & \eqref{eq:lsi-noisy}, \eqref{eq:B}, Sec.~\ref{sec:learning}\\
\addlinespace[3pt]
\multicolumn{3}{@{}l}{\emph{Reverse samplers and proof quantities}}\\
$\Ppath,\;\Qpath,\;\bh_\sigma,\;\ph_\sigma,\;\errsg(\sigma)$ & path laws, learned score, Gaussian sampler law/error & \eqref{eq:gs-sde}, \eqref{eq:errsg}, App.~\ref{app:gs-setting}\\
$\rate_{i,a},\;\rateh_{i,a},\;\muh_t,\;\errs(t)$ & exact/learned rates, uniform sampler law/error & \eqref{eq:sampler-def}, \eqref{eq:errs}\\
$\smu,\;\snu,\;\Thf$ & connection scales of $\mu,\nu$; Hermite series in $\CP(q_\sigma)$ & Cor.~\ref{lem:gs-lsi}, \eqref{eq:Thf}\\
$\sct,\;\tct,\;\tf,\;\tfb,\;\wgt,\;\wgtb$ & band cutoffs, forgetting times, error weights & \eqref{eq:gs-cut}, \eqref{eq:weight}, App.~\ref{app:forget-TV}\\
$\gen,\;P_t,\;\cexp_t,\;\surv_t,\;\keepst_t$ & generator, semigroup, posterior mean, survival factors & App.~\ref{app:two-noises}, Prop.~\ref{prop:survival}, \eqref{eq:factors}\\
$\strg,\;r,\;t_r,\;\K,\;\contr$ & channel strength, match level/time, contraction & Sec.~\ref{sec:steps}, Thm.~\ref{thm:transfer}\\
\bottomrule
\end{tabular}
\caption{Summary of recurring notation.}\label{tab:notation}
\end{table}

\subsection{Conventions and figure details}\label{app:conventions}
We write $\lambda f=\int f\,\de\lambda$, adopt $0\log0=0$, and use natural logarithms throughout. Uniform noise replaces each letter at rate two; under the rate-one convention, our time $t$ corresponds to time $2t$.

The \emph{Poincar\'e constant} $\CP(q)$ of a law $q$ on a Euclidean space is the smallest constant such that, for all smooth compactly supported functions $f$,
\begin{equation}\label{eq:cont-poincare}
\Var_q(f)\le\CP(q)\,\E_q|\nabla f|^2 .
\end{equation}
The standard Gaussian has $\CP=1$. In \eqref{eq:cont-ineq} and \eqref{eq:cont-poincare}, if $q$ has a continuous and positive density---as all noisy laws do---the inequalities extend from smooth compactly supported functions to all functions with a weak gradient in $L^2(q)$ (Lemma~\ref{lem:test-functions}).

\paragraph{Bits} In the parts on bits the sequence space is the \emph{cube} $\{-1,1\}^d$. Write $\vx^i$ for $\vx$ with bit $i$ flipped and $D_if(\vx)=f(\vx^i)-f(\vx)$. Because the flip is the only replacement that changes bit $i$, the energy \eqref{eq:energy} reduces to $\En_\lambda(f)=\sum_{i=1}^d\lambda[(D_if)^2]$, where $(D_if)^2$ does not depend on bit $i$.

\paragraph{Figures} Across the diagonal the two laws of Figure~\ref{fig:scheme} share the same Gaussian factor after noise. Figures~\ref{fig:scheme}, \ref{fig:levels}, and~\ref{fig:blind} therefore show the laws along the diagonal, where $p_\sigma$ is the mixture of Gaussians with means $\pm\sqrt2$, variance $\sigma^2$, and weights $\frac34,\frac14$, and $q_\sigma$ exchanges the weights. Figure~\ref{fig:scheme} divides the position by $\sqrt{2+\sigma^2}$ and rescales densities to equal height. In Figure~\ref{fig:answer}, the diameter bound on $\CLS(q_\sigma)/(2\sigma^2)$ in panel~(a) is $6(1+d\Rmax^2/\sigma^2)e^{d\Rmax^2/\sigma^2}$ from \citet[Corollary~1]{CCN} with enclosing radius $\sqrt d$, the Gaussian band price in panel~(c) holds for any lower end $\glo\le\Rmax$, the sampling weights in panels~(e,\,f) are shown up to a factor~$2$, and $\delta=0.01$. The three laws of Figure~\ref{fig:domination}(b) are the uniform law on sequences with an even number of $-1$ (with $g(\vx)=\evx_1\evx_2$), a chain with weights $\exp(0.8\sum_i\evx_i\evx_{i+1})$ (with $g(\vx)=\evx_4$), and the law on the two constant sequences with weights $\frac34,\frac14$ (with $g(\vx)=\evx_1$).

\subsection{Summary of noise bands}\label{app:choose-band}
Table~\ref{tab:noise-band} collects the band endpoints for learning and sampling under both noises. For Gaussian learning, taking $\sigma=\sqrt2\,\Rmax$ gives $2\sqrt2\approx2.83$ for bits and $\sqrt2$ for pixels in $[0,1]$ in every dimension; by comparison, the initialization rule of \citet[Technique~1]{SE20} discussed in Section~\ref{sec:intro-sampling} starts at the largest distance between training points ($50$ for CIFAR-10 and $348$ for $256\times256$ images in $[0,1]$).

\begin{table}[!ht]
\centering\small\renewcommand{\arraystretch}{1.3}
\begin{tabular}{@{}llll@{}}
\toprule
& Lower end & Upper end & The levels above\\
\midrule
Learning, Gaussian & $\sigma_\delta$ of \eqref{eq:rounding} & any $\ghi^2>\Rmax^2$ & price $\frac{\ghi^2+\snu}{2(\ghi^2-\Rmax^2)}$\\
Learning, uniform & $t=\delta/(4d)$ & not needed & price $\Cgrad(\nu)+\frac12$\\
Sampling, Gaussian & stop level $\glo$ & $\sigma^2=4\smu$ & weight $2\,(\frac{5\smu}{\sigma^2+\smu})^{1/2}$\\
Sampling, uniform & stop time $\tlo$ & $\tlo+\tf$ & weight $2\,e^{-(t-\tlo-\tf)/(2\kk)}$\\
\bottomrule
\end{tabular}
\caption{The noise bands for learning and for sampling, by Theorems~\ref{thm:band}, \ref{thm:cut-flip}, \ref{thm:gauss-sampler} and~\ref{thm:forget-KL}. For learning the lower end is the one for the clean laws. The weights are $2\wgt$ with $\wgt$ from \eqref{eq:gs-cut} and \eqref{eq:weight}, for Gaussian noise with $\glo^2\le4\smu$.}
\label{tab:noise-band}
\end{table}

\subsection{Examples of the constant \texorpdfstring{$\Cgrad$}{C}}\label{app:examples}
Table~\ref{tab:examples} lists examples of the constant $\Cgrad(\lambda)$.

\begin{table}[!ht]
\centering\small
\begin{tabular}{@{}>{\raggedright\arraybackslash}p{0.44\textwidth}l>{\raggedright\arraybackslash}p{0.3\textwidth}@{}}
\toprule
Law $\lambda$ & $\Cgrad(\lambda)$ & Proof\\
\midrule
product law & $\le\kk$, for bits $\le\frac12$ & Lemma~\ref{lem:one-letter}\\
the two laws on two bits of Figure~\ref{fig:scheme} & $\log3$ & Proposition~\ref{prop:two-spin}\\
bits with an even number of $-1$, uniform & $\le\frac54$ & Proposition~\ref{prop:lower-end}\\
Ising model on $\{-1,1\}^d$, interaction $\mJ$ & $\le\frac{1+\ell}{2(1-\ell)}$ & \citep[Theorem~1 and Remark~(ii)]{BB}\\
entropy factorizes up to a factor $\CAT$ & $\le\CAT\,\kk$ & Proposition~\ref{prop:examples}\\
support that splits into two parts at Hamming distance $\ge3$ & $\infty$ & Proposition~\ref{prop:examples}\\
\bottomrule
\end{tabular}
\caption{Examples of the log-Sobolev constant $\Cgrad(\lambda)$. The Ising model has weights proportional to $\exp(\frac12\langle\vs,\mJ\vs\rangle+\langle\vh,\vs\rangle)$ for $\vs\in\{-1,1\}^d$, and the largest and the smallest eigenvalue of $\mJ$ differ by $\ell<1$. Entropy factorizes up to a factor $\CAT$ if $\Ent_\lambda(f)$ is at most $\CAT$ times the sum over $i$ of the mean entropy of $f$ in the letter $i$ given the other letters.}
\label{tab:examples}
\end{table}

\begin{figure}[!ht]
\centering
\includegraphics[width=\textwidth]{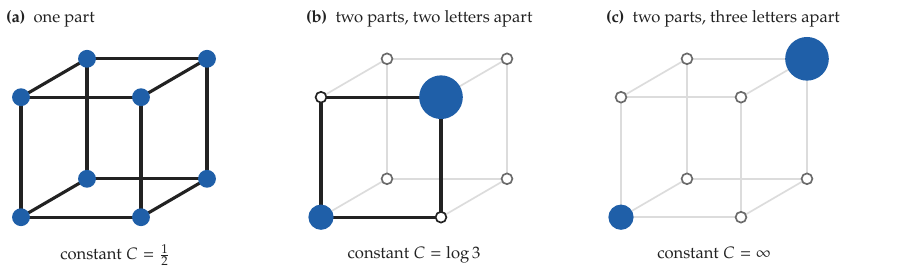}
\caption{\emph{Two parts of a law are connected at the distance two, but not at the distance three.} The three laws $\lambda$ are on three bits. A disc is a sequence with positive probability, with an area proportional to it, a circle is a sequence with probability zero, and an edge is a change of one letter. (a)~Independent fair bits. (b)~The two parts have two empty neighbours in common, and these link them (black edges). (c)~No sequence is a neighbour of both parts. So a function can be constant on each part and its neighbours, and then its energy \eqref{eq:energy} is zero although it is not constant under $\lambda$.}
\label{fig:connected}
\end{figure}

A replacement may lead to a sequence of probability zero, and two parts of the support can be connected through such a sequence. This happens at the distance two, but not at the distance three (Figure~\ref{fig:connected}).

\needspace{15\baselineskip}% the statement stays on one page, not cut by a table
\begin{proposition}[Examples]\label{prop:examples}
\begin{enumerate}[label=(\alph*)]
\item\label{it:ex-tensor} \emph{Approximate tensorization.} If $\Ent_\lambda(f)\le\CAT\sum_i\lambda[\Ent_\lambda(f\mid \rX_j,\,j\ne i)]$ for all $f\ge0$, then $\Cgrad(\lambda)\le\CAT\,\kk$.
\item\label{it:ex-infinite} \emph{An infinite constant.} If the support of $\lambda$ is the union of two nonempty sets at Hamming distance at least three, then $\CgradP(\lambda)=\Cgrad(\lambda)=\infty$. Otherwise both constants are finite.
\end{enumerate}
\end{proposition}
\begin{proof}[Proof of Proposition~\ref{prop:examples}]
\ref{it:ex-tensor} Apply Lemma~\ref{lem:one-letter} to each conditional law of one letter given the others. The energies add up to $\En_\lambda(g)$.

\ref{it:ex-infinite} Let the support be the union of $F_1$ and $F_2$, and let $g$ be the indicator of the points at distance at most one from $F_1$. No replacement at a point of the support changes $g$, so $\En_\lambda(g)=0$, while $\Var_\lambda(g)>0$. If the support is not such a union, any two of its points are joined by a chain of points of the support with steps of Hamming distance at most two. Let $\En_\lambda(g)=0$. Then $g$ has the same value at a point of the support and at all its neighbours, and two points at distance two have a common neighbour. So $g$ is constant along the chain, hence on the support, and $\Var_\lambda(g)=0$. As $\En_\lambda$ and $\Var_\lambda$ are nonnegative quadratic forms on a space of finite dimension, $\CgradP(\lambda)<\infty$, and $\Cgrad(\lambda)<\infty$ by Lemma~\ref{lem:entropy-energy}.
\end{proof}

%%%%%%%%%%%%%%%%%%%%%%%%%%%%%%%%%%%%%%%%%%%%%%
%% Shared technical lemmas
%%%%%%%%%%%%%%%%%%%%%%%%%%%%%%%%%%%%%%%%%%%%%%
\section{Shared technical lemmas}\label{app:tools}

\subsection{Functional-inequality and analytical lemmas}\label{app:aux}
\begin{lemma}[Facts about entropy]\label{lem:entropy-facts}
Let $\lambda$ be a probability measure and $f\ge0$ with $\Ent_\lambda(f)<\infty$.
\begin{enumerate}[label=(\alph*),nosep]
\item\label{it:chain} \emph{Chain rule.} For random variables $\rmX,\rmZ$ and $\rU=f(\rmZ)$ with $\Ent(\rU)<\infty$, $\Ent(\rU)=\E[\Ent(\rU\mid \rmX)]+\Ent(\E[\rU\mid \rmX])$.
\item\label{it:var} \emph{Variational formula.} For every bounded $\varphi$, $\lambda(f\varphi)\le\Ent_\lambda(f)+(\lambda f)\log\lambda e^\varphi$; in particular $\lambda(f\varphi)\le\Ent_\lambda(f)$ whenever $\lambda e^\varphi\le1$, and if $\lambda f=1$ then $\Ent_\lambda(f)$ is the supremum over all such $\varphi$.
\item\label{it:psid} \emph{Relative-entropy form.} $\Ent_\lambda(f)=\inf_{c>0}\lambda[\psid(f|c)]$.
\item\label{it:concave} \emph{Subadditivity.} $\Ent_\lambda(f+g)\le\Ent_\lambda(f)+\Ent_\lambda(g)$ for $f,g\ge0$.
\item\label{it:tensor} \emph{Tensorization.} If $\lambda=\lambda_1\otimes\dots\otimes\lambda_d$, then $\Ent_\lambda(f)\le\sum_i\lambda[\Ent_{\lambda_i}(f)]$, where $\Ent_{\lambda_i}$ acts on coordinate $i$ with the others fixed. The same holds for the variance.
\end{enumerate}
\end{lemma}
\begin{proof}[Proof of Lemma~\ref{lem:entropy-facts}]
Let $\varphi_0(s)=s\log s$, which is convex.
\ref{it:chain} Add and subtract $\E\varphi_0(\E[\rU\mid\rmX])$.
\ref{it:var} By homogeneity (the case $\lambda f=0$ is trivial), assume $\lambda f=1$ and put $q=e^\varphi/\lambda e^\varphi$. Jensen's inequality gives $0=\varphi_0(1)\le\lambda[q\,\varphi_0(f/q)]=\Ent_\lambda(f)-\lambda(f\varphi)+\log\lambda e^\varphi$. Taking $\varphi=\log f_N-\log\lambda f_N$ with $f_N=\min\{\max\{f,\frac1N\},N\}$ shows that the supremum over $\lambda e^\varphi\le1$ is attained as $N\to\infty$.
\ref{it:psid} For $\lambda f>0$, $\lambda[\psid(f|c)]=\Ent_\lambda(f)+\psid(\lambda f|c)\ge\Ent_\lambda(f)$ with equality at $c=\lambda f$; if $\lambda f=0$, both sides vanish.
\ref{it:concave} This is the log-sum inequality.
\ref{it:tensor} Assuming $\lambda f=1$ and writing $\lambda'=\lambda_2\otimes\dots\otimes\lambda_d$, part~\ref{it:chain} gives $\Ent_\lambda(f)=\lambda'[\Ent_{\lambda_1}(f)]+\Ent_{\lambda'}(\lambda_1f)$, where the last term is at most $\lambda_1[\Ent_{\lambda'}(f)]$ by \ref{it:var} since $\lambda'[(\lambda_1f)\varphi]=\lambda_1[\lambda'(f\varphi)]$; induction on $d$ concludes, and the variance case is Jensen's inequality.
\end{proof}

\begin{lemma}[Linearization]\label{lem:linearize}
Let $q$ be a law on a Euclidean space with $\CLS(q)<\infty$, and let $\lambda$ be a law on $\sS$ with $\Cgrad(\lambda)<\infty$. Then $2\CP(q)\le\CLS(q)$ and $2\CgradP(\lambda)\le\Cgrad(\lambda)$.
\end{lemma}
\begin{proof}[Proof of Lemma~\ref{lem:linearize}]
Let $g$ be smooth with compact support and set $f=1+sg$. A Taylor expansion gives $\Ent_q(f^2)=2s^2\Var_q(g)+\bigO(s^3)$ as $s\to0$, while $\E_q|\nabla f|^2=s^2\E_q|\nabla g|^2$. Divide by $s^2$ and let $s\to0$. The same holds for $\lambda$.
\end{proof}

\begin{lemma}[Test functions]\label{lem:test-functions}
Let $q$ be a law on $\R^n$ with a continuous and positive density, and let $c<\infty$. Suppose that $\Ent_q(f^2)\le c\,\E_q|\nabla f|^2$ for every smooth $f$ with compact support. Then every locally integrable $f$ with a weak gradient in $L^2(q)$ is itself in $L^2(q)$ and satisfies the same inequality. The same holds for $\Var_q(f)\le c\,\E_q|\nabla f|^2$.
\end{lemma}
\begin{proof}[Proof of Lemma~\ref{lem:test-functions}]
\emph{Step 1: bounded $f$.} The density of $q$ is bounded above and below on every compact set. So a cut-off and a mollifier give smooth functions $f_k$ with compact support, bounded by $\sup|f|$, such that $f_k\to f$ almost everywhere and $\nabla f_k\to\nabla f$ in $L^2(q)$. By dominated convergence the inequality passes from $f_k$ to $f$.

\emph{Step 2: $f$ is square integrable.} Let $f_N=\max\{\min\{f,N\},-N\}$, whose weak gradient is $\nabla f$ where $|f|<N$ and zero elsewhere. Step 1 for $f_N$, in the case of the entropy with the expansion of Lemma~\ref{lem:linearize}, gives $\Var_q(f_N)\le V:=c\,\E_q|\nabla f|^2$. Choose $M$ with $q(|f|\le M)\ge\frac12$, and let $N\ge M$. By Chebyshev's inequality $f_N$ is within $2\sqrt V$ of its mean with probability at least $\frac34$, so the mean is at most $M+2\sqrt V$ in absolute value, and $\E_qf_N^2\le V+(M+2\sqrt V)^2$. By monotone convergence $\E_qf^2<\infty$.

\emph{Step 3: the limit.} The first two moments of $f_N$ converge to those of $f$, and Fatou's lemma for $u\log u\ge-1/e$ gives $\Ent_q(f^2)\le\liminf_N\Ent_q(f_N^2)\le c\,\E_q|\nabla f|^2$. The variance converges.
\end{proof}

\begin{lemma}[Two-point inequality]\label{lem:two-point}
For $0<\theta<1$ let
\begin{equation}\label{eq:two-point}
b(\theta)=\frac{\theta(1-\theta)\log((1-\theta)/\theta)}{1-2\theta},\qquad b(1/2)=\tfrac12.
\end{equation}
A two-point law with masses $\theta,1-\theta$ and a function with values $u,v$ satisfy
$\Ent(f^2)\le b(\theta)(u-v)^2$, and $b(\theta)$ is the best constant. Moreover
$b(\theta)\le1/2$ and $b(\theta)$ decreases in $|1-2\theta|$. The function $\arctanh(x)/x$ increases in $x\in(0,1)$, and
\begin{equation}\label{eq:arctanh}
\frac{\arctanh x}x\le1-\tfrac12\log(1-x^2) .
\end{equation}
\end{lemma}

\begin{proof}[Proof of Lemma~\ref{lem:two-point}]
For the inequality and its optimality see \citet[Theorem~A.2]{DSC} and \citet[Lemma~2]{Sch}. With $s=1-2\theta$, we have $\theta(1-\theta)=(1-s^2)/4$ and $\log((1-\theta)/\theta)=2\arctanh s$, so $b(\theta)=(1-s^2)\arctanh(s)/(2s)$. The remaining claims follow from the power series
\[
\frac{\arctanh x}x=1+\sum_{k\ge1}\frac{x^{2k}}{2k+1}\le1+\frac12\sum_{k\ge1}\frac{x^{2k}}k,\qquad
\frac{(1-s^2)\arctanh s}{2s}=\frac12-\sum_{k\ge1}\frac{s^{2k}}{4k^2-1} .\qedhere
\]
\end{proof}

\begin{lemma}[One letter and product laws]\label{lem:one-letter}
Let $\kk$ be as in \eqref{eq:kappa}.
\begin{enumerate}[label=(\alph*)]
\item\label{it:one-letter} Every law $\pi$ on $\sA$ satisfies $\Var_\pi(g)\le\frac12\En_\pi(g)$ and $\Ent_\pi(g^2)\le\kk\,\En_\pi(g)$ for all $g$.
\item\label{it:one-product} Every product law $\lambda$ on $\sS$ has $\CgradP(\lambda)\le\frac12$ and $\Cgrad(\lambda)\le\kk$. For bits it has $\Cgrad(\lambda)\le\frac12$.
\item\label{it:one-kappa} $1\le\kk\le\log(2|\sA|)$.
\end{enumerate}
\end{lemma}
\begin{proof}[Proof of Lemma~\ref{lem:one-letter}]
\ref{it:one-letter} Let $\bar g=\frac1{|\sA|}\sum_ag(a)$ and $V=\frac1{|\sA|}\sum_a(g(a)-\bar g)^2$ be the mean and the variance of $g$ under the uniform law $U$.

\emph{Step 1: the energy.} For every letter $b$, $\frac1{|\sA|}\sum_a(g(a)-g(b))^2=(g(b)-\bar g)^2+V$. Hence
\begin{equation}\label{eq:one-letter-energy}
\En_\pi(g)=2\,\E_\pi[(g-\bar g)^2]+2V .
\end{equation}

\emph{Step 2: the variance.} $\Var_\pi(g)\le\E_\pi[(g-\bar g)^2]\le\frac12\En_\pi(g)$.

\emph{Step 3: the entropy.} Let $\pi'=\frac12(\pi+U)$. Since $\pi\le2\pi'$ and $\psid\ge0$, Lemma~\ref{lem:entropy-facts}\ref{it:psid} gives $\Ent_\pi(g^2)\le2\,\Ent_{\pi'}(g^2)$, while \eqref{eq:one-letter-energy} gives $\Var_{\pi'}(g)\le\E_{\pi'}[(g-\bar g)^2]=\frac14\En_\pi(g)$. Moreover, a law $\theta$ on a finite set whose smallest mass is $\theta_*$ satisfies
\begin{equation}\label{eq:dsc}
\Ent_\theta(g^2)\le\frac{\log(1/\theta_*-1)}{1-2\theta_*}\,\Var_\theta(g)
\end{equation}
\citep[Theorem~A.1]{DSC}, where the factor is $2$ for $\theta_*=\frac12$. With $x=1-2\theta_*$ the factor is $2\arctanh(x)/x$, which increases in $x$ (Lemma~\ref{lem:two-point}) and so decreases in $\theta_*$. Under $\pi'$ every letter has mass at least $\frac1{2|\sA|}$, so the factor for $\pi'$ is at most $\log(2|\sA|-1)/(1-\frac1{|\sA|})=2\kk$. Combining the three bounds gives $\Ent_\pi(g^2)\le\kk\,\En_\pi(g)$.

\ref{it:one-product} The claim for product laws follows from \ref{it:one-letter} by tensorization of variance and entropy, and the one for bits from Lemma~\ref{lem:two-point}, since the energy of a function of one bit with values $u,v$ is $(u-v)^2$.

\ref{it:one-kappa} Put $x=1-\frac1{|\sA|}\in[\frac12,1)$. Then $\log(2|\sA|-1)=\log\frac{1+x}{1-x}=2\arctanh(x)$, so $\kk=\frac{\log(2|\sA|-1)}{2x}=\frac{\arctanh(x)}x\ge1$. The upper bound holds because $2x\ge1$.
\end{proof}

\begin{lemma}[Product laws with a common parameter]\label{lem:common}
For $0<p<1$ let $\lambda_p$ be the law of $d$ independent bits that are $+1$ with probability $p$. Let $f$ be a function on the cube, $m(p)=\lambda_pf$ and $g(p)=(\lambda_pf^2)^{1/2}$. Then
\[
m'(p)^2\le d\,\En_{\lambda_p}(f),\qquad\text{and}\qquad g'(p)^2\le\frac d{4p(1-p)}\,\En_{\lambda_p}(f)\quad\text{if }f\ge0\text{ and }f\ne0.
\]
\end{lemma}
\begin{proof}[Proof of Lemma~\ref{lem:common}]
Let $f_\pm$ be $f$ with bit $i$ set to $\pm1$, so that $|f_+-f_-|=|D_if|$. The derivative of $\lambda_pf$ is the sum of the derivatives in the parameters of the single bits, $m'=\sum_i\lambda_p[f_+-f_-]$, and the first bound is the Cauchy--Schwarz inequality. For the second, $2gg'=(\lambda_pf^2)'=\sum_i\lambda_p[(f_+-f_-)(f_++f_-)]$ and
\[
(f_++f_-)^2\le\Big(\frac1p+\frac1{1-p}\Big)\big(pf_+^2+(1-p)f_-^2\big),
\]
where the mean of the last factor under $\lambda_p$ is $g^2$. So $4g^2g'^2\le\En_{\lambda_p}(f)\cdot d\,g^2/(p(1-p))$.
\end{proof}

\begin{lemma}[Forgetting]\label{lem:forget}
Let $a\le c\le b$, let $H\ge0$ be absolutely continuous on $[a,b]$, and let $e\ge0$ be integrable and $B>0$ measurable with $1/B$ integrable on $[c,b]$. Suppose that $H'\ge-e$ almost everywhere on $[a,b]$ and $H'\ge H/B-2e$ almost everywhere on $[c,b]$. Let $w$ be measurable and satisfy $\exp(-\int_c^s\de r/B(r))\le w(s)$ for $s\in[c,b]$. Then
\[
H(a)\le w(b)\,H(b)+\int_a^ce(s)\,\de s+2\int_c^bw(s)\,e(s)\,\de s .
\]
\end{lemma}
\begin{proof}[Proof of Lemma~\ref{lem:forget}]
The first assumption gives $H(a)\le H(c)+\int_a^ce$. With $w_0(s)=\exp(-\int_c^s\de r/B(r))$ the second one gives $(w_0H)'\ge-2w_0e$ on $[c,b]$, so $H(c)\le w_0(b)H(b)+2\int_c^bw_0e$. Add the two and use $w_0\le w$.
\end{proof}

\subsection{Uniform and Gaussian noise identities}\label{app:two-noises}
\paragraph{Uniform noise}
Let $U$ be the uniform law on $\sA$. The uniform noise has the generator
\[
\gen u(\vy)=\sum_{i=1}^d\frac2{|\sA|}\sum_{a\in\sA}\big(u(\vy^{i,a})-u(\vy)\big).
\]
On one letter this is $2(U-\id)$, and $e^{2t(U-\id)}=\keep_t\,\id+(1-\keep_t)\,U$ with $\keep_t=e^{-2t}$. So the semigroup $P_t$ keeps each letter with probability $\keep_t$ and replaces it by an independent uniform letter otherwise.
Let $\rmX_t$ be the output started from $\rmX\sim\lambda$, let $\lambda_t=\lambda P_t$, and $\cexp_tg=\E[g(\rmX)\mid \rmX_t]$. For $t>0$ every point has positive mass under $\lambda_t$. The generator is symmetric for the counting measure.

A \emph{replacement} is a pair $j=(i,a)$ of a coordinate and a letter. We write $\vy^j=\vy^{i,a}$ and $D_jg(\vy)=g(\vy^j)-g(\vy)$, and sums over $j$ at a point $\vy$ run over all $i$ and all $a\ne \evy_i$. For bits $j$ is the flip of bit $i$.
The pairs $(\vy,\vy^j)$ are the ordered pairs of points that differ in exactly one letter, so $\vy$ and $\vy^j$ can be exchanged in every sum over $\vy$ and $j$. In particular
\begin{equation}\label{eq:energy-exchange}
\En_\lambda(g)=\frac2{|\sA|}\sum_{\vy,j}\lambda(\vy)\,(D_jg(\vy))^2=\frac2{|\sA|}\sum_{\vy,j}\lambda(\vy^j)\,(D_jg(\vy))^2\qquad\text{for every law }\lambda .
\end{equation}
The \emph{modified log-Sobolev constant} $\Cmod(\lambda)$ of a law $\lambda$ on $\sS$ is the smallest constant such that, for all functions $g>0$ on $\sS$,
\begin{equation}\label{eq:Cmod}
\Ent_\lambda(g)\le\Cmod(\lambda)\,\EnM_\lambda(g),\qquad\EnM_\lambda(g)=\frac2{|\sA|}\sum_{\vy,j}\lambda(\vy)\,\psid\big(g(\vy)\,\big|\,g(\vy^j)\big) .
\end{equation}
All derivatives along uniform noise in this paper are cases of the following identity.

\begin{lemma}[Derivatives along uniform noise]\label{lem:unif-derivative}
\begin{enumerate}[label=(\alph*)]
\item\label{it:ud-general} Let $\xi_t,\lambda_t>0$ be two solutions of $\partial_t\xi_t=\gen\xi_t$ on $\sS$, let $u_t=\xi_t/\lambda_t$, and let $\varphi$ be twice differentiable on $(0,\infty)$ (for $\varphi(s)=s^2$, only $\lambda_t>0$ is needed). Then
\begin{equation}\label{eq:M-derivative}
\frac{\de}{\de t}\lambda_t\big[\varphi(u_t)\big]=-\frac2{|\sA|}\sum_{\vy,j}\lambda_t(\vy)\,\Big[\varphi(u)-\varphi(v)-\varphi'(v)(u-v)\Big]
\end{equation}
with $u=u_t(\vy)$ and $v=u_t(\vy^j)$. The bracket is $\psid(u|v)$ for $\varphi(s)=s\log s$, $(u-v)^2$ for $\varphi(s)=s^2$, and $u^p+(p-1)v^p-p\,u\,v^{p-1}$ for $\varphi(s)=s^p$.
\item\label{it:ud-KL} Let $\mu,\nu$ be two laws on $\sS$, $t>0$ and $h=\mu_t/\nu_t$. Then
\begin{equation}\label{eq:unif-derivative}
\errf(t)=\EnM_{\nu_t}(h),
\end{equation}
and the second identities in \eqref{eq:rates} and \eqref{eq:all-levels} hold.
\end{enumerate}
\end{lemma}
\begin{proof}[Proof of Lemma~\ref{lem:unif-derivative}]
\ref{it:ud-general} The derivative of $\lambda\varphi(\xi/\lambda)$ is $\varphi'(u)\,\partial_t\xi+(\varphi(u)-u\varphi'(u))\,\partial_t\lambda$. The generator is symmetric, so for every function $w$ on $\sS$ and $\eta=\xi_t$ or $\lambda_t$ we have $\sum_\vy w\,\gen\eta=\frac2{|\sA|}\sum_{\vy,j}\eta(\vy)(w(\vy^j)-w(\vy))$. With $\xi_t(\vy)=\lambda_t(\vy)\,u$, the term of $\vy$ and $j$ in the sum is $\lambda_t(\vy)$ times
\[
u\big(\varphi'(v)-\varphi'(u)\big)+\varphi(v)-v\varphi'(v)-\varphi(u)+u\varphi'(u)=-\big[\varphi(u)-\varphi(v)-\varphi'(v)(u-v)\big].
\]

\ref{it:ud-KL} Part~\ref{it:ud-general} with $\xi_t=\mu_t$, $\lambda_t=\nu_t$ and $\varphi(s)=s\log s$ gives the derivative $-\EnM_{\nu_t}(h)$. For the first identity let $a=\mu_t(\vy^j)/\mu_t(\vy)$ and $b=\nu_t(\vy^j)/\nu_t(\vy)$, so that $a/b=h(\vy^j)/h(\vy)$. As $\psid$ is homogeneous,
\[
\mu_t(\vy)\,\psid(a|b)=\nu_t(\vy^j)\,\psid\big(h(\vy^j)\,|\,h(\vy)\big).
\]
Sum over $\vy$ and $j$ and exchange $\vy$ and $\vy^j$. This is a case of an identity of \citet[Eq.~(18)]{HMS}. As $t\to\infty$ both laws tend to the uniform law, so $\KL(\mu_t\|\nu_t)\to0$. Integrate the derivative from $\tlo$ to $\infty$.
\end{proof}

\paragraph{Gaussian noise}
For $\vx\in\sS$ let $\vv_\vx=(\vv_{\evx_1},\dots,\vv_{\evx_d})\in\R^{dm}$, so that $p_\sigma$ is the law of $\vv_\rmX+\sigma\rmG$ for $\rmX\sim\mu$, with $\rmG$ standard Gaussian in $\R^{dm}$. Two of these points are at distance at most $\sqrt d\,\Rmax$. The density of $p_\sigma$ is
$p_\sigma(\vy)=(2\pi\sigma^2)^{-dm/2}\,\E_{\mu}e^{-|\vy-\vv_\rmX|^2/(2\sigma^2)}$. Differentiating under the finite sum,
\begin{equation}\label{eq:tweedie}
\nabla\log p_\sigma(\vy)=\frac{\E_{\mu}\big[(\vv_\rmX-\vy)\,e^{-|\vy-\vv_\rmX|^2/(2\sigma^2)}\big]}
{\sigma^2\,\E_{\mu}e^{-|\vy-\vv_\rmX|^2/(2\sigma^2)}}
=\frac{\E_{p}[\vv_\rmX\mid \vy]-\vy}{\sigma^2},
\end{equation}
where $\E_p[\vv_\rmX\mid \vy]$ is the posterior mean of $\vv_\rmX$ given $\vv_\rmX+\sigma \rmG=\vy$ for $\rmX\sim\mu$. The same holds for $q_\sigma$, with the posterior mean $\E_q[\vv_\rmX\mid \vy]$ for $\rmX\sim\nu$.

\begin{lemma}[The derivative along Gaussian noise]\label{lem:gauss-derivative}
Let $\mu,\nu$ be two laws on $\sS$, with the noisy laws $p_\sigma,q_\sigma$ of \eqref{eq:p} and \eqref{eq:q}.
\begin{enumerate}[label=(\alph*)]
\item\label{it:gd-score} For every $\sigma>0$ and every $\vy$,
\[
\Big|\nabla\log\frac{p_\sigma}{q_\sigma}(\vy)\Big|\le\frac{\sqrt d\,\Rmax}{\sigma^2}\qquad\text{and}\qquad\err(\sigma)\le\frac{d\Rmax^2}{\sigma^4}.
\]
\item\label{it:gd-derivative} The first identity in \eqref{eq:rates} holds for every $\sigma>0$, and for all $0<\glo\le\ghi$,
\begin{equation}\label{eq:debruijn}
\KL(p_{\glo}\|q_{\glo})=\frac12\int_{\glo^2}^{\ghi^2}\err(\sigma)\,\de\sigma^2+\KL(p_{\ghi}\|q_{\ghi}).
\end{equation}
\item\label{it:gd-levels} For every $\sigma>0$, $\KL(p_\sigma\|q_\sigma)\le d\Rmax^2/(2\sigma^2)$, and the first identity in \eqref{eq:all-levels} holds.
\end{enumerate}
\end{lemma}
\begin{proof}[Proof of Lemma~\ref{lem:gauss-derivative}]
\ref{it:gd-score} By \eqref{eq:tweedie},
\[
\Big|\nabla\log\frac{p_\sigma}{q_\sigma}(\vy)\Big|=\frac{|\E_p[\vv_\rmX\mid \vy]-\E_q[\vv_\rmX\mid \vy]|}{\sigma^2} .
\]
All posterior means lie in the convex hull of the points $\vv_\vx$, whose diameter is at most $\sqrt d\,\Rmax$. The square of this bound, averaged under $p_\sigma$, bounds $\err(\sigma)$.

\ref{it:gd-derivative} Write $p=p_\sigma$, $q=q_\sigma$ and $\ell=\log(p/q)$. The densities are finite mixtures of Gaussians and solve the heat equation $\partial p=\frac12\Delta p$ in the variance $\sigma^2$. By \ref{it:gd-score}, $|\ell(\vy)|$ grows at most linearly in $|\vy|$ and $p(\vy)/q(\vy)\le e^{c_1(1+|\vy|)}$, while $\nabla q/q$ and $\Delta q/q$ grow at most linearly and quadratically, and $p,q$ and their derivatives have Gaussian tails---all uniformly for $\sigma$ in compact subsets of $(0,\infty)$. Hence we may differentiate under the integral and integrate by parts:
\[
\frac{\de}{\de\sigma^2}\int p\,\ell=\frac12\int(\Delta p)\,\ell-\frac12\int\frac pq\,\Delta q
=-\frac12\int\nabla p\cdot\nabla\ell+\frac12\int\frac pq\,\nabla\ell\cdot\nabla q=-\frac12\int p\,|\nabla\ell|^2 .
\]
Integrate over $\sigma^2\in[\glo^2,\ghi^2]$ for the second formula.

\ref{it:gd-levels} The KL divergence is jointly convex, and two Gaussian laws with the same covariance satisfy
\[
\KL\big(\Normal(\vv_\vx,\sigma^2\id)\,\big\|\,\Normal(\vv_{\vx'},\sigma^2\id)\big)=\frac{|\vv_\vx-\vv_{\vx'}|^2}{2\sigma^2}\le\frac{d\Rmax^2}{2\sigma^2} .
\]
This is the first claim. Letting $\ghi\to\infty$ in \eqref{eq:debruijn} yields the first identity in \eqref{eq:all-levels}.
\end{proof}

\begin{lemma}[Strength of Gaussian noise]\label{lem:gauss-chi}
For $\vv,\vv'\in\R^m$ and $\sigma>0$,
\[
\chisq\big(\Normal(\vv,\sigma^2\id)\,\big\|\,\Normal(\vv',\sigma^2\id)\big)=e^{|\vv-\vv'|^2/\sigma^2}-1 .
\]
Hence Gaussian noise of level $\sigma$ on the letters has strength at most $e^{\Rmax^2/\sigma^2}-1>0$.
\end{lemma}
\begin{proof}[Proof of Lemma~\ref{lem:gauss-chi}]
Let $\vw=\vv-\vv'$. The density of the first law with respect to the second at $\vv'+\sigma\vg$ is $\exp(\vw\cdot\vg/\sigma-|\vw|^2/(2\sigma^2))$. For a standard Gaussian vector $\rmG$,
\[
\E\exp\Big(\frac{2\,\vw\cdot\rmG}\sigma-\frac{|\vw|^2}{\sigma^2}\Big)=\exp\Big(\frac{2|\vw|^2}{\sigma^2}-\frac{|\vw|^2}{\sigma^2}\Big)=e^{|\vw|^2/\sigma^2}.
\]
Subtract one; distinct letters satisfy $0<|\vv_a-\vv_b|\le\Rmax$.
\end{proof}

For one bit the Gaussian posterior is explicit. Let $\rX=\pm1$ have the mean $B$, let $\rY=\rX+\sqrt v\,\rG$, and put $s=1/v$, $z=s\rY$ and $\theta=\tanh z$. By Bayes' rule
\begin{equation}\label{eq:one-noisy-bit}
\E[\rX\mid\rY]=\frac{B+\theta}{1+B\theta},\qquad z\ \text{ has the density }\ e^{-s/2}g_s(z)\,\cosh z\,(1+B\theta),
\end{equation}
where $g_s$ is the density of $\Normal(0,s)$. In particular, the density of $\rY$ with respect to that for a fair bit is $1+B\theta$.

\paragraph{One level of either noise} The four functional inequalities bound the distance of two noisy laws by the score error at the same level.

\begin{lemma}[One level]\label{lem:one-level}
Let $P\ll Q$ on $\R^n$, where $Q$ has a continuous and positive density and $h=\de P/\de Q$ has a weak gradient with relative Fisher information $I_{\mathrm{F}}(P\|Q):=\E_P|\nabla\log h|^2<\infty$. Then
\[
\KL(P\|Q)\le\tfrac14\,\CLS(Q)\,I_{\mathrm{F}}(P\|Q),\qquad \TV(P,Q)^2\le\tfrac14\,\CP(Q)\,I_{\mathrm{F}}(P\|Q).
\]
In particular, for all laws $\mu,\nu$ on $\sS$ and all $\sigma,t>0$,
\begin{align*}
\KL(p_\sigma\|q_\sigma)&\le\tfrac14\,\CLS(q_\sigma)\,\err(\sigma),&\TV(p_\sigma,q_\sigma)^2&\le\tfrac14\,\CP(q_\sigma)\,\err(\sigma),\\
\KL(\mu_t\|\nu_t)&\le\Cgrad(\nu_t)\,\errf(t),&\TV(\mu_t,\nu_t)^2&\le\CgradP(\nu_t)\,\errf(t).
\end{align*}
\end{lemma}
\begin{proof}[Proof of Lemma~\ref{lem:one-level}]
For any $P\ll Q$, let $f=\sqrt{\de P/\de Q}$ and $b=\E_Qf$. Then $\E_Qf^2=1$ and $\Ent_Q(f^2)=\KL(P\|Q)$, and by the Cauchy--Schwarz inequality
\[
\TV(P,Q)=\tfrac12\,\E_Q\big[|f-1|\,(f+1)\big]\le\tfrac12\sqrt{(2-2b)(2+2b)}=\sqrt{1-b^2}=\sqrt{\Var_Q(f)} .
\]
It remains to bound the energy of $f$. On $\R^n$, for $\eta>0$ the function $\sqrt{h+\eta}$ has weak gradient $\nabla h/(2\sqrt{h+\eta})$, whose norm is at most $\frac12\sqrt h\,|\nabla\log h|\in L^2(Q)$ (vanishing where $h=0$, since $\nabla h=0$ almost everywhere on $\{h=0\}$ by Stampacchia's lemma, with $\sqrt h\,\nabla\log h:=(\nabla h/\sqrt h)\indi{h>0}$). Letting $\eta\downarrow0$, dominated convergence shows that $f=\sqrt h$ has weak gradient $\frac12\sqrt h\,\nabla\log h$, with $\E_Q|\nabla f|^2=\frac14I_{\mathrm{F}}(P\|Q)<\infty$, so Lemma~\ref{lem:test-functions} applies to $f$. For $P=p_\sigma$ and $Q=q_\sigma$, $I_{\mathrm{F}}(p_\sigma\|q_\sigma)=\err(\sigma)<\infty$ by Lemma~\ref{lem:gauss-derivative}\ref{it:gd-score}. For uniform noise,
\begin{equation}\label{eq:psi-root}
\psid(a|b)\ge(\sqrt a-\sqrt b)^2\qquad\text{gives}\qquad\En_{\nu_t}(f)\le\EnM_{\nu_t}(f^2)=\errf(t)
\end{equation}
by \eqref{eq:unif-derivative}. The first inequality holds because $a\log\frac ab=2a\log\sqrt{a/b}\ge2a-2\sqrt{ab}$. For Gaussian noise, the Poincar\'e bound in total variation is due to \citet[Theorem~3.1(a)]{GLWY} (whose total variation norm is twice ours and whose Fisher information is a quarter of $\err$).
\end{proof}

\appendixpart{Part II}{Proofs for learning}
Theorem~\ref{thm:band} is proved in Section~\ref{sec:results-gauss}, and Theorem~\ref{thm:price-sharp} is proved in Appendix~\ref{app:price-sharp} using the block construction shared with Theorem~\ref{thm:log}. This part proves Propositions~\ref{prop:two-spin} and~\ref{prop:lower-end} and Theorems~\ref{thm:lower}, \ref{thm:cut-flip}, and~\ref{thm:poincare}.

%%%%%%%%%%%%%%%%%%%%%%%%%%%%%%%%%%%%%%%%%%%%%%
%% Learning, Gaussian lower bounds
%%%%%%%%%%%%%%%%%%%%%%%%%%%%%%%%%%%%%%%%%%%%%%
\section{Gaussian lower bounds}\label{app:score}
\suppressfloats[t]% the next figure belongs to this section
\begin{figure}[t]
\centering
\includegraphics[width=\textwidth]{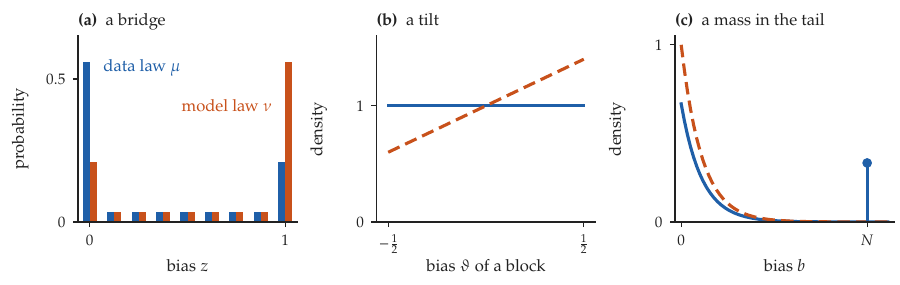}
\caption{\emph{Three examples of this paper differ only in the law of a hidden bias.} The bits are independent, given a bias that all bits of a block share. Blue: the law of the bias under the data law $\mu$. Orange: its law under the model law $\nu$. (a)~The laws exchange the weights of the two ends, and a bridge of small masses in between keeps both well connected (Theorem~\ref{thm:lower}, drawn from \eqref{eq:kappas} with $d=8$ and $\bmass=0.3$). (b)~The model law tilts the density of the bias (Theorem~\ref{thm:log}, drawn from Definition~\ref{def:block} with $a=0.4$). (c)~The data law has more mass far in the tail (Theorem~\ref{thm:poincare}\ref{it:poincare-kl}, drawn from \eqref{eq:pf-laws} with $N=9$). The dot is this mass. The proofs use a thinner bridge and a smaller tilt, and let $N$ tend to infinity.}
\label{fig:hidden-bias}
\end{figure}

\subsection{Proof of Proposition~\ref{prop:two-spin} (two bits)}\label{app:two-bits}
\begin{proof}[Proof of Proposition~\ref{prop:two-spin}]
Steps 1 to 4 are for $d=2$.

\emph{Step 1: reduction to one bit.} Both laws have the form $\rmX=\rS\,(1,1)$ with a bit $\rS$, whose mean is $\frac12$ under $\mu$ and $-\frac12$ under $\nu$. Only the component of $\rmY=\rmX+\sigma\rmG$ along $(1,1)$ depends on $\rS$, and $\frac12(\rY_1+\rY_2)$ is $\rS$ after Gaussian noise of variance $v=\sigma^2/2$. Let $M_1$ and $M_2$ be the posterior means of $\rS$ under $\mu$ and $\nu$. In the notation of \eqref{eq:one-noisy-bit}, with $s=2/\sigma^2$,
\[
M_1-M_2=\frac{\frac12+\theta}{1+\frac12\theta}-\frac{\theta-\frac12}{1-\frac12\theta}=\frac{1-\theta^2}{1-\frac14\theta^2}\le\frac4{3\cosh^2z} .
\]

\emph{Step 2: the score error.} The posterior means of $\rmX$ are $M_1(1,1)$ and $M_2(1,1)$, so by \eqref{eq:tweedie} the squared difference of the scores is $2(M_1-M_2)^2/\sigma^4$. It is even in $z$, so the term $\frac12\theta$ in the density of $z$ does not contribute to its mean. With $g_s\le(2\pi s)^{-1/2}=\sigma/(2\sqrt\pi)$ and $\int\cosh^{-3}z\,\de z=\frac\pi2$,
\[
\err(\sigma)\le\frac2{\sigma^4}\cdot\frac{16}9\,e^{-1/\sigma^2}\,\frac\sigma{2\sqrt\pi}\int\frac{\de z}{\cosh^3z}=\frac{8\sqrt\pi}9\,\sigma^{-3}\,e^{-1/\sigma^2}\le2\,\sigma^{-3}\,e^{-1/\sigma^2}.
\]

\emph{Step 3: total variation.} The two densities of $\frac12(\rY_1+\rY_2)$ differ by half the difference of the densities of $\Normal(\pm1,v)$, whose sign is that of the position. With a standard Gaussian variable $\rG$,
\[
\TV(p_\sigma,q_\sigma)=\tfrac12\Big(1-2\,\P\big(\rG>\sqrt2/\sigma\big)\Big)\ge\tfrac12\big(1-e^{-1/\sigma^2}\big).
\]

\emph{Step 4: the constant $\Cgrad(\mu)=\Cgrad(\nu)=\log3$.} Let $\lambda$ be one of the two laws, let $w\in\{\frac14,\frac34\}$ be its mass at $(1,1)$, and let $f$ take the value $a$ at $(1,1)$ and $b$ at $(-1,-1)$. By Lemma~\ref{lem:two-point},
\[
\Ent_\lambda(f^2)\le b(\tfrac14)\,(a-b)^2,\qquad b(\tfrac14)=\frac{\frac3{16}\log3}{1/2}=\tfrac38\log3,
\]
and this constant is optimal. Let $c$ be the value of $f$ at $(1,-1)$. In the energy this point contributes
\[
w\,(c-a)^2+(1-w)(c-b)^2\ge w(1-w)(a-b)^2=\tfrac3{16}(a-b)^2,
\]
with equality at $c=wa+(1-w)b$. The point $(-1,1)$ contributes the same. So the least energy is $2\cdot\frac3{16}(a-b)^2=\frac38(a-b)^2$, and $\Cgrad(\lambda)=\log3$.

\emph{Step 5: more bits, and the rounding level.} For $d>2$ the additional bits are independent of the first two and have the same law under $\mu$ and $\nu$. So the score error, the KL divergence and the total variation distance do not change. By tensorization $\Cgrad(\mu)=\Cgrad(\nu)=\max\{\log3,\frac12\}=\log3$, where functions of the first two bits show that the constant is not smaller.
For $\sigma_\delta^2=1/(2\log(d/\delta))$ we have $\sigma_\delta<1$, because $d/\delta\ge2$ and $2\log2>1$, and $e^{-1/\sigma_\delta^2}=(\delta/d)^2\le\frac14$. The bound on $\err(\sigma_\delta)$ is the one above, and by Pinsker's inequality
\[
\KL(p_{\sigma_\delta}\|q_{\sigma_\delta})\ge2\,\TV(p_{\sigma_\delta},q_{\sigma_\delta})^2\ge\tfrac12\big(1-(\delta/d)^2\big)^2\ge\tfrac9{32}.
\]
\end{proof}

\subsection{Proof of Theorem~\ref{thm:lower} (the sharp exponent)}\label{app:lower}
We first prove the result for bits ($\Rmax=2$, $|\sA|=2$) and reduce general alphabets to bits in Step~5. For $0<\bias<1/4$ and $0\le z\le1$, let $\lambda_z$ be the product law on $\{-1,1\}^d$ with $+1$ probability $p_z=\bias(1+z)$ on each bit. Recall $b$ from \eqref{eq:two-point}.

\begin{lemma}[A thin bridge is enough for the clean law]\label{lem:input}
Let $0<\bias<\frac14$ and $0<\bmass<1$, and let $\Pi$ be a law on the mesh $\{0,\frac1d,\dots,1\}$ that gives every mesh point a mass of at least $\bmass/(d+1)$. Then $\bar\lambda=\int\lambda_z\,\de\Pi(z)$ satisfies
\[
\Cgrad({\bar\lambda})\le\sup_{\bias\le p\le2\bias}b(p)+2\bias\log\frac{d+1}\bmass
+\frac{e\,d\bias^2}{2\bmass}\Big(1+\frac1d\Big).
\]
\end{lemma}

\begin{proof}[Proof of Lemma~\ref{lem:input}]
Let $f$ be a function on the cube, $m_z=\lambda_zf$ and $v_z=\Var_{\lambda_z}(f)$, so
$\lambda_z(f^2)=m_z^2+v_z$. By the chain rule and
Lemma~\ref{lem:entropy-facts}\ref{it:concave},
\begin{align}
\Ent_{\bar\lambda}(f^2)&=\int\Ent_{\lambda_z}(f^2)\,\de\Pi(z)+\Ent_\Pi(m_z^2+v_z)\notag\\
&\le\int\Ent_{\lambda_z}(f^2)\,\de\Pi(z)+\Ent_\Pi(v_z)+\Ent_\Pi(m_z^2),\label{eq:three-terms}
\end{align}
and $\int\En_{\lambda_z}(f)\,\de\Pi(z)=\En_{\bar\lambda}(f)$.

\emph{First term.} Tensorization and Lemma~\ref{lem:two-point} give $\Ent_{\lambda_z}(f^2)\le b(p_z)\,\En_{\lambda_z}(f)$, so integrating yields at most $\sup_{\bias\le p\le2\bias}b(p)\,\En_{\bar\lambda}(f)$.

\emph{Second term.} Every atom $z_j$ of $\Pi$ has mass $\Pi_j\ge\bmass/(d+1)$. With $\bar v=\int v_z\,\de\Pi$, we have $v_{z_j}/\bar v\le1/\Pi_j\le(d+1)/\bmass$, hence $\Ent_\Pi(v_z)=\sum_j\Pi_jv_{z_j}\log(v_{z_j}/\bar v)\le\bar v\log((d+1)/\bmass)$. Tensorization of variance gives $v_z\le p_z(1-p_z)\,\En_{\lambda_z}(f)\le2\bias\,\En_{\lambda_z}(f)$, so $\bar v\le2\bias\,\En_{\bar\lambda}(f)$.

\emph{Third term.} Let $m_1=\inf|m|$ and $m_2=\sup|m|$. Since $s\log s$ lies below its chord on $[m_1^2,m_2^2]$, $\Ent_\Pi(m_z^2)$ is largest for a two-point law on $\{m_1^2,m_2^2\}$, giving $\Ent_\Pi(m_z^2)\le\frac12(m_2-m_1)^2\le\frac12(\osc m)^2$ (where $\osc m=\sup m-\inf m$) by Lemma~\ref{lem:two-point}. By Lemma~\ref{lem:common} (with $\frac{\de p_z}{\de z}=\bias$), $|m_z'|^2\le d\bias^2\,\En_{\lambda_z}(f)$, so Cauchy--Schwarz on $[0,1]$ yields
\[
\Ent_\Pi(m_z^2)\le\frac12\Big(\int_0^1|m_z'|\,\de z\Big)^2\le\frac{d\bias^2}2\int_0^1\En_{\lambda_z}(f)\,\de z.
\]
For $\frac jd\le z\le\frac{j+1}d$, $\frac{1+z}{1+j/d}\le1+\frac1d$ implies $\lambda_z(\vx)\le(1+\frac1d)^d\lambda_{j/d}(\vx)\le e\,\lambda_{j/d}(\vx)$ for every $\vx$. Since $\frac\bmass{d+1}\sum_j\lambda_{j/d}\le{\bar\lambda}$,
\[
\int_0^1\En_{\lambda_z}(f)\,\de z\le\frac ed\sum_{j=0}^{d-1}\En_{\lambda_{j/d}}(f)\le\frac e\bmass\Big(1+\frac1d\Big)\En_{\bar\lambda}(f).
\]
Inserting the three bounds in \eqref{eq:three-terms} completes the proof.
\end{proof}

Set $L=1/\sigma^2$, $\Gamma_\pm=\Normal(\pm1,\sigma^2)$ and $\varrho(y)=(\de\Gamma_+/\de\Gamma_-)(y)=e^{2y/\sigma^2}$. Under $\Gamma_-$, $\log\varrho$ is normal with mean $-2L$ and variance $4L$. The noisy law of $\lambda_z$ is $P_z=Q_z^{\otimes d}$ with $Q_z=u_z\Gamma_-$ and $u_z=1-p_z+p_z\varrho$. For $0<\bmass<1$, define
\begin{equation}\label{eq:kappas}
\begin{aligned}
\Pi_1&=(1-\bmass)\big(\tfrac34\delta_0+\tfrac14\delta_1\big)+\frac\bmass{d+1}\sum_{j=0}^d\delta_{j/d},\\
\Pi_2&=(1-\bmass)\big(\tfrac14\delta_0+\tfrac34\delta_1\big)+\frac\bmass{d+1}\sum_{j=0}^d\delta_{j/d},
\end{aligned}
\end{equation}
and put $\mu=\int\lambda_z\,\de\Pi_1(z)$, $\nu=\int\lambda_z\,\de\Pi_2(z)$, $p_\sigma=\int P_z\,\de\Pi_1(z)$, and $q_\sigma=\int P_z\,\de\Pi_2(z)$. Put
\[
J(\bias)=\int\frac{(\varrho-1)^2}{u_0}\,\de\Gamma_-,\qquad u_0=1-\bias+\bias \varrho,
\]
so that $\chisq(Q_1\|Q_0)=\bias^2J(\bias)$.

\begin{lemma}[The choice of the bias]\label{lem:J}
Let $\bias_1=30\sqrt L\,e^{-6L}$. There is an absolute constant $L_0$ such that for all $L\ge L_0$:
\begin{enumerate}[label=(\alph*)]
\item\label{it:J-bounds} $\frac1{10}e^{4L}\le J(\bias)\le\frac43e^{4L}$ for every $\bias\in(0,\bias_1]$;
\item for every $d\ge e^{8L}$ there is $\bias\in(0,\bias_1]$ with
\begin{equation}\label{eq:choice}
d\,\bias^2J(\bias)=60\,L.
\end{equation}
\end{enumerate}
\end{lemma}

\begin{proof}[Proof of Lemma~\ref{lem:J}]
For $L\ge L_0$, $\bias\le\bias_1\le\frac14$ and $u_0\ge\frac34$. Lemma~\ref{lem:gauss-chi} gives the upper bound
\[
J(\bias)\le\tfrac43\,\E_{\Gamma_-}(\varrho-1)^2=\tfrac43\,\chisq(\Gamma_+\|\Gamma_-)=\tfrac43\,(e^{4L}-1).
\]
For the lower bound, $(\varrho-1)^2\ge\varrho^2-2\varrho$ and $u_0\ge\frac34$ give $J(\bias)\ge\int(\varrho^2/u_0)\,\de\Gamma_--\frac83$. On $\{\bias\varrho\le1\}$ we have $u_0\le2$, and under the probability with density $\varrho^2e^{-4L}$ relative to $\Gamma_-$, $\log\varrho\sim\Normal(6L,4L)$. Since $\log(1/\bias)\ge6L-\log(30\sqrt L)$,
\[
\int\frac{\varrho^2}{u_0}\,\de\Gamma_-\ge\tfrac12e^{4L}\,\P\Big(\Normal(0,1)\le-\frac{\log(30\sqrt L)}{2\sqrt L}\Big)\ge\tfrac18e^{4L}
\]
for $L\ge L_0$, so $J(\bias)\ge\frac18e^{4L}-\frac83\ge\frac1{10}e^{4L}$. Finally, $\bias\mapsto d\bias^2J(\bias)$ is continuous, vanishes at $0$, and at $\bias_1$ is at least $e^{8L}\cdot900Le^{-12L}\cdot\frac1{10}e^{4L}=90L>60L$, giving \eqref{eq:choice} by the intermediate value theorem.
\end{proof}

\begin{lemma}[One coordinate]\label{lem:lower-coordinate}
Let $0<\bias<\frac14$ and $J=J(\bias)\ge\frac43$. For $z\in[0,1]$ let $m_z(y)=\frac{2p_z\varrho(y)}{u_z(y)}-1$ be the posterior mean $\E[\rX_i\mid\rX_i+\sigma\rG_i=y]$ under $\lambda_z$, and let $B_1(y)=\frac{81}4\,\bias^2\varrho(y)^2/u_0(y)^4$. Then:
\begin{enumerate}[label=(\alph*)]
\item\label{it:lc-overlap} $\int\sqrt{Q_0Q_1}\le1-\frac{\bias^2J}{12}\le e^{-\bias^2J/12}$;
\item\label{it:lc-mean} $|m_z(y)-m_{z'}(y)|^2\le B_1(y)$ for all $z,z'\in[0,1]$ and all $y$;
\item\label{it:lc-B} $\E_{Q_z}B_1\le288\,\bias^2J$ for all $z\in[0,1]$.
\end{enumerate}
\end{lemma}
\begin{proof}[Proof of Lemma~\ref{lem:lower-coordinate}]
Since $\bias\le p_z\le2\bias$ and $1-2\bias\ge\frac23(1-\bias)$ for $\bias<\frac14$, we have $\frac23u_0\le u_z\le2u_0$ for all $z\in[0,1]$.

\ref{it:lc-overlap} As $u_1-u_0=\bias(\varrho-1)$ and $(\sqrt{u_1}+\sqrt{u_0})^2\le2(u_1+u_0)\le6u_0$,
\[
2-2\int\sqrt{Q_0Q_1}=\int\frac{\bias^2(\varrho-1)^2}{(\sqrt{u_1}+\sqrt{u_0})^2}\,\de\Gamma_-\ge\frac{\bias^2J}6.
\]

\ref{it:lc-mean} Differentiating $m_z$ using $\frac{\de p_z}{\de z}=\bias$ and $\frac{\de u_z}{\de z}=\bias(\varrho-1)$ yields
\[
\frac{\de m_z}{\de z}=\frac{2\varrho\,[\bias u_z-p_z\bias(\varrho-1)]}{u_z^2}=\frac{2\bias\varrho}{u_z^2}\le\frac{9\,\bias\varrho}{2u_0^2}=\sqrt{B_1}.
\]
Integrate between $z$ and $z'$, which are at distance at most one.

\ref{it:lc-B} Using $u_z\le2u_0$, $u_0\ge\frac34$, $\varrho^2\le2(\varrho-1)^2+2$, and $\int u_0^{-1}\,\de\Gamma_-\le\frac43$,
\[
\E_{Q_z}B_1\le\frac{81}2\,\bias^2\int\frac{\varrho^2}{u_0^3}\,\de\Gamma_-\le72\,\bias^2\int\frac{\varrho^2}{u_0}\,\de\Gamma_-\le72\,\bias^2\Big(2J+\frac83\Big)\le288\,\bias^2J.\qedhere
\]
\end{proof}

For the posterior calculation, put $h(z)=\Pi_1(\{z\})/\Pi_2(\{z\})\in[\frac13,3]$, $\pi_\vy(z)=\Pi_2(\{z\})P_z(\vy)/q_\sigma(\vy)$ (the posterior of $z$ given $\vy$ under $q_\sigma$), and $\vm_z(\vy)=(m_z(\evy_i))_{i\le d}$.

\begin{lemma}[Score error and posterior uncertainty]\label{lem:lower-covariance}
With $B(\vy)=\sum_{i=1}^d B_1(\evy_i)$ and $\pi=\pi_\vy$,
\begin{equation}\label{eq:FI-cov}
 \err(\sigma)\le\frac{64}{3\sigma^4}\int B(\vy)
 \left[\pi(0<z<1)+\sqrt{\pi(0)\pi(1)}\right]\de q_\sigma(\vy).
\end{equation}
\end{lemma}
\begin{proof}[Proof of Lemma~\ref{lem:lower-covariance}]
Under $p_\sigma$, the posterior of $z$ given $\vy$ is $h\pi_\vy/\E_{\pi_\vy}h$ with $p_\sigma(\vy)/q_\sigma(\vy)=\E_{\pi_\vy}h\in[\frac13,3]$, while given $(z,\vy)$ the bits have conditional mean $\vm_z(\vy)$. By Tweedie's formula \eqref{eq:tweedie},
\[
\nabla\log\frac{p_\sigma}{q_\sigma}(\vy)=\frac{\E_{p_\sigma}[\rmX\mid\vy]-\E_{q_\sigma}[\rmX\mid\vy]}{\sigma^2}=\frac{\Cov_{\pi_\vy}(h,\vm_z)}{\sigma^2\,p_\sigma(\vy)/q_\sigma(\vy)},
\]
and since $p_\sigma/q_\sigma\ge\frac13$,
\[
\err(\sigma)=\frac1{\sigma^4}\int\frac{|\Cov_{\pi_\vy}(h,\vm_z)|^2}{p_\sigma/q_\sigma}\,\de q_\sigma\le\frac3{\sigma^4}\int\big|\Cov_{\pi_\vy}(h,\vm_z)\big|^2\,\de q_\sigma(\vy).
\]
Let $z^*$ be the more likely of $0$ and $1$ under $\pi=\pi_\vy$. Subtracting $\vm_{z^*}$ from $\vm_z$ and using $|h-\E_\pi h|\le\frac83$ and Lemma~\ref{lem:lower-coordinate}\ref{it:lc-mean} gives
\[
\big|\Cov_\pi(h,\vm_z)\big|=\big|\E_\pi\big[(h-\E_\pi h)(\vm_z-\vm_{z^*})\big]\big|\le\tfrac83\sqrt{B(\vy)}\;\pi(z\ne z^*).
\]
Finally, $\pi(z\ne z^*)^2\le\pi(z\ne z^*)=\pi(0<z<1)+\min\{\pi(0),\pi(1)\}\le\pi(0<z<1)+\sqrt{\pi(0)\pi(1)}$. Substituting into the integral yields \eqref{eq:FI-cov}.
\end{proof}

\begin{proof}[Proof of Theorem~\ref{thm:lower}]
Steps 1--4 prove the bit case ($|\sA|=2$, $\Rmax=2$) with $L=1/\sigma^2$ and $L\ge L_1(\Cst)$ sufficiently large depending only on $\Cst$.

\emph{Step 1: the parameters.} Let $d\ge e^{8L}$, choose $\bias\in(0,\bias_1]$ satisfying \eqref{eq:choice}, write $J=J(\bias)$, and set
\begin{equation}\label{eq:eps}
\bmass=\frac{2d\bias^2}{\Cst}=\frac{120\,L}{\Cst\,J}\le\frac{1200\,L}{\Cst}\,e^{-4L}.
\end{equation}
For $L\ge L_1(\Cst)$ we have $\bmass<1$, $\bias<\frac14$, $J\ge\frac43$, and $d\ge10$, so Lemmas~\ref{lem:input}--\ref{lem:lower-covariance} apply.

\emph{Step 2: the clean laws.} Both $\Pi_1$ and $\Pi_2$ give every mesh point mass at least $\bmass/(d+1)$, so Lemma~\ref{lem:input} applies. As $L\to\infty$ uniformly in $d\ge e^{8L}$: the first term vanishes since $\bias\le\bias_1\to0$; the second vanishes because $\bias^2=\frac{60L}{dJ}=\bigO(L/d)$ and $\log(1/\bmass)\le4L+|\log\Cst|+\bigO(1)$, making $\bias\log((d+1)/\bmass)=\bigO(\sqrt{L/d}\,(\log d+L+|\log\Cst|))\to0$; and the third equals $\frac{e\,\Cst}4(1+\frac1d)<\frac34\Cst$ by \eqref{eq:eps}. Thus $\Cgrad(\mu),\Cgrad(\nu)\le\Cst$ for $L\ge L_1(\Cst)$.

\emph{Step 3: the score error.} With $s=d\bias^2J=60L$, Lemma~\ref{lem:lower-coordinate}\ref{it:lc-B} gives $\E_{P_z}B\le288s$ for all $z$, so
\[
\int B\,\pi_\vy(0<z<1)\,\de q_\sigma=\sum_{0<z<1}\Pi_2(\{z\})\,\E_{P_z}B\le288\,s\,\bmass.
\]
For the second term in \eqref{eq:FI-cov}, $\sqrt{\pi_\vy(0)\pi_\vy(1)}\,q_\sigma(\vy)\le\frac12\sqrt{P_0(\vy)P_1(\vy)}$. By coordinate independence, $\sqrt{Q_0Q_1}\le\frac12(Q_0+Q_1)$, and Lemma~\ref{lem:lower-coordinate}\ref{it:lc-overlap},\,\ref{it:lc-B},
\[
\int B\sqrt{\pi_\vy(0)\,\pi_\vy(1)}\,\de q_\sigma\le\frac12\sum_{i=1}^d\Big[\int B_1\sqrt{Q_0Q_1}\Big]\Big[\int\sqrt{Q_0Q_1}\Big]^{d-1}\le144\,s\,e^{-(d-1)s/(12d)}.
\]
Since $d\ge10$, $(d-1)s/(12d)=5L(1-1/d)\ge4.5L$, so $e^{-4.5L}\le\frac{L}{\Cst}\,e^{-4L}$ for $L\ge L_1(\Cst)$. Substituting both integrals and \eqref{eq:eps} into \eqref{eq:FI-cov} gives $\err(\sigma)\le c_0'\,L^4e^{-4L}/\Cst=c_0'\,e^{-4/\sigma^2}/(\Cst\sigma^8)$ for an absolute constant $c_0'$.

\emph{Step 4: the laws are far apart.} Let $E=\{P_0\ge P_1\}$. By Lemma~\ref{lem:lower-coordinate}\ref{it:lc-overlap},
\[
P_0(E^c)+P_1(E)=\int\min\{P_0,P_1\}\le\Big(\int\sqrt{Q_0Q_1}\Big)^d\le e^{-d\bias^2J/12}=e^{-5L}.
\]
Since the bridges cancel in $p_\sigma-q_\sigma=\frac12(1-\bmass)(P_0-P_1)$,
\[
\TV(p_\sigma,q_\sigma)\ge\tfrac12(1-\bmass)\big(P_0(E)-P_1(E)\big)\ge\tfrac12(1-\bmass)(1-e^{-5L})\to\tfrac12,
\]
and Pinsker's inequality gives $\KL(p_\sigma\|q_\sigma)\ge2\,\TV(p_\sigma,q_\sigma)^2\ge\frac12-\smallO(1)$.

\emph{Step 5: general alphabets.} Let $a,b\in\sA$ satisfy $|\vv_a-\vv_b|=\Rmax$. Identifying $\{a,b\}$ with $\{\pm1\}$, any law $\lambda$ on $\{a,b\}^d$ corresponds to a bit law $\lambda'$ with $\En_\lambda(g)\ge\frac2{|\sA|}\En_{\lambda'}(g)$ (keeping only replacements between $a$ and $b$), so $\Cgrad(\lambda)\le\frac{|\sA|}2\Cgrad(\lambda')$. Set $u=2\sigma/\Rmax$, $\ve=(\vv_a-\vv_b)/\Rmax$, and $\bar\vv=\frac12(\vv_a+\vv_b)$. Then $\vv_{\rX_i}+\sigma\rmG_i=\bar\vv+\frac\Rmax2\rX_i'\ve+\sigma\rmG_i$, whose component along $\ve$ is $\frac\Rmax2(\rX_i'+u\rG_i')$ while orthogonal components are independent noise. Writing $p_u',q_u'$ and $\err'(u)$ for the noisy bit laws at level $u$, scaling by $\frac\Rmax2$ leaves $\KL$ and $\TV$ unchanged and gives $\err(\sigma)=\frac4{\Rmax^2}\err'(u)$. Since $d\ge e^{2\Rmax^2/\sigma^2}=e^{8/u^2}$, applying Steps 1--4 to bits at level $u$ with $2\Cst/|\sA|$ in place of $\Cst$ yields $\Cgrad(\mu),\Cgrad(\nu)\le\Cst$ and
\[
\err(\sigma)\le\frac4{\Rmax^2}\cdot\frac{|\sA|\,c_0'}{2\Cst\,u^8}\,e^{-4/u^2}=\frac{c_0'}{128}\cdot\frac{|\sA|}{\Cst\,\Rmax^2}\Big(\frac{\Rmax}{\sigma}\Big)^8 e^{-\Rmax^2/\sigma^2}.\qedhere
\]
\end{proof}

\subsection{Proof of Proposition~\ref{prop:lower-end} (the lower end)}\label{app:lower-end}
\begin{proof}[Proof of Proposition~\ref{prop:lower-end}]
\emph{Step 1: the distances.} Let $\Pi(\vy)=\prod_i\tanh(\evy_i/\sigma^2)$, and let $\rmY$ be the sequence of $d$ independent fair bits after Gaussian noise. Since $\mu(\vx)=2^{-d}(1+\prod_i\evx_i)$ and $\nu(\vx)=2^{-d}(1-\prod_i\evx_i)$, the densities of $p_\sigma$ and $q_\sigma$ with respect to the law of $\rmY$ are $1+\Pi$ and $1-\Pi$, by \eqref{eq:one-noisy-bit}. So $\TV(p_\sigma,q_\sigma)=\E|\Pi(\rmY)|=(\E|\tanh(\rY_1/\sigma^2)|)^d$. Given $\rY_1=y$ the two values of the bit have the probabilities $\frac12(1\pm\tanh(y/\sigma^2))$. Hence $\frac12(1-\E|\tanh(\rY_1/\sigma^2)|)$ is the error probability of the best guess, which is rounding, and it equals $e_\sigma$.
Changing the sign of $\evy_1$ changes the sign of $\Pi$, so $\KL(p_\sigma\|q_\sigma)=\E[(1+\Pi)\log\frac{1+\Pi}{1-\Pi}]=2\,\E[\Pi\arctanh\Pi]$. Here $\arctanh|\Pi|\le|\rY_1|/\sigma^2$, because $|\Pi|\le|\tanh(\rY_1/\sigma^2)|$, and $|\Pi|\le\prod_{i\ge2}|\tanh(\rY_i/\sigma^2)|$, which is independent of $\rY_1$. With $\E|\rY_1|\le1+\sigma$ this is the bound. For $\sigma^2=(1+\eta)/(2\log d)$, $e_\sigma\ge\frac{\sigma}{(1+\sigma^2)\sqrt{2\pi}}e^{-1/(2\sigma^2)}$ is at least of order $d^{-1/(1+\eta)}(\log d)^{-1/2}$, so $e_\sigma d$ grows like a power of $d$.
For uniform noise the masses are $2^{-d}(1\pm\theta\prod_i\evy_i)$ with $\theta=\keep_t^d$.

\emph{Step 2: the constant.} Let $\gamma_d$ be the constant $\Cgrad$ of both laws, with $\gamma_1=0$. Let $\rmX$ have one of them, let $\rmX^{ij}$ be $\rmX$ with the bits $i\ne j$ flipped, and $S=\E\sum_{i\ne j}(f(\rmX)-f(\rmX^{ij}))^2$. A point $\vz$ outside the support has all its $d$ neighbours in the support, and $\min_t\sum_i(f(\vz^i)-t)^2=\frac1{2d}\sum_{i\ne j}(f(\vz^i)-f(\vz^j))^2$. With $\vx=\vz^i$ and $\vz^j=\vx^{ij}$, summing over $\vz$ gives $\En(f)\ge S/(2d)$.
Condition on the bit $i$ and average over $i$. The conditional entropies cost at most $(1-\frac1d)\gamma_{d-1}\En(f)$. By Lemma~\ref{lem:two-point} the remaining term is at most half the squared difference of the two conditional $L^2$ norms of $f$. For each $j\ne i$ the map $\rmX\mapsto\rmX^{ij}$ exchanges the two conditional laws, so this is at most $\frac12\E(f(\rmX)-f(\rmX^{ij}))^2$. The average over $j\ne i$ and $i$ is $S/(2d(d-1))\le\En(f)/(d-1)$. Hence $d\gamma_d\le(d-1)\gamma_{d-1}+\frac d{d-1}$, and $\gamma_d\le\frac1d\big(d-1+\sum_{k<d}\frac1k\big)\le\frac54$ (maximized at $d=5$ with value $73/60$).
\end{proof}

%%%%%%%%%%%%%%%%%%%%%%%%%%%%%%%%%%%%%%%%%%%%%%
%% Learning, uniform noise and weaker assumptions
%%%%%%%%%%%%%%%%%%%%%%%%%%%%%%%%%%%%%%%%%%%%%%
\section{Uniform noise and weaker assumptions}\label{app:two-constants}

\subsection{Proof of Theorem~\ref{thm:cut-flip} (uniform noise)}\label{app:cut-flip}
We prove all parts with $\Cmod(\nu)$ in place of $\Cgrad(\nu)$, which is stronger by Lemma~\ref{lem:entropy-energy}. Let $B_\nu(t)=\keepst_t\,\Cmod(\nu)+\frac12$.
\begin{proof}[Proof of Theorem~\ref{thm:cut-flip}]
\ref{it:cf-one} \emph{One level.} Let $t>0$ and $h=\mu_t/\nu_t$. By Lemma~\ref{lem:entropy-energy} for $\lambda=\nu$ and by \eqref{eq:unif-derivative},
\begin{equation}\label{eq:one-level-unif}
\KL(\mu_t\|\nu_t)=\Ent_{\nu_t}(h)\le B_\nu(t)\,\EnM_{\nu_t}(h)=\big(\keepst_t\,\Cmod(\nu)+\tfrac12\big)\,\errf(t) .
\end{equation}
With $\keepst_t\le1$ this is the claim.

\ref{it:cf-cut} \emph{Cutting.} Take \eqref{eq:one-level-unif} at $t=\thi$, and integrate the derivative in \eqref{eq:rates} from $\tlo$ to $\thi$. This gives \eqref{eq:cut-flip} for $\tlo>0$.
For $\tlo=0$ apply \eqref{eq:cut-flip} with $t\in(0,\thi)$ in place of $\tlo$, and let $t\downarrow0$. We have $\KL(\mu_t\|\nu_t)\le\KL(\mu\|\nu)$ by data processing, and KL divergence is lower semicontinuous, so the left side tends to $\KL(\mu\|\nu)\in[0,\infty]$. The right side converges by monotone convergence.

\ref{it:cf-clean} \emph{Clean laws.} A letter of $\rmX_t$ differs from that of $\rmX$ with probability $(1-\keep_t)(1-\frac1{|\sA|})\le2t$, so $\TV(\mu,\mu_t)\le2dt$ and $\TV(\nu,\nu_t)\le2dt$. With $t=\delta/(4d)$, Pinsker's inequality and part~\ref{it:cf-one},
\[
\TV(\mu,\nu)\le\TV(\mu_t,\nu_t)+4dt\le\sqrt{\tfrac12\big(\Cmod(\nu)+\tfrac12\big)\,\errf(t)}+\delta .\qedhere
\]
\end{proof}

%%%%%%%%%%%%%%%%%%%%%%%%%%%%%%%%%%%%%%%%%%%%%%
%% Learning, weaker assumptions
%%%%%%%%%%%%%%%%%%%%%%%%%%%%%%%%%%%%%%%%%%%%%%
\subsection{Proof of Theorem~\ref{thm:poincare}\ref{it:poincare-tv} and single-level TV bounds}\label{app:tv-poincare}
Table~\ref{tab:assumptions} summarizes the learning guarantees under the three ordered constants $\CgradP(\nu)\le\Cmod(\nu)\le\Cgrad(\nu)$ (Lemma~\ref{lem:entropy-energy}). For product laws $\Cmod\le\frac12$ independently of $|\sA|$, whereas for the uniform law $U$ on one letter ($|\sA|\ge3$), \eqref{eq:one-letter-energy} gives $\En_U(g)=4\Var_U(g)$ and \eqref{eq:dsc} (sharp by \citet[Theorem~A.1]{DSC}) gives $\Cgrad(U)=\frac{|\sA|\log(|\sA|-1)}{4(|\sA|-2)}\sim\frac14\log|\sA|$.

\begin{table}[!ht]
\centering\small
\begin{tabular}{@{}llll@{}}
\toprule
Bounded constant & Gaussian band & One Gaussian level & One level of uniform noise\\
\midrule
$\CgradP(\nu)$ & $\TV$ \eqref{eq:tv-band}, not $\KL$ & $\TV$ \eqref{eq:tv-one}, not $\KL$ & $\TV$ \eqref{eq:tv-one-unif}, not $\KL$\\
$\Cmod(\nu)$ & --- & --- & $\KL$ \eqref{eq:one-level-unif}\\
$\Cgrad(\nu)$ & $\KL$ if $\glo\le\Rmax$ \eqref{eq:band} & $\KL$ \eqref{eq:cut} & $\KL$ \eqref{eq:cut-flip}\\
\bottomrule
\end{tabular}
\caption{Dimension-free bounds by the score errors if a constant of the model law is bounded. A dash indicates an open case. The constants increase from row to row. The price of one Gaussian level grows exponentially in $\Rmax^2/\sigma^2$.}
\label{tab:assumptions}
\end{table}

\begin{proposition}[Total variation at one level]\label{prop:tv-one}
Let $\nu$ be a model law with $\CgradP(\nu)<\infty$, and let $\Thf$ be as in \eqref{eq:Thf}. For every $d$, every data law $\mu$, every level $\sigma>0$ and every time $t>0$,
\begin{align}
\TV(p_\sigma,q_\sigma)^2&\le\tfrac14\,\sigma^2\,\Big[1+2\,\Thf\big(\Rmax^2/\sigma^2\big)\,\CgradP(\nu)\Big]\,\err(\sigma),\label{eq:tv-one}\\
\TV(\mu_t,\nu_t)^2&\le\max\{\CgradP(\nu),\tfrac12\}\,\errf(t).\label{eq:tv-one-unif}
\end{align}
\end{proposition}

\begin{proof}[Proof of Proposition~\ref{prop:tv-one}]
Combine Lemma~\ref{lem:one-level} with Proposition~\ref{prop:poincare-noisy} (using $\frac{2(|\sA|-1)}{|\sA|}\le2$) for Gaussian noise, and with Proposition~\ref{prop:survival}\ref{it:surv-poincare} for uniform noise.
\end{proof}

\begin{proof}[Proof of Theorem~\ref{thm:poincare}\ref{it:poincare-tv}]
\emph{Step 1: two laws of pairs.} Let $\glo\le\ghi$, and let $(\rmY,\rmY')$ be a pair in which $\rmY$ has the law $p_{\glo}$ or $q_{\glo}$ and $\rmY'=\rmY+(\ghi^2-\glo^2)^{1/2}\rmG'$ with an independent standard Gaussian vector $\rmG'$. Let $\Ppath$ and $\Qpath$ be the two laws of the pair. Then $\rmY'$ has the law $p_{\ghi}$ or $q_{\ghi}$.
The kernel from $\rmY$ to $\rmY'$ is the same under both, so $\KL(\Ppath\|\Qpath)=\KL(p_{\glo}\|q_{\glo})$, which is finite. Let $\Pi(\vy',\cdot)$ be the law of $\rmY$ given $\rmY'=\vy'$ under $\Qpath$, and let $p_{\ghi}\otimes\Pi$ be the law of a pair with $\rmY'\sim p_{\ghi}$ and $\rmY$ drawn from $\Pi(\rmY',\cdot)$.
The chain rule for the KL divergence, with $\rmY'$ first, and \eqref{eq:debruijn} give
\[
\KL\big(\Ppath\,\big\|\,p_{\ghi}\otimes\Pi\big)=\KL(\Ppath\|\Qpath)-\KL(p_{\ghi}\|q_{\ghi})=\frac12\int_{\glo^2}^{\ghi^2}\err(\sigma)\,\de\sigma^2 .
\]

\emph{Step 2: the triangle inequality.} Let $p_{\ghi}\Pi$ and $q_{\ghi}\Pi$ be the laws of $\rmY$ when $\rmY'$ is drawn from $p_{\ghi}$ or $q_{\ghi}$ and $\rmY$ from $\Pi(\rmY',\cdot)$. Then $q_{\glo}=q_{\ghi}\Pi$, and by data processing, Pinsker's inequality (with Step~1), and Lemma~\ref{lem:one-level}, for all $0<\glo\le\ghi$,
\begin{align}
\TV(p_{\glo},q_{\glo})&\le\TV(p_{\glo},p_{\ghi}\Pi)+\TV(p_{\ghi},q_{\ghi})\notag\\
&\le\frac12\Big(\int_{\glo^2}^{\ghi^2}\err(\sigma)\,\de\sigma^2\Big)^{1/2}+\frac12\Big(\CP(q_{\ghi})\,\err(\ghi)\Big)^{1/2}.\label{eq:tv-cut}
\end{align}

\emph{Step 3: averaging over $[\Rmax^2,2\Rmax^2]$.} Let $\glo\le\Rmax$. Because $\sigma\mapsto\err(\sigma)$ is continuous on $(0,\infty)$, we may choose $\ghi^2\in[\Rmax^2,2\Rmax^2]$ with $\err(\ghi)\le\frac1{\Rmax^2}\int_{\Rmax^2}^{2\Rmax^2}\err(\sigma)\,\de\sigma^2$. Proposition~\ref{prop:poincare-noisy} gives $\CP(q_{\ghi})\le\Rmax^2(2+2.64\,\CgradP(\nu))$, so
\[
\CP(q_{\ghi})\,\err(\ghi)\le\big(2+2.64\,\CgradP(\nu)\big)\int_{\Rmax^2}^{2\Rmax^2}\err(\sigma)\,\de\sigma^2 .
\]
Inserting this level into \eqref{eq:tv-cut} and extending the second integral to $[\glo^2,2\Rmax^2]$ yields \eqref{eq:tv-band}.
\end{proof}

\subsection{Proof of Theorem~\ref{thm:poincare}\ref{it:poincare-kl} (no bound in KL divergence)}\label{app:poincare-fails}
\begin{proof}[Proof of Theorem~\ref{thm:poincare}\ref{it:poincare-kl}]
\emph{The laws.} Let $N\ge1$ be an integer, $K=N+1$ and $d\ge4K^2$. For $b\in[0,K]$ let $\lambda_b$ be the product law of $d$ bits with the mean $b/\sqrt d\le\frac12$ each, and put
\begin{equation}\label{eq:pf-laws}
\begin{gathered}
\pi(b)=\frac{e^{-b}}{1-e^{-K}}\ \text{ on }[0,K],\qquad\nu=\int_0^K\lambda_b\,\pi(b)\,\de b,\\
\mu=(1-\epsilon)\,\nu+\epsilon\,\lambda_N,\qquad\epsilon=N^{-1/2} .
\end{gathered}
\end{equation}
By definition, $\TV(\mu,\nu)\le\epsilon$. Step 1 bounds $\CgradP(\nu)$. Fix $\ghi>0$ or $\thi>0$, and put $V=1+\ghi^2$ or $V=\keep_{\thi}^{-2}$, respectively, and $c_1=\sqrt V+2V+0.3$. Steps 2 to 6 show that
\begin{equation}\label{eq:pf-bounds}
\begin{gathered}
\int_0^{\ghi^2}\err(\sigma)\,\de\sigma^2\le2\epsilon\,(c_1+1.8),\qquad\int_0^{\thi}\errf(t)\,\de t\le\epsilon\,(c_1+1.8),\\
\KL(p_{\ghi}\|q_{\ghi})\ge\epsilon\,\Big(N-c_1-\log\frac e\epsilon\Big),\qquad\KL(\mu_{\thi}\|\nu_{\thi})\ge\epsilon\,\Big(N-c_1-\log\frac e\epsilon\Big),
\end{gathered}
\end{equation}
where $c_1$ belongs to $\ghi$ or to $\thi$. Step 7 chooses the sequence.

\emph{Step 1: $\CgradP(\nu)\le\frac54$.} Let $f$ be a function on the cube and $g(b)=\E_{\lambda_b}f$. Then
\[
\Var_\nu(f)=\int_0^K\Var_{\lambda_b}(f)\,\pi(b)\,\de b+\Var_\pi(g).
\]
By Lemma~\ref{lem:one-letter}\ref{it:one-product} and Lemma~\ref{lem:linearize}, $\CgradP(\lambda_b)\le\frac12\Cgrad(\lambda_b)\le\frac14$, so $\Var_{\lambda_b}(f)\le\frac14\En_{\lambda_b}(f)$ and the first term is at most $\frac14\En_\nu(f)$ because the energy is linear in the law.

For the second term let $g_0=g-g(0)$. Integration by parts gives
\begin{align*}
\int_0^Kg_0^2\,e^{-b}\,\de b&=-g_0(K)^2e^{-K}+2\int_0^Kg_0\,g'\,e^{-b}\,\de b\\
&\le2\Big(\int_0^Kg_0^2\,e^{-b}\,\de b\Big)^{1/2}\Big(\int_0^Kg'^2\,e^{-b}\,\de b\Big)^{1/2},
\end{align*}
so $\Var_\pi(g)\le\E_\pi g_0^2\le4\,\E_\pi g'^2$. By Lemma~\ref{lem:common} (with $+1$ probability $\frac12(1+b/\sqrt d)$), $g'(b)^2\le\frac1{4d}\cdot d\,\En_{\lambda_b}(f)$.
Hence $\Var_\pi(g)\le\En_\nu(f)$, and $\Var_\nu(f)\le\frac54\En_\nu(f)$.

\emph{Step 2: $\KL(\lambda_N\|\nu)\le N+1.8$.} Let $w=\int_N^{N+1}\pi(b)\,\de b\ge e^{-N}(1-e^{-1})$, and let $\bar\nu$ be the mixture of the laws $\lambda_b$, $b\in[N,N+1]$, with the density $\pi/w$. Then $\nu\ge w\,\bar\nu$. For two bits with the means $\vartheta,\vartheta'$ the KL divergence is at most the $\chisq$ divergence
\[
\frac{(\vartheta-\vartheta')^2}{1-\vartheta'^2}\le\frac4{3d}\qquad\text{if}\quad|\vartheta-\vartheta'|\le\frac1{\sqrt d},\quad0\le\vartheta'\le\frac12 .
\]
With the convexity of the KL divergence in its second argument,
\begin{align*}
\KL(\lambda_N\|\nu)&\le\log\frac1w+\KL(\lambda_N\|\bar\nu)\le\log\frac1w+\sup_{N\le b\le N+1}\KL(\lambda_N\|\lambda_b)\\
&\le N+\log\frac1{1-e^{-1}}+\frac43\le N+1.8 .
\end{align*}

\emph{Step 3: the noisy laws remain far apart.} Let $p$ and $q$ be the laws of the noisy sequence $\rmY$ when $\rmX\sim\lambda_N$ and when $\rmX\sim\nu$, for Gaussian noise of level $\ghi$ or for uniform noise at the time $\thi$. We show that
\begin{equation}\label{eq:pf-far}
\KL(p\|q)\ge N-c_1.
\end{equation}

\emph{A statistic.} Let $\rU=d^{-1/2}\sum_i\rY_i$ for Gaussian noise, where $\rY_i=\rX_i+\ghi\rG_i$. For uniform noise let $\rU=(\keep\sqrt d)^{-1}\sum_i\rY_i$ with $\keep=\keep_{\thi}$. If $\rmX\sim\lambda_b$, then in both cases
\[
\E \rU=b,\qquad\Var(\rU)\le V,\qquad\E e^{2\rU}\le e^{2b+2V} .
\]
Indeed, for Gaussian noise $\rY_i$ has the mean $b/\sqrt d$ and a variance of at most $1+\ghi^2$, and for uniform noise $\rY_i\in[-1,1]$ has the mean $\keep\,b/\sqrt d$. Hoeffding's lemma, for $\rX_i$ and for $\rY_i$ in $[-1,1]$, gives
\[
\E e^{2\rY_i/\sqrt d}\le e^{2b/d+2/d}\,e^{2\ghi^2/d}\qquad\text{and}\qquad\E e^{2\rY_i/(\keep\sqrt d)}\le e^{2b/d+2/(\keep^2d)} .
\]

\emph{A test function.} Let $\phi=2\min\{\rU,N\}-N$, which is bounded above. Apply Lemma~\ref{lem:entropy-facts}\ref{it:var} to the bounded function $\max\{\phi,-M\}$ and let $M\to\infty$. This gives $\KL(p\|q)\ge\E_p\phi-\log\E_qe^\phi$. Under $p$ we have $\E \rU=N$, so $\E(N-\rU)_+=\frac12\E|\rU-N|$ and
\[
\E_p\phi=N-2\,\E_p(N-\rU)_+=N-\E_p|\rU-N|\ge N-\sqrt V .
\]
Under $q$, condition on $b$. For $b\le N$ we use $e^\phi\le e^{2\rU-N}$, and for $b>N$ we use $e^\phi\le e^N$:
\begin{align*}
\E_qe^\phi&\le\int_0^N\pi(b)\,e^{2b+2V-N}\,\de b+e^N\int_N^K\pi(b)\,\de b\\
&\le\frac{e^{2V}}{1-e^{-K}}+\frac1{1-e^{-K}}=\frac{e^{2V}(1+e^{-2V})}{1-e^{-K}} .
\end{align*}
Since $K\ge2$ and $V\ge1$, $\log\E_qe^\phi\le2V+\log\frac{1+e^{-2}}{1-e^{-2}}\le2V+0.3$. This proves \eqref{eq:pf-far}.

\emph{Step 4: the errors over the band, for the data law $\lambda_N$.} In this step the errors are those of the pair $(\lambda_N,\nu)$. The noise cannot increase the KL divergence, so for every $0<\glo<\ghi$, by \eqref{eq:debruijn} and Steps 2 and 3,
\[
\int_{\glo^2}^{\ghi^2}\err(\sigma)\,\de\sigma^2\le2\,\KL(\lambda_N\|\nu)-2\,\KL(p\|q)\le2\,(N+1.8)-2\,(N-c_1)=2c_1+3.6 ,
\]
and in the same way, for every $0<\tlo<\thi$, by \eqref{eq:rates},
\[
\int_{\tlo}^{\thi}\errf(t)\,\de t\le\KL(\lambda_N\|\nu)-\KL(p\|q)\le c_1+1.8 .
\]
Let $\glo\to0$ and $\tlo\to0$.

\emph{Step 5: the data law $\mu$, upper bounds.} For a fixed model law the errors are convex in the data law, and they vanish if the two laws agree. Indeed,
\[
\err(\sigma)=\int\frac{|\nabla p_\sigma-p_\sigma\nabla\log q_\sigma|^2}{p_\sigma}\,\de\vy,\qquad\errf(t)=\EnM_{\nu_t}\Big(\frac{\mu_t}{\nu_t}\Big).
\]
The functions $(u,v)\mapsto|u|^2/v$, $v>0$, and $\psid$ are jointly convex, and $p_\sigma$, $\nabla p_\sigma$ and $\mu_t$ are linear in $\mu$. So the errors of the pair $(\mu,\nu)$ are at most $\epsilon$ times those of the pair $(\lambda_N,\nu)$, and Step 4 gives the two upper bounds.

\emph{Step 6: the data law $\mu$, lower bounds.} The noisy law of $\mu$ is $P=(1-\epsilon)\,q+\epsilon\,p$, and
\[
\epsilon\,\KL(p\|q)=\KL(P\|q)+(1-\epsilon)\,\KL(q\|P)+\epsilon\,\KL(p\|P).
\]
The last two terms add up to a mutual information, which is at most the entropy of a choice with the probabilities $\epsilon$ and $1-\epsilon$. With \eqref{eq:pf-far},
\[
\KL(P\|q)\ge\epsilon\,\KL(p\|q)-\epsilon\log\frac1\epsilon-(1-\epsilon)\log\frac1{1-\epsilon}\ge\epsilon\,(N-c_1)-\epsilon\log\frac e\epsilon .
\]
This is the lower bound in \eqref{eq:pf-bounds}, for both noises.

\emph{Step 7: the sequence.} Take $N=4^j$ for $j=1,2,\dots$ and $d=4K^2$. Then $\epsilon=2^{-j}\to0$, which gives (i), and (ii) follows from the first line of \eqref{eq:pf-bounds}, since $c_1$ is fixed for fixed $\ghi$ or $\thi$. In the second line
\[
\epsilon\,\Big(N-c_1-\log\frac e\epsilon\Big)=\sqrt N-\frac{c_1+1+\frac12\log N}{\sqrt N}\longrightarrow\infty ,
\]
which gives (iii). For (iv) fix an integer $\ghi\ge1$. The integrals of $\err$ over $\sigma^2\in[0,\ghi^2]$ are at most $2(c_1+1.8)\,2^{-j}$, which is summable in $j$. By Tonelli's theorem the sum over $j$ of the errors is integrable over this band, so it is finite for almost every level in it, and there $\err(\sigma)\to0$. Take the union over the integers $\ghi$. The same argument applies to $\errf(t)$.
\end{proof}

\appendixpart{Part III}{Proofs for sampling and shared lower bounds}
%%%%%%%%%%%%%%%%%%%%%%%%%%%%%%%%%%%%%%%%%%%%%%
%% Sampling, Gaussian noise
%%%%%%%%%%%%%%%%%%%%%%%%%%%%%%%%%%%%%%%%%%%%%%
\section{Samplers for Gaussian noise}\label{app:gauss-sampler}

\subsection{Path-space entropy balance}\label{app:gs-setting}
Let $n=dm$ and $\rmV=\vv_\rmX$ with $\rmX\sim\mu$, and let $\rmY_\sigma=\rmV+\bar{\rmW}_{\sigma^2}$ with an independent Brownian motion $\bar{\rmW}$ in $\R^n$, so that $\rmY_\sigma$ has the law $p_\sigma$. Use the assumptions of Section~\ref{sec:gauss-sampler}. Both drifts are measurable with at most linear growth uniformly on $[\glo,\ghi]$. By Girsanov's theorem under Bene\v{s}' linear-growth condition, the sampler admits a weak solution unique in law from every start---hence Markov---and Gr\"onwall's lemma on stopped second moments (with Fatou's lemma) yields uniformly bounded second moments, so $\errsg$ is bounded. Write $H(\sigma)=\KL(\ph_\sigma\|p_\sigma)$ and $\vd_\sigma=\bh_\sigma-\nabla\log p_\sigma$, and differentiate $H$ with respect to $\sigma^2$.

\begin{lemma}[Entropy balance]\label{lem:gs-balance}
Under the standing assumptions, $H$ is finite and absolutely continuous as a function of $\sigma^2\in[\glo^2,\ghi^2]$, and $\ph_\sigma$ has a density for every $\sigma$. For almost every $\sigma$ the ratio $h_\sigma=\ph_\sigma/p_\sigma$ has a weak gradient with
$I_{\mathrm{F}}(\sigma)=\E_{\ph_\sigma}|\nabla\log h_\sigma|^2<\infty$, and
\begin{equation}\label{eq:gs-balance}
H'(\sigma)=\tfrac12\,\E_{\ph_\sigma}|\nabla\log h_\sigma-\vd_\sigma|^2-\tfrac12\,\errsg(\sigma) .
\end{equation}
\end{lemma}
\begin{proof}[Proof of Lemma~\ref{lem:gs-balance}]
The paths are indexed by the variance $\sigma^2\in[\glo^2,\ghi^2]$, which is their time. Writing $(\rmY_\sigma)_{\glo\le\sigma\le\ghi}$ for the canonical coordinate process on the space of continuous paths, let $\Ppath$ be the law of the forward path and let $\Qpath$ be the law of the path of the sampler. Let $\Gamma$ be the Brownian motion, in the direction of increasing $\sigma^2$, whose initial measure is the Lebesgue measure. This is a measure of infinite mass, reversible in time.

\emph{Step 1: the reference path law.} Writing $\KL(\cdot\|\Gamma):=\E[\log(\de\cdot/\de\Gamma)]\in(-\infty,\infty)$ for finite-entropy laws relative to the $\sigma$-finite measure $\Gamma$ as in \citet{CCGL}, we have $\de\Ppath/\de\Gamma=p_{\glo}(\rmY_{\glo})$. With $|\vy-\rmV|^2\le2|\vy|^2+2|\rmV|^2$ there is a constant $c'$ such that
\begin{equation}\label{eq:gs-quadratic}
-c'(1+|\vy|^2)\le\log p_{\glo}(\vy)\le-\tfrac n2\log(2\pi\glo^2).
\end{equation}
So $\KL(\Ppath\|\Gamma)=\E_{p_{\glo}}\log p_{\glo}$ is finite, and $\Ppath$ is Markov. By \citet[Theorem~1.12]{CCGL}, with zero potential and the identity as diffusion matrix, $\Ppath$ is in the direction of decreasing $\sigma^2$ a diffusion with drift $\nabla\log p_\sigma$. By \eqref{eq:tweedie}, $\nabla^2\log p_\sigma=\sigma^{-4}\Cov(\rmV\mid\rmY_\sigma)-\sigma^{-2}\id$. This is bounded for $\glo\le\sigma\le\ghi$, because $\rmV$ is bounded. So the drift is Lipschitz in $\vy$, uniformly in $\sigma$, and the equation of the exact reverse process has a unique strong solution from every start.

\emph{Step 2: the entropy of $\Qpath$, in the direction of decreasing $\sigma$.} We show that
\begin{equation}\label{eq:gs-back}
\KL(\Qpath\|\Ppath)=H(\ghi)+\frac12\int_{\glo^2}^{\ghi^2}\errsg(\sigma)\,\de\sigma^2<\infty .
\end{equation}
Let $\Ppath'$ be the law of the exact reverse process started from $\ph_{\ghi}$. Then $\Ppath$ and $\Ppath'$ have the same conditional laws given the start, so $\KL(\Qpath\|\Ppath)=H(\ghi)+\KL(\Qpath\|\Ppath')$ by the chain rule.
Use the time $u=\ghi^2-\sigma^2$ of the sampler. Under $\Qpath$ the path $(\rmZ_u)$ has the drift $\bh_\sigma$ and a Brownian motion $\rmW$; let $(\gG_u)$ be the filtration generated by $\rmZ$. Let $u_k$ be the first time at which $|\rmZ_u|\ge k$, or the final time if there is none. Both drifts grow at most linearly, so $|\rmZ_u|<k$ for $0\le u<u_k$, whence $\vd_\sigma(\rmZ_u)$ is bounded on $[0,u_k]$ whenever $u_k>0$, and
\[
\de R_k=\exp\Big(-\int_0^{u_k}\vd_\sigma(\rmZ_u)\cdot\de\rmW_u-\frac12\int_0^{u_k}|\vd_\sigma(\rmZ_u)|^2\,\de u\Big)\,\de\Qpath
\]
is a probability measure with $R_k|_{\gG_0}=\ph_{\ghi}$. Since $\rmW$ is adapted to $(\gG_u)$, $\de R_k/\de\Qpath$ is $\gG_{u_k}$-measurable. By Girsanov's theorem $\rmW'_u=\rmW_u+\int_0^{u\wedge u_k}\vd_\sigma(\rmZ_r)\,\de r$ is a Brownian motion under $R_k$, and up to the time $u_k$ the path $\rmZ$ solves the exact equation driven by $\rmW'$. Its drift is Lipschitz, so $\rmZ$ agrees up to $u_k$ with the strong solution driven by $\rmW'$. Hence $R_k=\Ppath'$ on the $\sigma$-field $\gG_{u_k}$ of the path up to $u_k$, and there
\[
\log\frac{\de\Qpath}{\de\Ppath'}=\int_0^{u_k}\vd_\sigma(\rmZ_u)\cdot\de\rmW_u+\frac12\int_0^{u_k}|\vd_\sigma(\rmZ_u)|^2\,\de u .
\]
The stochastic integral has a bounded integrand, so its mean under $\Qpath$ is zero, and the KL divergence of $\Qpath$ and $\Ppath'$ on $\gG_{u_k}$ is $\frac12\E_{\Qpath}\int_0^{u_k}|\vd_\sigma(\rmZ_u)|^2\,\de u$. Now let $k\to\infty$. A continuous path on a compact interval is bounded, so $u_k$ is the final time for all large $k$, and the $\gG_{u_k}$ increase to the $\sigma$-field of the whole path. The KL divergences on increasing $\sigma$-fields converge to the one on their limit. The right side converges by monotone convergence to $\frac12\int\errsg(\sigma)\,\de\sigma^2$, which is finite because $\errsg$ is bounded. This is \eqref{eq:gs-back}.

\emph{Step 3: the entropy of $\Qpath$, in the direction of increasing $\sigma$.} In this direction $\Ppath$ is a Brownian motion that starts from $p_{\glo}$, and this reference law satisfies the uniqueness condition of \citet{Leo}. By \eqref{eq:gs-back} and his Theorem~2.1, under $\Qpath$ the path is a Brownian motion with a drift $g$ of finite energy, and by his Theorem~2.3
\begin{equation}\label{eq:gs-forward}
\KL(\Qpath\|\Ppath)=H(\glo)+\frac12\,\E_{\Qpath}\int_{\glo^2}^{\ghi^2}|g_\sigma|^2\,\de\sigma^2 .
\end{equation}

\emph{Step 4: the two drifts of $\Qpath$ add up to the score of its marginal.} First, $\Qpath$ has a finite entropy with respect to $\Gamma$: since $\log\frac{\de\Qpath}{\de\Gamma}=\log\frac{\de\Qpath}{\de\Ppath}+\log p_{\glo}(\rmY_{\glo})$,
\[
\KL(\Qpath\|\Gamma)=\KL(\Qpath\|\Ppath)+\E_{\ph_{\glo}}\log p_{\glo},
\]
and the last term is finite by \eqref{eq:gs-quadratic}, because $\ph_{\glo}$ and $\ph_{\ghi}$ have finite second moments. Second, $\Qpath$ is Markov, because the equation of the sampler has a solution that is unique in law from every start. So the drift is a measurable vector field, $g_\sigma=g(\sigma,\rmY_\sigma)$ \citep[Proposition~4.6]{CCGL}. By \citet[Theorem~1.12]{CCGL}, now for $\Qpath$, $\ph_\sigma$ has a density for every $\sigma$ and a weak gradient for almost every $\sigma$, with
\[
\int_{\glo^2}^{\ghi^2}\E_{\ph_\sigma}|\nabla\log\ph_\sigma|^2\,\de\sigma^2<\infty,
\]
and the drifts of $\Qpath$ in the two directions add up to $\nabla\log\ph_\sigma$. The drift in the direction of decreasing $\sigma$ is $\bh_\sigma$, because the decomposition of a semimartingale into a drift and a martingale is unique. Hence
\begin{equation}\label{eq:gs-drift}
g(\sigma,\cdot)=\nabla\log\ph_\sigma-\bh_\sigma=\nabla\log h_\sigma-\vd_\sigma .
\end{equation}

\emph{Step 5: every interval of levels.} Let $\glo\le\sigma'\le\sigma''\le\ghi$, and restrict both path laws to the levels in $[\sigma',\sigma'']$. The restriction of $\Qpath$ is the sampler started from $\ph_{\sigma''}$, and $H(\sigma'')\le\KL(\Qpath\|\Ppath)<\infty$ by data processing. So Steps 2 and 3 apply to the restrictions. The drift of the restriction in the direction of increasing $\sigma$ is again $g(\sigma,\rmY_\sigma)$: this process is determined by the path after the level $\sigma'$, and the decomposition of a semimartingale is unique. Equate the two formulas for the entropy of the restriction and insert \eqref{eq:gs-drift}:
\[
H(\sigma')=H(\sigma'')+\frac12\int_{\sigma'^2}^{\sigma''^2}\errsg(\sigma)\,\de\sigma^2-\frac12\int_{\sigma'^2}^{\sigma''^2}\E_{\ph_\sigma}|\nabla\log h_\sigma-\vd_\sigma|^2\,\de\sigma^2 .
\]
Both integrands are integrable on $[\glo^2,\ghi^2]$. So $H$ is finite and absolutely continuous as a function of $\sigma^2$, and \eqref{eq:gs-balance} holds almost everywhere. Finally $I_{\mathrm{F}}(\sigma)\le2\,\E_{\ph_\sigma}|g(\sigma,\cdot)|^2+2\,\errsg(\sigma)$ is integrable, so $I_{\mathrm{F}}(\sigma)<\infty$ for almost every $\sigma$.
\end{proof}

\subsection{Proof of Theorem~\ref{thm:gauss-sampler} (KL divergence, Gaussian noise)}\label{app:gs-proof}
\begin{proof}[Proof of Theorem~\ref{thm:gauss-sampler}]
A prime denotes the derivative in the variance $\sigma^2$. Of $\smu$ we use only that $\CLS(p_\sigma)\le2(\sigma^2+\smu)$ for all $\sigma\ge\Rmax$ (Corollary~\ref{lem:gs-lsi}) and that $\smu\ge\Rmax^2$.

\emph{Step 1: two lower bounds.} For vectors $\vx,\vy$ we have $|\vx-\vy|^2\ge0$ and $|\vx-\vy|^2\ge\frac12|\vx|^2-|\vy|^2$. So by \eqref{eq:gs-balance}, for almost every $\sigma$,
\begin{equation}\label{eq:gs-two}
H'(\sigma)\ge-\tfrac12\,\errsg(\sigma)\qquad\text{and}\qquad H'(\sigma)\ge\tfrac14\,I_{\mathrm{F}}(\sigma)-\errsg(\sigma) .
\end{equation}

\emph{Step 2: the log-Sobolev inequality.} By Lemma~\ref{lem:one-level} for $P=\ph_\sigma$ and $Q=p_\sigma$, $H(\sigma)\le\frac14\,\CLS(p_\sigma)\,I_{\mathrm{F}}(\sigma)$ for almost every $\sigma$. Inserting this into the second bound of \eqref{eq:gs-two} gives, for almost every $\sigma\ge\Rmax$,
\begin{equation}\label{eq:gs-decay}
H'(\sigma)\ge\frac{H(\sigma)}{\CLS(p_\sigma)}-\errsg(\sigma)\ge\frac{H(\sigma)}{2(\sigma^2+\smu)}-\errsg(\sigma) .
\end{equation}

\emph{Step 3: integration.} Use Lemma~\ref{lem:forget} in the variable $\sigma^2$ on $[\glo^2,\ghi^2]$, with $c=\sct^2$, $e=\frac12\errsg$ and $B=2(\sigma^2+\smu)$. The two assumptions are the first bound of \eqref{eq:gs-two} and \eqref{eq:gs-decay}, because either $\sct=\ghi$ or $\sct^2\ge4\smu\ge\Rmax^2$. With $\exp(-\int_{\sct^2}^{\sigma^2}\frac{\de r}{2(r+\smu)})=\wgt(\sigma)$ for $\sigma\ge\sct$ this is \eqref{eq:gs-weighted}.

\emph{Step 4: the sum of the errors.} Insert $\errsg(\sigma)\le\epsilon^2/\sigma^2$ in \eqref{eq:gs-weighted}. The first integral is $\epsilon^2\log(\sct/\glo)$. If $\sct<\ghi$, let $W(v)=\sqrt{(\sct^2+\smu)/(v+\smu)}$, so that $\wgt(\sigma)=W(\sigma^2)$ for $\sigma\ge\sct$. As $v\ge\sct^2\ge4\smu$, we have $v+\smu\le\frac54v$ and $\frac{W(v)}v\le\frac54\cdot\frac{W(v)}{v+\smu}=-\frac52\,W'(v)$. So the second integral is at most $\frac52\,\epsilon^2\,(W(\sct^2)-W(\ghi^2))=\frac52\,\epsilon^2\,(1-\wgt(\ghi))$.
\end{proof}

\subsection{Initialization, OU units, and total variation}\label{app:gs-start}
This subsection supplies two ingredients cited in Section~\ref{sec:sampling}: initialization KL bounds showing how large $\ghi$ must be in Theorem~\ref{thm:gauss-sampler} (Section~\ref{sec:own-samples}), and a dimension-free Gaussian total variation bound under the training error via variance-preserving (OU) rescaling (Sections~\ref{sec:training-error} and~\ref{sec:discussion}).

The start $\ph_{\ghi}=\Normal(\vv_\vx,\ghi^2\id)$ for some $\vx\in\sS$ is the noisy version of the law $\delta_\vx$, so $\KL(\ph_{\ghi}\|p_{\ghi})\le d\Rmax^2/(2\ghi^2)$ by Lemma~\ref{lem:gauss-derivative}\ref{it:gd-levels}. The standard Gaussian start of the variance-preserving process is $\ph_{\ghi}=\Normal(0,(1+\ghi^2)\,\id)$ in our units; the same argument, with $\log(1+1/\ghi^2)\ge1/\ghi^2-1/(2\ghi^4)$, gives $\KL(\ph_{\ghi}\|p_{\ghi})\le dm/(4\ghi^4)+\max_\vx|\vv_\vx|^2/(2\ghi^2)$.

In variance-preserving (OU) units $e^{-t}\rmY_\sigma$ with $\sigma^2=e^{2t}-1$, set $\bh_\sigma(\vy)=e^{-t}\bh^{\mathrm{OU}}_t(e^{-t}\vy)$. This time-space rescaling preserves KL divergence and gives
\begin{equation}\label{eq:gs-units}
\errsg^{\mathrm{OU}}(t)=(1+\sigma^2)\,\errsg(\sigma),\qquad\int\errsg^{\mathrm{OU}}(t)\,\de t=\frac12\int\errsg(\sigma)\,\de\sigma^2 .
\end{equation}

In these units---writing $p^{\mathrm{OU}}_t$ for the law of $e^{-t}\rmY_\sigma$ and $\ph^{\mathrm{OU}}_t$ for the sampler driven by $\bh^{\mathrm{OU}}_t$---combining \citet[Theorem~E.1]{GMRR} with Proposition~\ref{prop:poincare-noisy} yields a dimension-free total variation bound under the training error (under the standing assumptions of \citet[Sections~2.1 and~2.3]{GMRR}).

\begin{corollary}[Total variation for Gaussian samplers, under the training error]\label{prop:gs-tv}
Let $\CgradP(\mu)<\infty$, let $0<t_0<t_1$, and suppose the following.
\begin{enumerate}[label=(\roman*)]
\item The learned score $\bh^{\mathrm{OU}}_t(\vy)$ is continuous in $(t,\vy)$, continuously differentiable in $\vy$, and Lipschitz in $\vy$ with the same constant for all $t\in[t_0,t_1]$.
\item The start law $\ph^{\mathrm{OU}}_{t_1}$ has a positive and continuously differentiable density.
\item $\E_{p^{\mathrm{OU}}_t}\big|\bh^{\mathrm{OU}}_t-\nabla\log p^{\mathrm{OU}}_t\big|^2\le\epsilon^2$ for all $t\in(t_0,t_1)$.
\end{enumerate}
Then, with an absolute constant $c$,
\begin{gather*}
\TV\big(\ph^{\mathrm{OU}}_{t_0},p^{\mathrm{OU}}_{t_0}\big)\le c\,\Big[\TV\big(\ph^{\mathrm{OU}}_{t_1},p^{\mathrm{OU}}_{t_1}\big)+\epsilon\sqrt{1+t_{\mathrm P}}+\epsilon^2(t_1-t_0)\Big],\\
t_{\mathrm P}=\tfrac12\log\big(1+\max\{\Rmax^2,\,2.64\,\Rmax^2\,\CgradP(\mu)\}\big).
\end{gather*}
\end{corollary}
\begin{proof}[Proof of Corollary~\ref{prop:gs-tv}]
The law $p^{\mathrm{OU}}_{t_0}$ has a smooth and positive density, and after a further time $s$ of the same noise it becomes $p^{\mathrm{OU}}_{t_0+s}$. The data are bounded, so the exact scores are Lipschitz with the same constant for all $t\ge t_0$. Hence \citet[Theorem~E.1]{GMRR} applies to $p^{\mathrm{OU}}_{t_0}$ and a run of length $t_1-t_0$. It gives the bound with $t_{\mathrm P}$ replaced by the first time $s\ge0$ at which $\CP(p^{\mathrm{OU}}_{t_0+s})\le2$. Once this constant is at most two, it stays so \citep[Lemma~G.6]{GMRR}. Hence it is enough to show $\CP(p^{\mathrm{OU}}_t)\le2$ at $t=t_{\mathrm P}$.

Let $v=e^{2t}-1\ge\Rmax^2$. The change of units divides Poincar\'e constants by $1+v$, so Proposition~\ref{prop:poincare-noisy} gives $\CP(p^{\mathrm{OU}}_t)\le(v+b)/(1+v)$ with $b=2.64\,\Rmax^2\,\CgradP(\mu)$. At $t=t_{\mathrm P}$ we have $v=\max\{\Rmax^2,b\}$, and the bound is below two.
\end{proof}

%%%%%%%%%%%%%%%%%%%%%%%%%%%%%%%%%%%%%%%%%%%%%%
%% Sampling, uniform noise
%%%%%%%%%%%%%%%%%%%%%%%%%%%%%%%%%%%%%%%%%%%%%%
\section{Samplers for uniform noise}\label{app:samplers}
Use $j=(i,a)$ and $D_j$ from Appendix~\ref{app:two-noises}, writing $\rate_i$ for bit flips. Given the input, the conditional probabilities of each letter lie between $(1-\keep_t)/|\sA|$ and $\keep_t+(1-\keep_t)/|\sA|$, so on $[\tlo,\thi]$ the exact rates \eqref{eq:sampler-def} are bounded by $2/|\sA|+2\keep_{\tlo}/(1-\keep_{\tlo})$. By \eqref{eq:sampler-def} and \eqref{eq:energy-exchange}, every function $g$ on $\sS$ satisfies the reverse-rate energy identity
\begin{equation}\label{eq:rate-energy}
\E_{\mu_t}\Big[\sum_j\rate_j(t,\cdot)\,(D_jg)^2\Big]=\frac2{|\sA|}\sum_{\vy,j}\mu_t(\vy^j)\,(D_jg(\vy))^2=\En_{\mu_t}(g).
\end{equation}

\subsection{Proof of Theorem~\ref{thm:forget-KL} (KL divergence, uniform noise)}\label{app:forget-KL}
\begin{proof}[Proof of Theorem~\ref{thm:forget-KL}]
Let $u=\thi-t$ be the time of the sampler. For a replacement $j$ at $\vy$ let $j'$ be the replacement that leads from $\vy^j$ back to $\vy$. The exact and the learned process solve
\begin{align*}
\partial_u\mu_t(\vy)&=\sum_j\big[\mu_t(\vy^j)\,\rate_{j'}(t,\vy^j)-\mu_t(\vy)\,\rate_j(t,\vy)\big]=\frac2{|\sA|}\sum_j\big[\mu_t(\vy)-\mu_t(\vy^j)\big],\\
\partial_u\muh_t(\vy)&=\sum_j\big[\muh_t(\vy^j)\,\rateh_{j'}(t,\vy^j)-\muh_t(\vy)\,\rateh_j(t,\vy)\big].
\end{align*}
In the second, mass leaves $\vy$ at a bounded rate. So $\muh_t$ keeps the full support of $\muh_\thi$ and $h=\muh_t/\mu_t>0$. Let $\ell_j=D_j\log h$.

\emph{Step 1: the derivative.} Because $\sum_\vy\partial_u\muh_t(\vy)=0$,
\[
\frac{\de}{\de u}\KL(\muh_t\|\mu_t)=\sum_\vy\partial_u\muh_t\,\log h-\sum_\vy h\,\partial_u\mu_t.
\]
For any function $g$, exchanging $\vy$ and $\vy^j$ in the gain term gives
\[
\sum_\vy\partial_u\muh_t(\vy)\,g(\vy)=\E_{\muh_t}\Big[\sum_j\rateh_jD_jg\Big],\qquad
\sum_\vy\partial_u\mu_t(\vy)\,g(\vy)=\E_{\mu_t}\Big[\sum_j\rate_jD_jg\Big].
\]
Take $g=\log h$ in the first and $g=h$ in the second. As $D_jh=h(e^{\ell_j}-1)$ and $\mu_th=\muh_t$,
\begin{equation}\label{eq:sampler-entropy}
\frac{\de}{\de u}\KL(\muh_t\|\mu_t)=\E_{\muh_t}\Big[\sum_j\big(\rateh_j\ell_j-\rate_j(e^{\ell_j}-1)\big)\Big].
\end{equation}

\emph{Step 2: Young's inequality with a parameter.} For $a\ge0$ and $b>0$ the function $x\mapsto ax-b(e^x-1)$ has its supremum
at $e^x=a/b$, with value $a\log\frac ab-a+b=\psid(a|b)$, also for $a=0$. For $0<\theta\le1$ take $x=\theta\ell_j$ and divide by $\theta$:
\[
\rateh_j\ell_j\le\frac1\theta\,\rate_j\big(e^{\theta\ell_j}-1\big)+\frac1\theta\,\psid(\rateh_j|\rate_j).
\]
Let $H(t)=\KL(\muh_t\|\mu_t)$, and recall $\errs(t)=\E_{\muh_t}[\sum_j\psid(\rateh_j|\rate_j)]$ from \eqref{eq:errs}. Insert this in \eqref{eq:sampler-entropy}. With $\theta=1$ the terms in $\rate_j$ cancel, and in noise time
\begin{equation}\label{eq:theta-one}
H'(t)\ge-\errs(t).
\end{equation}
With $\theta=\frac12$ we use $e^\ell-1-2(e^{\ell/2}-1)=(e^{\ell/2}-1)^2$ and get
\[
H'(t)\ge\E_{\muh_t}\Big[\sum_j\rate_j(e^{\ell_j/2}-1)^2\Big]-2\,\errs(t).
\]

\emph{Step 3: the energy.} Since $e^{\ell_j/2}-1=D_j\sqrt h/\sqrt h$ and $\muh_t=h\mu_t$, \eqref{eq:rate-energy} gives
\[
\E_{\muh_t}\Big[\sum_j\rate_j(e^{\ell_j/2}-1)^2\Big]=\E_{\mu_t}\Big[\sum_j\rate_j(D_j\sqrt h)^2\Big]=\En_{\mu_t}\big(\sqrt h\big).
\]
If $\Cgrad(\mu_t)\le\Cgrad_t$, then this is at least $\Ent_{\mu_t}(h)/\Cgrad_t=H(t)/\Cgrad_t$. So
\begin{equation}\label{eq:theta-half}
H'(t)\ge\frac{H(t)}{\Cgrad_t}-2\,\errs(t).
\end{equation}

\emph{Step 4: the constant after the switch.} Let $\tf=\frac12\log(1+\frac{|\sA|}2\sqrt{\Cgrad(\mu)/\kk})$ as in \eqref{eq:weight}, and $t_*=\tlo+\tf$, so that $\tct=\min\{t_*,\thi\}$. When $\Cgrad(\mu)<\infty$, take $\Cgrad_t=\surv_t^2\,\Cgrad(\mu)+\kk$ from Proposition~\ref{prop:survival}\ref{it:surv-lsi}. If $\Cgrad(\mu)>0$, then for $t\ge t_*$ we have $e^{2t}\ge e^{2\tf}=1+\frac{|\sA|}2\sqrt{\Cgrad(\mu)/\kk}$, so
\[
\surv_t=\frac{|\sA|}{|\sA|-2+2e^{2t}}\le\frac{|\sA|}{|\sA|+|\sA|\sqrt{\Cgrad(\mu)/\kk}}\le\sqrt{\kk/\Cgrad(\mu)} .
\]
So $\Cgrad_t\le2\kk$ for $t\ge t_*$, and this is clear if $\Cgrad(\mu)=0$.

\emph{Step 5: integration.} By \eqref{eq:theta-one} and \eqref{eq:theta-half}, Lemma~\ref{lem:forget} with $e=\errs$ on $[\tlo,\thi]$ and $c=\tct$ gives \eqref{eq:forget-KL}, because $\exp(-\int_{t_*}^t\frac{\de v}{\Cgrad_v})\le e^{-(t-t_*)/(2\kk)}=\wgt(t)$ for $t\ge t_*$ (when $\thi\le t_*$---in particular when $\Cgrad(\mu)=\infty$---the interval $[\tct,\thi]$ is empty and only \eqref{eq:theta-one} is used).

\emph{Step 6: the explicit bound.} For $\errs\le\epsilon^2$ the two integrals are at most
\[
\epsilon^2\Big(\tf+2\int_{t_*}^\infty\wgt(t)\,\de t\Big)=\epsilon^2\,(\tf+4\kk).
\]
Put $x=\sqrt{\Cgrad(\mu)/\kk}$. Since $1+\frac{|\sA|}2x\le(1+\frac{|\sA|}2)(1+x)$, $(1+x)^2\le2(1+x^2)$ and $\kk\ge1$,
\begin{align*}
\tf&\le\tfrac12\log\tfrac{|\sA|+2}2+\tfrac14\log\big(2(1+\Cgrad(\mu)/\kk)\big)\\
&\le\tfrac12\log(|\sA|+2)+\tfrac14\log(1+\Cgrad(\mu)).
\end{align*}
With $|\sA|+2\le2|\sA|$ and $1\le\kk\le\log(2|\sA|)$ (Lemma~\ref{lem:one-letter}\ref{it:one-kappa}), $\tf+4\kk\le\frac14\log(1+\Cgrad(\mu))+\frac92\log(2|\sA|)$.
\end{proof}

\subsection{Proof of Theorem~\ref{thm:forget-TV} (total variation, under the training error)}\label{app:forget-TV}
For $\Cbar=\max\{2\,\CgradP(\mu),1\}$ put $\tfb=\tfrac12\log\Cbar$ and
\[
\wgtb(t)=\begin{cases}1,&t\le \tlo+\tfb,\\2\sqrt{2/(1+e^{2(t-\tlo-\tfb)})},&t>\tlo+\tfb.\end{cases}
\]

\begin{proposition}[Total variation, with a weight for each noise level]\label{prop:forget-TV-weighted}
Let $\CgradP(\mu)<\infty$, and let the learned rates be positive. Then
\begin{equation}\label{eq:TV-weighted}
\begin{aligned}
\TV(\muh_{\tlo},\mu_{\tlo})\le\TV(\muh_\thi,\mu_\thi)&+\tfrac12\Big(\int_{\tlo}^\thi\wgtb(t)\sum_j\E_{\mu_t}\Big[\rate_j\log^2\frac{\rateh_j}{\rate_j}\Big]\de t\Big)^{1/2}\\
&+\int_{\tlo}^\thi\sum_j\E_{\mu_t}\big[\psid(\rate_j|\rateh_j)\big]\,\de t .
\end{aligned}
\end{equation}
\end{proposition}

\begin{lemma}[Decay of the variance]\label{lem:variance-decay}
Let $\CgradP(\mu)<\infty$ and $f:\sS\to[0,1]$. For $t\in[\tlo,\thi]$ let $f_t(\vy)=\E[f(\rmX_{\tlo})\mid\rmX_t=\vy]$ and $V(t)=\Var_{\mu_t}(f_t)$. Then
\[
V'(t)=-\E_{\mu_t}\Big[\sum_j\rate_j(D_jf_t)^2\Big]=-\En_{\mu_t}(f_t)\qquad\text{and}\qquad\int_{\tlo}^\thi\frac{-V'(t)}{\wgtb(t)}\,\de t\le\frac14 .
\]
\end{lemma}
\begin{proof}[Proof of Lemma~\ref{lem:variance-decay}]
\emph{Step 1: the derivative.} By Bayes' rule $f_t=\xi_t/\mu_t$ with $\xi_t=(f\mu_{\tlo})P_{t-\tlo}$. The mean of $f_t$ is constant, so Lemma~\ref{lem:unif-derivative}\ref{it:ud-general} for $\varphi(s)=s^2$ (which requires only $\mu_t>0$) gives $V'(t)=-\En_{\mu_t}(f_t)$, and \eqref{eq:rate-energy} gives the reverse-rate form.

\emph{Step 2: the variance decays.} By Proposition~\ref{prop:survival}\ref{it:surv-poincare}, $2\,\CgradP(\mu_{\tlo})\le\Cbar$. The same proposition for the law $\mu_{\tlo}$ gives, with $\surv_v\le1$,
\[
2\,\CgradP(\mu_{\tlo+v})\le\keep_v\Cbar+1-\keep_v=1+(\Cbar-1)\,e^{-2v}.
\]
Let $\bar t_*=\tlo+\tfb$ and $v=\tfb+u$ with $u\ge0$. As $e^{-2\tfb}=1/\Cbar$, the right side is at most $1+e^{-2u}$. So at $t=\bar t_*+u$
\begin{equation}\label{eq:variance-ode}
V'(t)=-\En_{\mu_t}(f_t)\le-\frac{V(t)}{\CgradP(\mu_t)}\le-\frac{2V(t)}{1+e^{-2u}} .
\end{equation}

\emph{Step 3: the integral after $\bar t_*$.} Let $\thi>\bar t_*$ and $w_0(t)=\sqrt{2/(1+e^{2u})}$ for $t=\bar t_*+u$, so that $\wgtb=2w_0$ after $\bar t_*$ and $w_0(\bar t_*)=1$. We have $w_0'/w_0=-\frac{e^{2u}}{1+e^{2u}}=-\frac1{1+e^{-2u}}$, so \eqref{eq:variance-ode} reads $V'\le2Vw_0'/w_0$. Hence $Vw_0'/w_0\ge\frac12V'$ and
\[
\Big(\frac V{w_0}\Big)'=\frac{V'}{w_0}-\frac1{w_0}\cdot\frac{Vw_0'}{w_0}\le\frac{V'}{w_0}-\frac{V'}{2w_0}=\frac{V'}{2w_0}=\frac{V'}{\wgtb} .
\]
Integrate from $\bar t_*$ to $\thi$:
\[
\int_{\bar t_*}^\thi\frac{-V'}{\wgtb}\,\de t\le\frac{V(\bar t_*)}{w_0(\bar t_*)}-\frac{V(\thi)}{w_0(\thi)}\le V(\bar t_*).
\]

\emph{Step 4: the sum.} Before $\bar t_*$ the weight is one, so
\[
\int_{\tlo}^\thi\frac{-V'}{\wgtb}\,\de t\le\big(V(\tlo)-V(\bar t_*)\big)+V(\bar t_*)=V(\tlo)\le\tfrac14,
\]
since $f$ has values in $[0,1]$. If $\thi\le\bar t_*$, the integral is $V(\tlo)-V(\thi)\le\frac14$.
\end{proof}

\begin{proof}[Proof of Proposition~\ref{prop:forget-TV-weighted}]
If the first integral in \eqref{eq:TV-weighted} is infinite there is nothing to prove, so let it be finite. In Steps 1 to 4 the sampler starts from $\muh_\thi=\mu_\thi$.

\emph{Step 1: the density of the path.} Let $\Ppath$ and $\Qpath$ be the laws of the exact and of the learned reverse path on $[\tlo,\thi]$, both started from $\mu_\thi$. The path is $(\rmX_t)$ under $\Ppath$. Let $\gN_j$ count the replacements $j$ in the time $u=\thi-t$ of the sampler. It has intensity $\rate_j$ under $\Ppath$ and $\rateh_j$ under $\Qpath$. The intensities are bounded on $[\tlo,\thi]$, so $\Qpath$ has a density $\gZ$ with respect to $\Ppath$, with $\E_{\Ppath}\gZ=1$ and
\[
\log\gZ=\sum_j\int\log\frac{\rateh_j}{\rate_j}\,\de\gN_j-\sum_j\int(\rateh_j-\rate_j)\,\de u .
\]
Let $\de\tilde\gN_j=\de\gN_j-\rate_j\,\de u$, a martingale under $\Ppath$. Since
$\rateh-\rate-\rate\log\frac{\rateh}\rate=\psid(\rate|\rateh)$ for any two positive rates $\rate,\rateh$,
\[
\log\gZ=\gM-\gB,\qquad\gM=\sum_j\int\log\frac{\rateh_j}{\rate_j}\,\de\tilde\gN_j,\qquad
\gB=\sum_j\int\psid(\rate_j|\rateh_j)\,\de u\ge0 .
\]
Both parts are integrable. The martingale $\gM$ is square integrable, because
\[
\E_{\Ppath}\gM^2=\int_{\tlo}^\thi\sum_j\E_{\mu_t}\Big[\rate_j\log^2\frac{\rateh_j}{\rate_j}\Big]\,\de t<\infty .
\]
If $\Omega$ bounds $\rate_j$ and $\rateh_j$, then
$\psid(\rate|\rateh)\le\rate|\log\frac\rate{\rateh}|+\Omega\le\rate\log^2\frac\rate{\rateh}+2\Omega$, so
\[
\bar{\gB}:=\E_{\Ppath}\gB=\int_{\tlo}^\thi\sum_j\E_{\mu_t}\big[\psid(\rate_j|\rateh_j)\big]\,\de t<\infty .
\]

\emph{Step 2: one test function.} Let $f:\sS\to[0,1]$ and write $f=f(\rmX_{\tlo})$. Then
\begin{align*}
\E_{\muh_{\tlo}}f-\E_{\mu_{\tlo}}f&=\E_{\Ppath}[f(\gZ-1)]\\
&=\E_{\Ppath}[f\gM]-\E_{\Ppath}[f\gB]+\E_{\Ppath}\big[f(\gZ-1-\log\gZ)\big].
\end{align*}
The second term lies in $[-\bar{\gB},0]$. In the third, $\gZ-1-\log\gZ\ge0$ has mean
$-\E_{\Ppath}\log\gZ=\bar{\gB}$, so the term lies in $[0,\bar{\gB}]$. Hence
\[
\big|\E_{\muh_{\tlo}}f-\E_{\mu_{\tlo}}f\big|\le\big|\E_{\Ppath}[f\gM]\big|+\bar{\gB} .
\]

\emph{Step 3: the martingale term.} Let $f_t$ be as in Lemma~\ref{lem:variance-decay}. The martingale $f_t(\rmX_t)$ of the reversed path ends at $f(\rmX_{\tlo})$ and jumps by $D_jf_t$ at a replacement $j$, so
\[
f(\rmX_{\tlo})=f_\thi(\rmX_\thi)+\sum_j\int D_jf_t\,\de\tilde\gN_j .
\]
The $\tilde\gN_j$ have no common jumps, and $\E_{\Ppath}\gM=0$ given $\rmX_\thi$. Therefore
\[
\E_{\Ppath}[f\gM]=\int_{\tlo}^\thi\sum_j\E_{\mu_t}\Big[\rate_j\log\frac{\rateh_j}{\rate_j}\,D_jf_t\Big]\de t .
\]

\emph{Step 4: the weight.} Put $E_2(t)=\sum_j\E_{\mu_t}[\rate_j\log^2(\rateh_j/\rate_j)]$. We apply the Cauchy--Schwarz inequality twice, first for the sum over $j$ and $\vy$ and then for the integral over $t$, and then Lemma~\ref{lem:variance-decay}:
\begin{align*}
\big|\E_{\Ppath}[f\gM]\big|&\le\int_{\tlo}^\thi E_2^{1/2}\,(-V')^{1/2}\,\de t\\
&\le\Big(\int_{\tlo}^\thi\wgtb\,E_2\,\de t\Big)^{1/2}\Big(\int_{\tlo}^\thi\frac{-V'}{\wgtb}\,\de t\Big)^{1/2}
\le\frac12\Big(\int_{\tlo}^\thi\wgtb\,E_2\,\de t\Big)^{1/2}.
\end{align*}
The total variation distance is the supremum of $|\E_{\muh_{\tlo}}f-\E_{\mu_{\tlo}}f|$ over $f$ with values in $[0,1]$. This proves \eqref{eq:TV-weighted} for the start $\muh_\thi=\mu_\thi$.

\emph{Step 5: another start.} Compare the sampler with the one that uses the same rates and starts from $\mu_\thi$. By data processing the two outputs differ by at most $\TV(\muh_\thi,\mu_\thi)$, the first term of \eqref{eq:TV-weighted}.
\end{proof}

\begin{proof}[Proof of Theorem~\ref{thm:forget-TV}]
We bound the two integrals in \eqref{eq:TV-weighted}. The second is $\int_{\tlo}^\thi\errf(t)\,\de t\le\epsilon^2(\thi-\tlo)$.

\emph{Step 1: the squared logarithm.} We claim that
\[
x^2\le(2+M)\,(e^x-1-x)\qquad\text{for all }x\ge-M .
\]
For $x\ge0$ this follows from $e^x-1-x\ge x^2/2$. For $x=-s$ with $0\le s\le M$ it is enough to have
$s^2\le(2+s)(e^{-s}-1+s)$, that is, $g(s)=(2+s)e^{-s}-2+s\ge0$. This holds because $g(0)=0$ and $g'(s)=1-(1+s)e^{-s}\ge0$.

Now let $x=\log(\rateh_j/\rate_j)\ge-M$. Then $\psid(\rate_j|\rateh_j)=\rate_j\,(e^x-1-x)$, and hence
\[
\sum_j\E_{\mu_t}\Big[\rate_j\log^2\frac{\rateh_j}{\rate_j}\Big]\le(2+M)\,\errf(t)\le(2+M)\,\epsilon^2 .
\]

\emph{Step 2: the integral of the weight.} With $z=e^{-u}$,
\begin{align*}
\int_{\tlo}^\infty\wgtb(t)\,\de t&=\tfb+2\int_0^\infty\sqrt{\frac2{1+e^{2u}}}\,\de u=\tfb+2\sqrt2\int_0^1\frac{\de z}{\sqrt{1+z^2}}\\
&=\tfrac12\log\Cbar+2\sqrt2\,\arcsinh(1)<\tfrac12\log\Cbar+\tfrac52 .
\end{align*}
So the term with the root in \eqref{eq:TV-weighted} is at most $\frac\epsilon2\sqrt{(2+M)(\frac12\log\Cbar+\frac52)}$.
\end{proof}

\subsection{Initialization, early stopping, and alphabet-size wait}\label{app:start-stop}
This subsection supplements Section~\ref{sec:own-samples-unif} and the first open question of Section~\ref{sec:discussion}: Lemma~\ref{lem:start-stop} bounds the uniform-initialization and early-stopping errors of Theorems~\ref{thm:forget-KL} and~\ref{thm:forget-TV}, and Proposition~\ref{prop:wait} shows that a wait of order $\log|\sA|$ is necessary to contract the starting error even with exact reverse rates.

\begin{lemma}[Early stopping and the uniform start]\label{lem:start-stop}
Let $U_{\sS}$ be the uniform law on $\sS$. For all $\tlo,\thi>0$,
\[
\TV(\mu,\mu_{\tlo})\le2\,d\,\tlo,\qquad\KL(U_{\sS}\|\mu_\thi)\le\frac{d\,(|\sA|-1)\,e^{-4\thi}}{1-e^{-2\thi}} .
\]
\end{lemma}
\begin{proof}[Proof of Lemma~\ref{lem:start-stop}]
The first bound is in the proof of Theorem~\ref{thm:cut-flip}\ref{it:cf-clean}. For the second, the KL divergence is convex in its second argument, so it is enough to consider the law of $\rmX_\thi$ given $\rmX=\vx$. Its letters are independent, and letter $i$ has a law $\pi_i$ with the mass $\frac{1+(|\sA|-1)\keep_\thi}{|\sA|}$ at $\evx_i$ and $\frac{1-\keep_\thi}{|\sA|}$ at the other letters. For the uniform law $U$ on $\sA$,
\[
\KL(U\|\pi_i)\le\chisq(U\|\pi_i)=\frac{(|\sA|-1)\,\keep_\thi^2}{(1+(|\sA|-1)\keep_\thi)(1-\keep_\thi)}\le\frac{(|\sA|-1)\,\keep_\thi^2}{1-\keep_\thi}.
\]
Add over $i$.
\end{proof}

\begin{proposition}[A wait of order $\log|\sA|$ is necessary for the starting error]\label{prop:wait}
Let $d=1$, $|\sA|\ge55$, $\thi=\frac14\log|\sA|-1$ and $0\le\tlo<\thi$. Let $\mu$ give the letter $1$ the mass $|\sA|^{-1/2}$ and the letter $2$ the rest. Then $\CgradP(\mu)\le\frac12$ and $\Cgrad(\mu)\le\kk$, but there is a start law $\muh_\thi$ with full support for which the exact reverse process (applying the conditional kernel $\Law(\rmX_0\mid\rmX_\thi)$ when $\tlo=0$) satisfies
\[
\KL(\muh_\thi\|\mu_\thi)\le\log|\sA|-2,\qquad\KL(\muh_{\tlo}\|\mu_{\tlo})\ge0.44\log|\sA|-\log2 .
\]
\end{proposition}
\begin{proof}[Proof of Proposition~\ref{prop:wait}]
The constants of $\mu$ are bounded by Lemma~\ref{lem:one-letter}. Let $\muh_\thi=(1-\xi)\,\delta_1+\xi\,\mu_\thi$ with $\xi=1/2000$. We have $\keep_\thi=e^2|\sA|^{-1/2}$ and $\frac{e^2}{|\sA|}\le\mu_\thi(1)\le\frac{1+e^2}{|\sA|}$, so by convexity $\KL(\muh_\thi\|\mu_\thi)\le-\log\mu_\thi(1)\le\log|\sA|-2$. Given $\rmX_\thi=1$, the event that $\rmX=1$ and that the letter is never replaced has the probability $\keep_\thi|\sA|^{-1/2}/\mu_\thi(1)\ge\frac{e^2}{1+e^2}$, and then $\rmX_{\tlo}=1$. So $\theta:=\muh_{\tlo}(1)\ge(1-\xi)\frac{e^2}{1+e^2}>0.88$. On the other hand $\mu_{\tlo}(1)\le|\sA|^{-1/2}$. The KL divergence is at least $\theta\log(|\sA|^{1/2})-\log2$.
\end{proof}

Thus a time of order $\log|\sA|$ is necessary to contract the starting error even with exact rates.

%%%%%%%%%%%%%%%%%%%%%%%%%%%%%%%%%%%%%%%%%%%%%%
%% Blocks of bits: the logarithm and the prices
%%%%%%%%%%%%%%%%%%%%%%%%%%%%%%%%%%%%%%%%%%%%%%
\section{Lower bounds via blocks of bits}\label{app:log-necessary}
The example in all parts of Theorem~\ref{thm:log} is a product of blocks of bits, and one such block gives the lower bounds in Theorem~\ref{thm:price-sharp}. The calculations for the two noises are the same, so we do them once.

\subsection{Blocks of bits with a hidden bias}\label{app:log}
\begin{definition}[A block of bits with a hidden bias]\label{def:block}
Let $b\ge1$ and $0<a\le\frac12$. The law $\mu^{(b)}$ is the law of $b$ bits that are, given $\vartheta$, independent with mean $\vartheta$, where $\vartheta$ is uniform on $[-\frac12,\frac12]$. The law $\nu^{(b)}$ is the same with $\vartheta$ drawn from the density $1+2a\vartheta$.
\end{definition}

\begin{lemma}[The constant of a block]\label{lem:block-lsi}
For every $b\ge1$, $\Cgrad(\mu^{(b)})\le\frac12+\frac b{3\pi}$. The product of the laws $\mu^{(b_1)},\dots,\mu^{(b_K)}$ has $\Cgrad\le\frac12+\frac1{3\pi}\max_kb_k$.
\end{lemma}
\begin{proof}[Proof of Lemma~\ref{lem:block-lsi}]
Let $\E_\vartheta$ be the average given $\vartheta$, let $f\geq 0$ not vanish identically, and $g(\vartheta)=(\E_\vartheta f^2)^{1/2}$. (Replacing $f$ by $|f|$ does not increase the energy.) By the chain rule, tensorization and Lemma~\ref{lem:two-point},
\[
\Ent(f^2)\le\frac12\,\En(f)+\Ent\big(g(\vartheta)^2\big).
\]
The uniform law on $[-\frac12,\frac12]$ is the image of the standard Gaussian law under its distribution function minus $\frac12$, whose derivative is at most $(2\pi)^{-1/2}$. So $\Ent(g(\vartheta)^2)\le\frac2{2\pi}\int g'^2=\frac1\pi\int g'^2$. By Lemma~\ref{lem:common} with $p=\frac{1+\vartheta}2$, where $4p(1-p)=1-\vartheta^2\ge\frac34$, $g'(\vartheta)^2\le\frac14\cdot\frac{4b}3\sum_i\E_\vartheta(D_if)^2$. Integrate over $\vartheta$. The claim for products is tensorization.
\end{proof}

\paragraph{One noisy bit} Let $\rY_i$ be the bit $\rX_i$ after uniform noise, with $\keep=\keep_t\in(0,1]$, or after Gaussian noise of variance $v=\sigma^2>0$. Let $\E_0$ be the mean over a noisy fair bit $\rY_0$. Given $\vartheta$, the density of $\rY_i$ with respect to the law of $\rY_0$ is $1+\vartheta\,\theta(y)$, where
\begin{equation}\label{eq:block-theta}
\theta(y)=\keep\,y\quad\text{or}\quad\theta(y)=\tanh(y/v),\qquad v_0=\keep^{-2}\quad\text{or}\quad v_0=1+v,
\end{equation}
for uniform and for Gaussian noise, respectively. Put $J(B)=\E_0[\theta(\rY_0)^2/(1-B^2\theta(\rY_0)^2)]$ and $j=J(0)$. For uniform noise $j=\keep^2$ and $J(B)=\keep^2/(1-\keep^2B^2)$. For both noises
\begin{equation}\label{eq:block-J}
1\le jv_0\le4\qquad\text{and}\qquad j\le J(B)\le\min\{\tfrac43,1+16j\}\,j\quad\text{for }|B|\le\tfrac12 .
\end{equation}
For uniform noise this is clear. For Gaussian noise, $j$ is the variance of the posterior mean of a fair sign, and the best linear estimate gives $j\ge1/(1+v)$. Also $j\le1$ and $j\le\E_0\rY_0^2/v^2=(1+v)/v^2$, so $jv_0\le\min\{1+v,(1+v)^2/v^2\}\le4$. Finally $J(B)-j\le\frac13\E_0\theta(\rY_0)^4$. This is at most $\frac13j$. If $v\ge1$ it is at most $\frac13\E_0\rY_0^4/v^4\le(1+v)^2/v^4\le(1+\frac1v)^4j^2\le16j^2$, and if $v<1$ then $j\ge\frac12$ and $\frac13j\le16j^2$.

Let $\rB_n$ and $\rV_n$ be the posterior mean and variance of $\vartheta$ given $n$ of the noisy bits, for $\rmX\sim\mu^{(b)}$. Their joint law does not depend on which bits are used, nor on $b\ge n$. Always $|\rB_n|\le\frac12$ and $\rV_n\le\frac14$, and $\rV_0=\frac1{12}$.

\begin{lemma}[The posterior variance of the bias]\label{lem:block-posterior}
For both noises and all $n\ge0$,
\begin{align}
\E\rV_n-\E\rV_{n+1}&=\E\big[\rV_n^2\,J(\rB_n)\big]\ge j\,\E\rV_n^2,\label{eq:block-telescope}\\
\E\rV_{n+1}^2&\le\big(1+\tfrac43j\big)\,\E\rV_n^2,\label{eq:block-growth}
\end{align}
and for $n\ge1$
\begin{equation}\label{eq:block-tail}
\E\rV_n\le\frac{v_0}n,\qquad\E\rV_n^2\le\min\Big\{\frac1{16},\frac{3v_0^2}{n^2}\Big\}.
\end{equation}
\end{lemma}
\begin{proof}[Proof of Lemma~\ref{lem:block-posterior}]
Fix the first $n$ noisy bits, and let $\rB$, $\rV$ and $\rU$ be the posterior mean, variance and third central moment of $\vartheta$. The next noisy bit multiplies the posterior density of $\vartheta$ by
\[
\frac{1+\vartheta\theta}{1+\rB\theta}=1+\rZ(\vartheta-\rB),\qquad \rZ=\frac\theta{1+\rB\theta}.
\]
It has the density $1+\rB\theta$ with respect to the law of $\rY_0$, so $\E\rZ=\E_0\theta(\rY_0)=0$ and $\E\rZ^2=\E_0[\theta(\rY_0)^2/(1+\rB\theta(\rY_0))]=J(\rB)$, by the symmetry of $\rY_0$.

The posterior mean moves by $\rZ\rV$. The posterior means form a martingale and $\E\rV_n=\Var(\vartheta)-\Var(\rB_n)$, so $\E\rV_n-\E\rV_{n+1}=\E(\rB_{n+1}-\rB_n)^2$, which is \eqref{eq:block-telescope}. A variance is at most the mean square distance to any point, here to $\rB$, so $0\le\rV_{n+1}\le\rV+\rZ\rU$. As $|\vartheta-\rB|\le1$, $|\rU|\le\rV$. Square and average: $\E[\rV_{n+1}^2\mid\rY_1,\dots,\rY_n]\le\rV^2+J(\rB)\,\rU^2\le(1+\frac43j)\rV^2$.

For \eqref{eq:block-tail} let $\bar\rS$ be the average of the $n$ noisy bits, divided by $\keep$ for uniform noise. Then $\E\rV_n\le\E(\vartheta-\bar\rS)^2$ and $\E\rV_n^2\le\E(\vartheta-\bar\rS)^4$. Given $\vartheta$, $\bar\rS-\vartheta$ is the average of $n$ independent centred variables of variance at most $v_0$. The fourth moment of each is at most three times its squared variance: a two-valued variable with probabilities $p,1-p$ has this property if $p(1-p)\ge\frac16$, and here $p(1-p)\ge\frac3{16}$. An independent Gaussian part does not change it. So $\E(\vartheta-\bar\rS)^2\le v_0/n$ and $\E(\vartheta-\bar\rS)^4\le3v_0^2/n^2$.
\end{proof}

\begin{lemma}[The errors of a block]\label{lem:block-error}
For a block of $b$ bits, the density ratio of the noisy laws of $\nu^{(b)}$ and $\mu^{(b)}$ is $G=1+2a\rB_b\in[1-a,1+a]$.
\begin{enumerate}[label=(\alph*)]
\item\label{it:be-unif} \emph{Uniform noise.} Let $E_b=\sum_i\E_{\mu_t}(D_iG)^2$. Then
\begin{equation}\label{eq:block-energy}
E_b\le16a^2\min\{\tfrac{16}9,(1+16j)^2\}\,bj\,\E\rV_{b-1}^2 .
\end{equation}
With the rates $\rate_i=\mu_t(\vy^i)/\mu_t(\vy)$ and $\rateh_i=\nu_t(\vy^i)/\nu_t(\vy)$,
\begin{equation}\label{eq:block-data}
 \sum_i\E_{\nu_t}\psid(\rateh_i|\rate_i)\le\frac{E_b}{2(1-a)},\qquad
 \sum_i\E_{\mu_t}\psid(\rate_i|\rateh_i)\le\frac{E_b}{2(1-a)^2}.
\end{equation}
\item\label{it:be-gauss} \emph{Gaussian noise.} $v\,\E|\nabla\rB_b|^2\le\min\{\frac43,1+16j\}\,bj\,\E\rV_{b-1}^2$, with the gradient in the $b$ noisy bits.
\item\label{it:be-kl} \emph{KL divergence.} For both noises, the KL divergence of the noisy law of $\nu^{(b)}$ from that of $\mu^{(b)}$ is at least $\frac{2a^2}{1+a}(\frac1{12}-\E\rV_b)$ and at most $4a^2(\frac1{12}-\E\rV_b)$.
\end{enumerate}
\end{lemma}
\begin{proof}[Proof of Lemma~\ref{lem:block-error}]
The law of $\vartheta$ under $\nu^{(b)}$ has the density $1+2a\vartheta$ with respect to its law under $\mu^{(b)}$. So $G=\E[1+2a\vartheta\mid\rmY]=1+2a\rB_b$. Below, $\rB$ and $\rV$ are the posterior mean and variance of $\vartheta$ given all noisy bits except the $i$th. They have the law of $\rB_{b-1}$ and $\rV_{b-1}$.

\ref{it:be-unif} \emph{The energy.} The posterior mean given all bits is $\rB\pm\frac{\keep\rV}{1\pm\keep\rB}$ if $\rY_i=\pm1$, so
\[
|D_iG|=\frac{4a\keep\rV}{1-\keep^2\rB^2}=\frac{4a\,\rV J(\rB)}{\sqrt j}.
\]
With \eqref{eq:block-J} the sum over $i$ gives \eqref{eq:block-energy}.

\emph{The errors.} Since $G=\nu_t/\mu_t\in[1-a,1+a]$, applying \eqref{eq:unif-derivative} directly (and with $\mu,\nu$ exchanged) gives $\sum_i\E_{\nu_t}\psid(\rateh_i|\rate_i)=\EnM_{\mu_t}(G)$ and $\sum_i\E_{\mu_t}\psid(\rate_i|\rateh_i)=\EnM_{\nu_t}(1/G)$. As $\partial_u^2\psid(u|v)=1/u\le1/(1-a)$ on $[1-a,\infty)$, Taylor's formula gives $\psid(u|v)\le(u-v)^2/(2(1-a))$, whence $\EnM_{\mu_t}(G)\le E_b/(2(1-a))$. Writing $G'=G(\vy^i)$, homogeneity of $\psid$ gives $\nu_t(\vy)\,\psid(1/G\,|\,1/G')=\frac{\mu_t(\vy)}{G'}\,\psid(G'\,|\,G)\le\mu_t(\vy)\,(D_iG)^2/(2(1-a)^2)$, and summing over $\vy$ and $i$ yields $\EnM_{\nu_t}(1/G)\le E_b/(2(1-a)^2)$.

\ref{it:be-gauss} Given the other noisy bits, $\rX_i$ has the mean $\rB$, and its posterior mean $\hat x_i$ given all of them satisfies $\hat x_i-\rB=(1-\rB^2)\rZ$. So $\rB_b=\rB+\rV(\hat x_i-\rB)/(1-\rB^2)$, and by Lemma~\ref{lem:noisy-bit} $v\,\E|\partial_i\rB_b|^2$, given the other bits, is at most $\rV^2\,\E\rZ^2=\rV^2J(\rB)$. Sum over $i$ and use \eqref{eq:block-J}.

\ref{it:be-kl} Under the noisy law of $\mu^{(b)}$, $G$ has the mean one and the variance $4a^2\Var(\rB_b)=4a^2(\frac1{12}-\E\rV_b)$. The KL divergence is $\E\,\psid(G|1)$. It is at most the $\chisq$ divergence $\Var(G)$, and at least $\Var(G)/(2(1+a))$ by Taylor's formula, because $G\le1+a$.
\end{proof}

\begin{lemma}[One bit after Gaussian noise]\label{lem:noisy-bit}
Let $\rX=\pm1$ have the mean $B$ with $B^2\le\frac13$, let $\rY=\rX+\sqrt v\,\rG$ with $v>0$, and let $h(y)=\E[\rX\mid\rY=y]$. Then $v\,\E|h'(\rY)|^2\le\Var(h(\rY))$.
\end{lemma}
\begin{proof}[Proof of Lemma~\ref{lem:noisy-bit}]
Put $s=1/v$ and $D(s)=\E[(1-h(\rY)^2)^2]$. As $h'=s\,(1-h^2)$, the left side is $sD(s)$. For each $s$ the variable $s\rY$ has the law of $s\rX+\rW_s$ with a Brownian motion $\rW$, and along this process $h$ is a martingale with $\de h=(1-h^2)\,\de\rI_s$ for the innovation $\rI$. Hence $\frac{\de}{\de s}\E\phi(h)=\frac12\E[\phi''(h)(1-h^2)^2]$ for smooth $\phi$. With $\phi=h^2$ this gives $\Var(h(\rY))=\int_0^sD$, and with $\phi=(1-h^2)^2$ it gives $D'=-2\,\E[(1-3h^2)(1-h^2)^2]$. These are the first two derivatives of the mean squared error $\E[1-h^2]$ in $s$, up to the sign, in \citet[Proposition~9]{GWSV}. So it is enough to show that the last mean is nonnegative, that is, that the mean squared error is convex in $s$, because then $sD(s)\le\int_0^sD$.

In the notation of \eqref{eq:one-noisy-bit}, $1-h^2=(1-B^2)/(\cosh^2z\,(1+B\theta)^2)$. So
\[
\E[(1-3h^2)(1-h^2)^2]=(1-B^2)^2e^{-s/2}\int k\,g_s\,\de z,\qquad k=\frac{(1+B\theta)^2-3(B+\theta)^2}{\cosh^3z\,(1+B\theta)^5}.
\]
With $c=B^2$ the even part of $k$ is $Q(\theta^2)/(\cosh^3z\,(1-c\,\theta^2)^5)$, where
\[
Q(u)=(1-3c)+(-3+31c-30c^2)\,u-(30c-55c^2+15c^3)\,u^2-(15c^2-9c^3)\,u^3 .
\]
For $0\le c\le\frac13$ the constant term is nonnegative and the last two coefficients are not positive. So the coefficients change sign at most once, and by Descartes' rule the even part of $k$ is nonnegative up to some $|z|=z_*\in(0,\infty]$ and nonpositive from there on. As $g_s$ decreases in $|z|$, $\int kg_s\ge g_s(z_*)\int k$. The substitution $h=(B+\theta)/(1+B\theta)$ gives
\[
\int k\,\de z=(1-c)^{-3/2}\int_{-1}^1(1-3h^2)\sqrt{1-h^2}\,\de h=\frac\pi8\,(1-c)^{-3/2}>0.\qedhere
\]
\end{proof}

\begin{lemma}[The error of all blocks at one level]\label{lem:block-sum}
For $0<\gamma\le1$ and an integer $b_0\ge\gamma^{-2}$ let
\begin{equation}\label{eq:block-sizes}
b_k=b_{k-1}+\lceil\gamma\,b_{k-1}\rceil,\qquad k\ge1 .
\end{equation}
There is a function $\epsilon_0(\gamma)\ge0$ with $\epsilon_0(\gamma)\to0$ as $\gamma\to0$ such that, for both noises at every level and all $K\ge1$,
\[
\min\{\tfrac{16}9,(1+16j)^2\}\sum_{k=1}^Kb_kj\,\E\rV_{b_k-1}^2\le\frac{1+\epsilon_0(\gamma)}{12\,\gamma}.
\]
\end{lemma}
\begin{proof}[Proof of Lemma~\ref{lem:block-sum}]
Let $\ell_k=b_k-b_{k-1}$. Since $\gamma b_{k-1}\ge1$, $\gamma b_{k-1}\le\ell_k\le2\gamma b_{k-1}$, and so $\frac{b_k}{\ell_k}\le\frac{1+\gamma}\gamma$. We split the sum at $b_kj=\gamma^{-1/2}$.

\emph{Blocks with $b_kj\le\gamma^{-1/2}$.} If there are any, then $j\le\gamma^{-1/2}/b_0\le\gamma^{3/2}\le\gamma$. For $b_{k-1}\le n<b_k$ we use \eqref{eq:block-growth} at most $\ell_k$ times, which gives $\E\rV_{b_k-1}^2\le e^{\frac43j\ell_k}\,\E\rV_n^2\le e^{3\sqrt\gamma}\,\E\rV_n^2$. Average over these $n$ and use \eqref{eq:block-telescope}:
\[
b_kj\,\E\rV_{b_k-1}^2\le e^{3\sqrt\gamma}\,\frac{b_k}{\ell_k}\sum_{n=b_{k-1}}^{b_k-1}j\,\E\rV_n^2\le e^{3\sqrt\gamma}\,\frac{1+\gamma}\gamma\,\big(\E\rV_{b_{k-1}}-\E\rV_{b_k}\big).
\]
The sum over $k$ telescopes, and $\E\rV_{b_0}\le\frac1{12}$. So these blocks contribute at most $(1+16\gamma)^2\,\frac{1+\gamma}{12\,\gamma}\,e^{3\sqrt\gamma}$.

\emph{Blocks with $b_kj>\gamma^{-1/2}$.} As $b_k\ge2$, $(b_k-1)^2\ge\frac14b_k^2$, and \eqref{eq:block-tail} with $jv_0\le4$ gives $b_kj\,\E\rV_{b_k-1}^2\le\frac{12\,jv_0^2}{b_k}\le\frac{192}{b_kj}$. The numbers $b_kj$ grow at least by the factor $1+\gamma$ from one block to the next, so these blocks contribute at most $\frac{16}9\cdot192\,\sqrt\gamma\,\frac{1+\gamma}\gamma$.

The two bounds add up to the claim with $\epsilon_0(\gamma)=(1+16\gamma)^2(1+\gamma)e^{3\sqrt\gamma}-1+4096\,(1+\gamma)\sqrt\gamma$.
\end{proof}

\subsection{Proof of Theorem~\ref{thm:log}\ref{it:log-gauss} and~\ref{it:log-kl} (KL divergence)}\label{app:log-KL}
\begin{proof}[Proof of Theorem~\ref{thm:log}\ref{it:log-gauss} and~\ref{it:log-kl}]
Let $c=3$ for Gaussian noise and $c=\frac32$ for uniform noise.

\emph{Step 1: the parameters.} Rescaling $\delta$, it suffices to prove the bounds with $\frac c6-c\delta$ for $0<\delta\le\frac14$. Let $a^2=c\,(1-\delta)\,\gamma\,\epsilon^2$, and fix $\gamma\in(0,1]$, depending only on $\epsilon$ and $\delta$, so small that
\[
a\le\tfrac12,\qquad(1-\delta)(1+\epsilon_0(\gamma))\le1-a,\qquad\frac{1-a}{1+\gamma}\ge1-\delta .
\]
Then fix an integer $b_0\ge\gamma^{-2}$ with $b_0\ge12\,v_0/\delta$, where $v_0$ belongs to the level at which the sampler stops. The block sizes are those of \eqref{eq:block-sizes}. For $\Cst\ge b_1$ let $K\ge1$ be the largest number with $b_K\le\Cst$. Let $\mu$ and $\nu$ be the products of the laws $\mu^{(b_k)}$ and $\nu^{(b_k)}$, $k=1,\dots,K$, with the bias $a$.

\emph{Step 2: constant and dimension.} By Lemma~\ref{lem:block-lsi}, $\Cgrad(\mu)\le\frac12+\frac{\Cst}{3\pi}\le\Cst$. As $b_{k-1}\le\frac{b_k}{1+\gamma}$, $d=\sum_{k=1}^Kb_k\le\frac{1+\gamma}\gamma\,b_K\le\frac{1+\gamma}\gamma\,\Cst$.

\emph{Step 3: the error.} The sampler has the exact scores or rates of $\nu$ and starts from the noisy law of $\nu$, so its law at every level is the noisy law of $\nu$. The errors add over the blocks. For uniform noise \eqref{eq:block-data}, \eqref{eq:block-energy} and Lemma~\ref{lem:block-sum} give
\[
\errs(t)\le\sum_{k=1}^K\frac{E_{b_k}}{2(1-a)}\le\frac{8a^2}{1-a}\cdot\frac{1+\epsilon_0(\gamma)}{12\,\gamma}=\frac{(1-\delta)(1+\epsilon_0(\gamma))}{1-a}\,\epsilon^2\le\epsilon^2 .
\]
For Gaussian noise $\nabla\log(\ph_\sigma/p_\sigma)=\nabla G_k/G_k$ on the bits of block~$k$. With Lemma~\ref{lem:block-error}\ref{it:be-gauss} and Lemma~\ref{lem:block-sum},
\[
\sigma^2\errsg(\sigma)=\sum_{k=1}^K\sigma^2\,\E_{p_\sigma}\frac{|\nabla G_k|^2}{G_k}\le\frac{4a^2}{1-a}\sum_{k=1}^K\sigma^2\,\E|\nabla\rB_{b_k}|^2\le\frac{4a^2}{1-a}\cdot\frac{1+\epsilon_0(\gamma)}{12\,\gamma}\le\epsilon^2 .
\]

\emph{Step 4: the final divergence.} Consider one block of $b$ bits at the last level. By Lemma~\ref{lem:block-error}\ref{it:be-kl} the KL divergence of the two noisy laws is at least
\[
\frac{2a^2}{1+a}\Big(\frac1{12}-\E\rV_b\Big)\ge\frac{a^2}6\,(1-a)(1-\delta),
\]
because $\E\rV_b\le v_0/b\le\frac\delta{12}$ by \eqref{eq:block-tail}. The contributions of the blocks add up.

\emph{Step 5: the number of blocks.} By \eqref{eq:block-sizes} and $\frac1{b_{k-1}}\le\gamma^2$, $b_k\le(1+\gamma+\gamma^2)\,b_{k-1}$. Hence $\Cst<b_{K+1}\le b_0\,(1+\gamma+\gamma^2)^{K+1}$, and $K\ge\frac{\log(\Cst/b_0)}{\gamma(1+\gamma)}-1\ge\frac{(1-\delta)\log\Cst}{\gamma(1+\gamma)}$ if $\Cst$ is large enough, depending on $\epsilon$, $\delta$ and the last level. The final divergence is therefore at least
\begin{align*}
K\,\frac{a^2}6(1-a)(1-\delta)&\ge\frac c6\cdot\frac{1-a}{1+\gamma}\,(1-\delta)^3\,\epsilon^2\log\Cst\\
&\ge\frac c6\,(1-\delta)^4\,\epsilon^2\log\Cst\ge\Big(\frac c6-c\,\delta\Big)\epsilon^2\log\Cst .\qedhere
\end{align*}
\end{proof}

\subsection{Proof of Theorem~\ref{thm:log}\ref{it:log-tv} (total variation, uniform noise)}\label{app:log-TV}
\begin{proof}[Proof of Theorem~\ref{thm:log}\ref{it:log-tv}]
\emph{Step 1: the laws.} Use blocks of sizes $b_k=2^k$, $k=1,\dots,K$ (which is \eqref{eq:block-sizes} with $\gamma=1$ and $b_0=1$), with $a=c_1\epsilon$, where $c_1=\min\{\frac1{16},\,(\frac43(1+\epsilon_0(1)))^{-1/2}\}$, and let $K$ be the largest odd integer with $\frac12+\frac{2^K}{3\pi}\le\Cst$. Since $\Cst\ge2$, $K\ge3$, and because $K+2$ is too large, $K$ is at least an absolute constant times $\log\Cst$.

\emph{Step 2: constant and dimension.} By Lemma~\ref{lem:block-lsi}, $\Cgrad(\mu)\le\Cst$. Since $2^K\le3\pi\Cst$,
\[
d=\sum_{k=1}^K2^k=2^{K+1}-2<2\cdot2^K\le6\pi\Cst<20\,\Cst .
\]

\emph{Step 3: the error.} Since $a\le\frac1{16}$, $\frac1{2(1-a)^2}<1$. By \eqref{eq:block-data}, \eqref{eq:block-energy}, and Lemma~\ref{lem:block-sum} with $\gamma=1$ and $b_0=1$,
\[
\errf(t)\le\sum_{k=1}^KE_{2^k}\le16a^2\cdot\frac{1+\epsilon_0(1)}{12}=\tfrac43\big(1+\epsilon_0(1)\big)a^2\le\epsilon^2 .
\]

\emph{Step 4: the rates.} The sampler has the rates $\rateh_i=\frac{G(\vy^i)}{G(\vy)}\,\rate_i$, where $G$ belongs to the block of the bit $i$. As $1-a\le G\le1+a$ and $a\le\frac1{16}$, $\rateh_i/\rate_i\ge\frac{1-a}{1+a}\ge\frac{15}{17}>\frac56$.

\emph{Step 5: the distance between $\nu_{\tlo}$ and $\mu_{\tlo}$.} Keep the first bit of each block. Under $\mu_{\tlo}$ these are $K$ independent fair bits. Under $\nu_{\tlo}$ they are independent with the mean
\[
\xi=\keep_{\tlo}\E[\vartheta(1+2a\vartheta)]=\frac{\keep_{\tlo}a}6 .
\]
Let $K=2\ell+1$, and let $M(x)$ be the probability that the majority of $K$ independent bits with mean $x$ is $+1$. With $p=\frac{1+x}2$ the derivative of a binomial tail gives
\[
M'(x)=\frac12\,K\binom{2\ell}\ell\big(p(1-p)\big)^\ell=\frac K2\binom{2\ell}\ell4^{-\ell}(1-x^2)^\ell .
\]
Induction on $\ell$ gives $\binom{2\ell}\ell4^{-\ell}\ge(4\ell+1)^{-1/2}$, since $(\frac{2\ell+1}{2\ell+2})^2-\frac{4\ell+1}{4\ell+5}=\frac1{4(\ell+1)^2(4\ell+5)}>0$. Also $4\ell+1\le2K$, and for $0\le x\le K^{-1/2}$ Bernoulli's inequality gives $(1-x^2)^\ell\ge1-\frac\ell K\ge\frac12$. So $M'(x)\ge\frac{\sqrt K}{4\sqrt2}$ for these $x$. Since $M$ increases,
\begin{equation}\label{eq:majority}
\TV(\mu_{\tlo},\nu_{\tlo})\ge M(\xi)-M(0)\ge\frac{\min\{1,\sqrt K\xi\}}{4\sqrt2} .
\end{equation}

\emph{Step 6: the start.} The sampler started from $\nu_\thi$ returns $\nu_{\tlo}$. Started from $\mu_\thi$, its output changes by at most $\TV(\mu_\thi,\nu_\thi)$, by data processing. At the time $\thi$, by \eqref{eq:block-telescope}, \eqref{eq:block-J} and $\rV_n\le\frac14$, each step $\E\rV_n-\E\rV_{n+1}$ is at most $\frac1{16}\cdot\frac43\keep_\thi^2=\frac1{12}\keep_\thi^2$. So Lemma~\ref{lem:block-error}\ref{it:be-kl}, summed over the blocks, Pinsker's inequality and $d\le20\,\Cst$ give
\[
\KL(\nu_\thi\|\mu_\thi)\le\frac{a^2d\,\keep_\thi^2}3,\qquad\TV(\mu_\thi,\nu_\thi)\le a\,\keep_\thi\sqrt{\frac d6}\le a\,\keep_\thi\sqrt{\frac{10\,\Cst}3} .
\]
If $\thi\ge \tlo+\frac14\log\Cst+2.4$, then $\keep_\thi\le e^{-4.8}\keep_{\tlo}\Cst^{-1/2}$. As $a\,\keep_{\tlo}=6\xi$,
\[
\TV(\mu_\thi,\nu_\thi)\le6\,e^{-4.8}\sqrt{\tfrac{10}3}\;\xi<\frac\xi{10}\le\frac1{10}\min\{1,\sqrt K\xi\} .
\]

\emph{Step 7: conclusion.} As $\frac1{4\sqrt2}-\frac1{10}>\frac1{14}$, \eqref{eq:majority} and Step 6 give
\[
\TV(\muh_{\tlo},\mu_{\tlo})\ge\tfrac1{14}\min\{1,\sqrt K\xi\},\qquad\sqrt K\xi=\frac{c_1}{6}\sqrt K\,e^{-2\tlo}\epsilon,
\]
and $K$ is at least an absolute constant times $\log\Cst$.
\end{proof}

\subsection{Proof of Theorem~\ref{thm:price-sharp} (the prices)}\label{app:price-sharp}
\begin{proof}[Proof of Theorem~\ref{thm:price-sharp}]
\emph{Step 1: the upper bounds.} For bits $\Rmax=2$ and $\kk=\log3$, so Corollary~\ref{lem:gs-lsi} gives $\snu=4[1+2(e+1)(\Cgrad(\nu)+\log3)]\le37+30\,\Cst$. As $\ghi^2-4\ge\ghi^2/2$ for $\ghi^2\ge8$, the price in \eqref{eq:band} is at most $1+(37+30\,\Cst)/\ghi^2\le6+30\,\Cst/\ghi^2\le30(1+\Cst/\ghi^2)$. For \ref{it:ps-flip}, combine \eqref{eq:one-level} with the bit bound $\Cgrad(\nu_t)\le\keep_t^2\,\Cgrad(\nu)+\frac12$ of Proposition~\ref{prop:survival}\ref{it:surv-lsi}.

\emph{Step 2: the lower bound in \ref{it:ps-band}.} Let $\nu$ be any law on $\{-1,1\}^d$ that is not a point mass, let $V_\nu$ be the largest eigenvalue of its covariance matrix, $\vu$ a unit eigenvector for it, and $f(\vx)=\vu\cdot(\vx-\E_\nu\rmX)$. For small $a>0$ let the data law be $\mu=(1+af)\,\nu$. The density ratio of the noisy laws at the level $\sigma$ is $1+a\,g_\sigma$, where $g_\sigma$ is the conditional mean of $f(\rmX)$ given $\rmY_\sigma=\rmX+\sigma\rmG$ under the model law. It is bounded and has the mean zero, so $\KL(p_\sigma\|q_\sigma)=\frac{a^2}2\Var(g_\sigma)+\bigO(a^3)$. By \eqref{eq:debruijn} the integral of $\err$ over the band is twice the difference of the KL divergences at its ends. Here $\Var(g_{\glo})\le\Var(f)=V_\nu$, and the best linear estimate of $f(\rmX)$ from $\vu\cdot\rmY_{\ghi}$ gives $\Var(g_{\ghi})\ge V_\nu^2/(V_\nu+\ghi^2)$ (and $\Var(g_{\glo})>\Var(g_{\ghi})$ since $V_\nu>0$ and $0<\glo<\ghi$). Let $a\to0$:
\[
\price\ge\frac{\Var(g_{\glo})}{2\,(\Var(g_{\glo})-\Var(g_{\ghi}))}\ge\frac12\Big(1-\frac{V_\nu}{V_\nu+\ghi^2}\Big)^{-1}=\frac12\Big(1+\frac{V_\nu}{\ghi^2}\Big).
\]
Now let $b=\lfloor3\pi(\Cst-\frac12)\rfloor\ge4$, and let $\nu=\mu^{(b)}$ be the untilted block of Definition~\ref{def:block}. Lemma~\ref{lem:block-lsi} gives $\Cgrad(\nu)\le\Cst$. Each bit has variance one, and two bits have the covariance $\Var(\vartheta)=\frac1{12}$. Hence $V_\nu=\frac{b+11}{12}\ge\frac{3\pi(\Cst-1/2)+10}{12}\ge0.78\,\Cst$.

\emph{Step 3: the lower bound in \ref{it:ps-flip}.} Let $\nu=\mu^{(b)}$ with the same $b$, let $0<a\le\frac12$, and let the data law $\mu$ now be the tilt $\nu^{(b)}$ of Definition~\ref{def:block}. By Lemma~\ref{lem:block-error}\ref{it:be-kl} and \eqref{eq:block-tail}, the KL divergence of the noisy laws is at least
\[
\frac{2a^2}{1+a}\Big(\frac1{12}-\E\rV_b\Big)\ge\frac{2a^2}{1+a}\Big(\frac1{12}-\frac1z\Big)
\]
with $z=(b-1)\keep_t^2$. For $b\ge5$, $b\le\frac54(b-1)$, so \eqref{eq:block-energy} and \eqref{eq:block-tail} (with $j=\keep_t^2$ and $v_0=\keep_t^{-2}$) give $E_b\le\frac{256}9a^2\cdot\frac54(b-1)\keep_t^2\cdot\frac3{(b-1)^2\keep_t^4}=\frac{320\,a^2}{3z}$, and \eqref{eq:block-data} yields $\errf(t)\le\frac{160\,a^2}{3(1-a)z}$. Divide and let $a\to0$ to get $\price\ge\frac{z-12}{320}$. For a single fair bit as the model law and a data law with a small bias the ratio $\KL(\mu_t\|\nu_t)/\errf(t)$ tends to $\frac14$, so $\price\ge\frac14$. The two bounds give the claim. If $\keep_t^2\Cst\le16$, then $\frac14\ge\frac1{70}(1+\keep_t^2\Cst)$. Otherwise $\Cst>16$, so $b\ge5$, and $z\ge(3\pi(\Cst-\frac12)-2)\keep_t^2\ge9.4\,\keep_t^2\Cst-6.8$ gives $\frac{z-12}{320}\ge\frac1{70}(1+\keep_t^2\Cst)$.
\end{proof}

For a block of $b$ bits, testing \eqref{eq:cont-poincare} with $f(\vy)=\sum_i\evy_i$ and applying Lemma~\ref{lem:linearize} gives $\CLS(q_\sigma)\ge2\,\CP(q_\sigma)\ge2\,\Var(\sum_i\rY_i)/b=2(V_\nu+\sigma^2)=\frac{b+11}6+2\sigma^2$ (with $V_\nu=\frac{b+11}{12}$ from Step~2), while $\Cgrad(\nu)\le\frac12+\frac b{3\pi}$ by Lemma~\ref{lem:block-lsi}, confirming that linear dependence on $\Cgrad(\nu)$ in Theorem~\ref{thm:lsi} and Corollary~\ref{lem:gs-lsi} is necessary.

\appendixpart{Part IV}{Proofs of the noisy functional inequalities}
%%%%%%%%%%%%%%%%%%%%%%%%%%%%%%%%%%%%%%%%%%%%%%
%% Constants of the noisy laws
%%%%%%%%%%%%%%%%%%%%%%%%%%%%%%%%%%%%%%%%%%%%%%
\section{Survival and domination under uniform noise}\label{app:alphabet}
This section proves survival of $\Cgrad$, $\CgradP$, and the modified constant $\Cmod$ under uniform noise, together with the domination of bounded-strength channels by uniform noise. Write $\keep=\keep_t$; the factor $\surv_t$ of Proposition~\ref{prop:survival} satisfies
\begin{equation}\label{eq:surv-keep}
\frac{\keep_t}{\surv_t}=\keep_t+\frac{2(1-\keep_t)}{|\sA|} .
\end{equation}

\subsection{Proof of Proposition~\ref{prop:survival} (survival)}\label{app:alpha-survival}
\begin{proof}[Proof of Proposition~\ref{prop:survival}]
Fix $t>0$, write $P=P_t$, and let $u$ be a function on $\sS$.
Given $\rmX=\vx$ the letters of $\rmX_t$ are independent, and letter $i$ has the law $\pi^{\evx_i}=\keep\,\delta_{\evx_i}+(1-\keep)\,U$.

\emph{Step 1: split.} By the chain rule, with $\bar u=\sqrt{P(u^2)}$,
\begin{align*}
\Ent_{\lambda_t}(u^2)&=\lambda\big[\Ent_{P(\vx,\cdot)}(u^2)\big]+\Ent_\lambda(\bar u^2),\\
\Var_{\lambda_t}(u)&=\lambda\big[\Var_{P(\vx,\cdot)}(u)\big]+\Var_\lambda(Pu).
\end{align*}

\emph{Step 2: inside the product laws.} We show
\begin{equation}\label{eq:inside}
\lambda\big[\Ent_{P(\vx,\cdot)}(u^2)\big]\le\kk\,\En_{\lambda_t}(u),\qquad
\lambda\big[\Var_{P(\vx,\cdot)}(u)\big]\le\frac{1-\keep}2\,\En_{\lambda_t}(u).
\end{equation}
Because $P(\vx,\cdot)$ is a product law, Lemma~\ref{lem:one-letter}\ref{it:one-product} gives $\Ent_{P(\vx,\cdot)}(u^2)\le\kk\,\En_{P(\vx,\cdot)}(u)$, and averaging over $\vx\sim\lambda$ yields the first bound. For the second we use the special form of $\pi^c$, for a letter $c\in\sA$. Let $u$ depend on one letter, with mean $\bar u_0$ and variance $V$ under $U$, and let $A_0=(u(c)-\bar u_0)^2$. By a direct computation and \eqref{eq:one-letter-energy},
\begin{gather*}
\Var_{\pi^c}(u)=\keep A_0+(1-\keep)V-\keep^2A_0=(1-\keep)(\keep A_0+V),\\
\En_{\pi^c}(u)=2\keep A_0+2(2-\keep)V\ge2(\keep A_0+V).
\end{gather*}
So $\Var_{\pi^c}(u)\le\frac{1-\keep}2\En_{\pi^c}(u)$, and tensorization gives the second bound.

\emph{Step 3: a lower bound for the energy after the noise.} Fix $\vx$ and $i$. Let $\E'$ be the average over the noise in all letters except $i$, given $\rmX=\vx$, and write $u(a,\cdot)$ for $u$ with letter $i$ of the output equal to $a$. For the
variance put $v_a=\E'u(a,\cdot)$, for the entropy $v_a=(\E'[u(a,\cdot)^2])^{1/2}$, and in both cases
\[
A_b=\frac1{|\sA|}\sum_a(v_a-v_b)^2 .
\]
The claim is that the $i$th term of $\En_{\lambda_t}(u)$, conditionally on $\rmX=\vx$, is at least
\begin{equation}\label{eq:outside-lower}
2\keep A_{\evx_i}+\frac{2(1-\keep)}{|\sA|}\sum_bA_b\ge\frac{2\keep}{\surv_t}\,A_{\evx_i}.
\end{equation}
Given $\rmX=\vx$, letter $i$ of the output equals $b$ with probability $\keep\,\indi{b=\evx_i}+\frac{1-\keep}{|\sA|}$. By Jensen's inequality for the variance, and by the reverse triangle inequality in $L^2(\E')$ for the entropy,
$\E'[(u(a,\cdot)-u(b,\cdot))^2]\ge(v_a-v_b)^2$. So the term is at least the left side of \eqref{eq:outside-lower}. For the inequality in \eqref{eq:outside-lower} let $z_c=v_c-U(v)$, so that $\sum_cz_c=0$. By the Cauchy--Schwarz inequality,
\begin{gather*}
z_b^2=\Big(\sum_{c\ne b}z_c\Big)^2\le(|\sA|-1)\sum_{c\ne b}z_c^2=(|\sA|-1)\big(|\sA|\Var_U(v)-z_b^2\big),\\
\text{that is,}\quad z_b^2\le(|\sA|-1)\Var_U(v),\qquad\text{so}\quad A_b=z_b^2+\Var_U(v)\le|\sA|\Var_U(v).
\end{gather*}
As $\frac1{|\sA|}\sum_bA_b=\frac1{|\sA|^2}\sum_{a,b}(v_a-v_b)^2=2\Var_U(v)$, the left side of \eqref{eq:outside-lower} is
\[
2\keep A_{\evx_i}+4(1-\keep)\Var_U(v)\ge\Big(2\keep+\frac{4(1-\keep)}{|\sA|}\Big)A_{\evx_i}=\frac{2\keep}{\surv_t}\,A_{\evx_i},
\]
by \eqref{eq:surv-keep}.

\emph{Step 4: the clean energy of $Pu$, and part~\ref{it:surv-poincare}.} We have $Pu(\vx^{i,a})=\keep\,v_a+(1-\keep)U(v)$, so $Pu(\vx^{i,a})-Pu(\vx)=\keep(v_a-v_{\evx_i})$, and the $i$th term of $\En_\lambda(Pu)$ at $\vx$ is $2\keep^2A_{\evx_i}$. With \eqref{eq:outside-lower},
\[
\En_\lambda(Pu)\le\keep\,\surv_t\,\En_{\lambda_t}(u).
\]
By Step 1 and \eqref{eq:inside}, $\CgradP(\lambda_t)\le\keep\,\surv_t\,\CgradP(\lambda)+\frac{1-\keep}2$. As $\surv_t\le1$, this is at most $\max\{\CgradP(\lambda),\frac12\}$.

\emph{Step 5: the clean energy of $\bar u$, and part~\ref{it:surv-lsi}.} Let $w_a=\bar u(\vx^{i,a})$ and $S=\frac1{|\sA|}\sum_cv_c^2$, so that $w_a^2=\keep\,v_a^2+(1-\keep)S$. We claim that
\begin{equation}\label{eq:root-contracts}
|w_a-w_b|\le\sqrt{\keep\,\surv_t}\;|v_a-v_b|\qquad\text{for all }a\ne b .
\end{equation}
Since $S\ge\frac1{|\sA|}(v_a^2+v_b^2)\ge\frac2{|\sA|}v_av_b$, \eqref{eq:surv-keep} and the Cauchy--Schwarz inequality for $w_aw_b$ give
\begin{align*}
w_a^2+w_b^2&=\keep(v_a^2+v_b^2)+2(1-\keep)S\ge\frac\keep{\surv_t}\,(v_a^2+v_b^2),\\
w_aw_b&\ge\keep\,v_av_b+(1-\keep)S\ge\frac\keep{\surv_t}\,v_av_b,
\end{align*}
so $(w_a+w_b)^2\ge\frac\keep{\surv_t}(v_a+v_b)^2$. If $v_a+v_b>0$, then
\[
|w_a-w_b|=\frac{\keep\,|v_a^2-v_b^2|}{w_a+w_b}\le\sqrt{\keep\,\surv_t}\;|v_a-v_b| ,
\]
and if $v_a=v_b=0$ both sides of \eqref{eq:root-contracts} vanish. Take $b=\evx_i$ in \eqref{eq:root-contracts}: the $i$th term of $\En_\lambda(\bar u)$ at $\vx$ is at most $2\keep\,\surv_tA_{\evx_i}$. With \eqref{eq:outside-lower}, $\En_\lambda(\bar u)\le\surv_t^2\,\En_{\lambda_t}(u)$. Combining Step~1 and \eqref{eq:inside} gives
\[
\Ent_{\lambda_t}(u^2)\le\kk\,\En_{\lambda_t}(u)+\Cgrad(\lambda)\,\En_\lambda(\bar u)\le\big(\kk+\surv_t^2\,\Cgrad(\lambda)\big)\,\En_{\lambda_t}(u).
\]
For bits ($|\sA|=2$), Lemma~\ref{lem:one-letter}\ref{it:one-product} replaces $\kk$ by $\frac12$ in \eqref{eq:inside} and $\surv_t=\keep_t$, giving $\Cgrad(\lambda_t)\le\keep_t^2\,\Cgrad(\lambda)+\frac12$.
\end{proof}

\subsection{Modified log-Sobolev constant under uniform noise}\label{app:entropy-energy}
\begin{lemma}[Propagation under resampling]\label{lem:entropy-energy}
For a law $\lambda$ on $\sS$, with smallest positive mass $\lambda_{\min}$,
\[
 \CgradP(\lambda)\le\Cmod(\lambda)\le\Cgrad(\lambda)
 \le (2+\log(1/\lambda_{\min}))\CgradP(\lambda).
\]
If $\Ent_\lambda(g)\le\CAT\sum_i\lambda[\Ent_\lambda(g\mid\rX_j,\,j\ne i)]$ for all $g>0$, then $\Cmod(\lambda)\le\CAT/2$, in particular $\Cmod\le1/2$ for products. For $t>0$,
\[
 \Cmod(\lambda_t)\le B_\lambda(t):=\keepst_t\Cmod(\lambda)+\tfrac12.
\]
\end{lemma}
\begin{proof}[Proof of Lemma~\ref{lem:entropy-energy}]
\emph{Step 1: the order of the constants.} For the first inequality put $g=1+s\phi$ in \eqref{eq:Cmod}. As $s\to0$, $\Ent_\lambda(g)=\frac12s^2\Var_\lambda(\phi)+\bigO(s^3)$ and $\EnM_\lambda(g)=\frac12s^2\En_\lambda(\phi)+\bigO(s^3)$, because $\psid(1+sa\,|\,1+sb)=\frac12s^2(a-b)^2+\bigO(s^3)$.
The second follows from \eqref{eq:psi-root}: $\Ent_\lambda(g)\le\Cgrad(\lambda)\,\En_\lambda(\sqrt g)\le\Cgrad(\lambda)\,\EnM_\lambda(g)$.
For the third, let $\lambda$ not be a point mass, and apply \eqref{eq:dsc} on its support. With $x=1-2\lambda_{\min}\ge0$ the factor is at most $2-\log(1-x^2)\le2+\log(1/\lambda_{\min})$ by \eqref{eq:arctanh}, since $1-x^2=4\lambda_{\min}(1-\lambda_{\min})\ge\lambda_{\min}$.

\emph{Step 2: one letter.} For a law $\pi$ on $\sA$ and $g>0$, Lemma~\ref{lem:entropy-facts}\ref{it:psid} gives $\EnM_\pi(g)=\frac2{|\sA|}\sum_a\pi[\psid(g\,|\,g(a))]\ge2\,\Ent_\pi(g)$. Apply this to the conditional law of each letter given the others. This gives $\Cmod(\lambda)\le\CAT/2$, with $\CAT=1$ for product laws by tensorization.

\emph{Step 3: the noise.} We use the notation of the proof of Proposition~\ref{prop:survival}. By the chain rule, and by Step 2 for the product laws $P(\vx,\cdot)$, for $g>0$
\[
\Ent_{\lambda_t}(g)=\lambda\big[\Ent_{P(\vx,\cdot)}(g)\big]+\Ent_\lambda(Pg)\le\tfrac12\EnM_{\lambda_t}(g)+\Cmod(\lambda)\,\EnM_\lambda(Pg).
\]
It remains to show $\EnM_\lambda(Pg)\le\keepst_t\,\EnM_{\lambda_t}(g)$. Fix $\vx$ and $i$, let $b=\evx_i$, and let $v_a=\E'g(a,\cdot)$, so that $Pg(\vx^{i,a})=\keep v_a+(1-\keep)U(v)$ for every $a$. The function $\psid(u|v)$ is jointly convex and vanishes for $u=v$, so
\[
\psid\big(Pg(\vx)\,|\,Pg(\vx^{i,a})\big)\le\keep\,\psid(v_b|v_a)\le\keep\,\E'\psid\big(g(b,\cdot)\,|\,g(a,\cdot)\big).
\]
Given $\rmX=\vx$, letter $i$ of the output equals $b$ with probability $\keep+\frac{1-\keep}{|\sA|}=\keep/\keepst_t$, independently of the others. As $\psid\ge0$, the $i$th term of $\EnM_{\lambda_t}(g)$, conditionally on $\rmX=\vx$, is at least $\frac\keep{\keepst_t}\cdot\frac2{|\sA|}\sum_a\E'\psid(g(b,\cdot)|g(a,\cdot))$. Average over $\vx$ and add over $i$.
\end{proof}

\subsection{Proof of Proposition~\ref{prop:domination} (domination)}\label{app:alpha-domination}
We first establish the one-letter comparison for an arbitrary prior, and then tensorize it coordinate by coordinate to prove Proposition~\ref{prop:domination}.

\begin{lemma}[One-letter comparison]\label{lem:onebit}
Let $\xi$ be a random letter, and let $\rW$ be a noisy observation of it: given $\xi=a$, $\rW$ has the law $Q_a$. Suppose that $\chisq(Q_a\|Q_b)\le\strg$ for all $a\ne b$, where $0<\strg<\infty$. Let $\rW'$ be $\xi$ with probability $r$ and an independent uniform letter otherwise, with $r$ as in \eqref{eq:r}. Then for every law $\pi$ of $\xi$ and every function $\phi$ on $\sA$,
\[
\E\,\Var(\phi(\xi)\mid\rW)\ge\E\,\Var(\phi(\xi)\mid\rW').
\]
\end{lemma}

\begin{proof}[Proof of Lemma~\ref{lem:onebit}]
Write $\pi_a=\P(\xi=a)$ and $\gamma=(1-r)/r$. By \eqref{eq:r}, $r(1+\gamma)=1$ and $\gamma(1+\gamma)=1/\strg$. Shifting $\phi$ by a constant changes no conditional variance, so assume $\E[\phi(\xi)]=0$. By the law of total variance, the claim is
\begin{equation}\label{eq:onebit-claim}
\E\big[\E[\phi(\xi)\mid\rW]^2\big]\le\E\big[\E[\phi(\xi)\mid\rW']^2\big].
\end{equation}

\emph{Step 1: the right side is explicit.} The output $\rW'$ equals $b$ with probability $r\pi_b+\frac{1-r}{|\sA|}=r\,(\pi_b+\frac\gamma{|\sA|})$, and $\E[\phi(\xi)\indi{\rW'=b}]=r\,\pi_b\phi(b)$ since $\E[\phi(\xi)]=0$. Hence
\[
\E\big[\E[\phi(\xi)\mid\rW']^2\big]=r\sum_b\frac{(\pi_b\phi(b))^2}{\pi_b+\gamma/|\sA|}.
\]

\emph{Step 2: reduction to a bound on channel means.} Set $h(\rW)=\E[\phi(\xi)\mid\rW]$, taking a version bounded by $\max_a|\phi(a)|$. Because $\chisq(Q_a\|Q_b)\le\strg<\infty$ for all $a\ne b$, the laws $Q_a$ are mutually absolutely continuous (and share the null sets of the law of $\rW$), so $x_a=\E_{Q_a}[h]$ and $\Var_{Q_b}(h)$ are finite for every $a,b\in\sA$. By the tower property, $\E[h(\rW)]=\E[\phi(\xi)]=0$ and $\E[h(\rW)^2]=\E[\phi(\xi)h(\rW)]=\sum_a\pi_a\phi(a)\,x_a$. By the Cauchy--Schwarz inequality,
\[
\big(\E[h(\rW)^2]\big)^2=\Big(\sum_a\pi_a\phi(a)\,x_a\Big)^2\le\sum_a\frac{(\pi_a\phi(a))^2}{\pi_a+\gamma/|\sA|}\;\sum_a\Big(\pi_a+\frac\gamma{|\sA|}\Big)x_a^2 .
\]
If $\E[h(\rW)^2]=0$ then \eqref{eq:onebit-claim} is trivial; otherwise, by Step~1 it suffices to show
\begin{equation}\label{eq:onebit-means}
\sum_a\Big(\pi_a+\frac\gamma{|\sA|}\Big)x_a^2\le r\,\E[h(\rW)^2] .
\end{equation}

\emph{Step 3: the means are close.} For all $a\ne b$, $x_a-x_b=\E_{Q_b}[(\frac{\de Q_a}{\de Q_b}-1)(h-x_b)]$, so $(x_a-x_b)^2\le\strg\,\Var_{Q_b}(h)$ by Cauchy--Schwarz. Averaging over $b\sim\pi$ and uniformly over $a\in\sA$, the cross terms vanish since $\sum_b\pi_bx_b=\E[h(\rW)]=0$, giving
\begin{equation}\label{eq:one-letter-average}
\begin{split}
\frac1{|\sA|}\sum_ax_a^2+\sum_b\pi_bx_b^2&=\sum_b\pi_b\,\frac1{|\sA|}\sum_a(x_a-x_b)^2\\
&\le\frac{|\sA|-1}{|\sA|}\,\strg\,\E\,\Var(h(\rW)\mid\xi)\le\strg\,\E\,\Var(h(\rW)\mid\xi).
\end{split}
\end{equation}

\emph{Step 4: conclusion.} By the law of total variance, \eqref{eq:one-letter-average}, and $1/\strg=\gamma(1+\gamma)$,
\begin{align*}
\E[h(\rW)^2]&=\sum_b\pi_bx_b^2+\E\,\Var(h(\rW)\mid\xi)\\
&\ge\sum_b\pi_bx_b^2+\gamma(1+\gamma)\Big(\frac1{|\sA|}\sum_ax_a^2+\sum_b\pi_bx_b^2\Big)\\
&\ge(1+\gamma)\sum_a\Big(\pi_a+\frac\gamma{|\sA|}\Big)x_a^2 .
\end{align*}
Since $1+\gamma=1/r$, this is \eqref{eq:onebit-means}.
\end{proof}

\begin{proof}[Proof of Proposition~\ref{prop:domination}]
Replace the given channel by uniform noise with keep probability $r$ one coordinate at a time; by the law of total variance, it suffices that no step decreases the second moment of the posterior mean. At coordinate $i$, let $\rmW_{-i}$ be the outputs of the remaining coordinates and fix $\rmW_{-i}=\vw$. Put $\phi_\vw(a)=\E[g(\rmX)\mid\rX_i=a,\,\rmW_{-i}=\vw]$. Given $\rX_i$, the $i$th output $\rW_i$ is independent of $(\rmX_{-i},\rmW_{-i})$, so $\E[g(\rmX)\mid\rW_i,\rmW_{-i}=\vw]=\E[\phi_\vw(\rX_i)\mid\rW_i,\rmW_{-i}=\vw]$. Neither the conditional prior $\Law(\rX_i\mid\rmW_{-i}=\vw)$ nor $\phi_\vw$ depends on the channel at $i$, so Lemma~\ref{lem:onebit} ensures that replacing coordinate $i$ does not increase $\E\,\Var(\phi_\vw(\rX_i)\mid\rW_i,\rmW_{-i}=\vw)$, and hence does not decrease $\E[\E[g(\rmX)\mid\rW_i,\rmW_{-i}=\vw]^2]$. Averaging over $\vw$ and iterating over $i=1,\dots,d$ yields \eqref{eq:main-compare}.
\end{proof}

%%%%%%%%%%%%%%%%%%%%%%%%%%%%%%%%%%%%%%%%%%%%%%
%% Contraction and Gaussian constants
%%%%%%%%%%%%%%%%%%%%%%%%%%%%%%%%%%%%%%%%%%%%%%
\section{Entropy contraction and the Gaussian Poincar\'e inequality}\label{app:contraction-gauss}
\subsection{Proof of Theorem~\ref{thm:transfer} (entropy contraction)}\label{app:alpha-contraction}
\begin{lemma}[Posterior means contract]\label{lem:posterior-contraction}
Let $\lambda$ be a law on $\sS$, let $t_r>0$, and suppose $\Cgrad(\lambda_t)\le C_0<\infty$ for all $t\in(0,t_r]$ (for instance, $C_0=\Cgrad(\lambda)+\kk$ by Proposition~\ref{prop:survival}\ref{it:surv-lsi}). Put $I=t_r/C_0$ and $p_0=2/(2-e^{-I})$. Then $\|\cexp_{t_r} g\|_{L^2(\lambda_{t_r})}\le\|g\|_{L^{p_0}(\lambda)}$ for every $g$ on $\sS$.
\end{lemma}
\begin{proof}[Proof of Lemma~\ref{lem:posterior-contraction}]
Let $g>0$ first.

\emph{Step 1: evolution of the posterior mean.} Let $\xi_t=(g\lambda)P_t$. By Bayes' rule $u_t:=\cexp_tg=\xi_t/\lambda_t$ for $t>0$. For $F(t,p)=\lambda_t(u_t^p)$ and fixed $p$, \eqref{eq:M-derivative} with $\varphi(s)=s^p$ reads
\[
\partial_tF(t,p)=-\frac2{|\sA|}\sum_{\vy,j}\lambda_t(\vy)\big[u^p+(p-1)v^p-p\,u\,v^{p-1}\big],\qquad u=u_t(\vy),\ v=u_t(\vy^j).
\]

\emph{Step 2: a pointwise inequality.} For $1<p\le2$ and $u,v>0$ we claim
\begin{equation}\label{eq:pointwise}
u^p+(p-1)v^p-p\,u\,v^{p-1}\ge(p-1)\big(u^{p/2}-v^{p/2}\big)^2.
\end{equation}
The difference of the two sides is $(2-p)u^p+2(p-1)(uv)^{p/2}-p\,u\,v^{p-1}$. The weights $\frac{2-p}p$ and $\frac{2(p-1)}p$ add up to one, so the weighted AM--GM inequality gives
\[
\frac{2-p}p\,u^p+\frac{2(p-1)}p(uv)^{p/2}\ge(u^p)^{\frac{2-p}p}\big((uv)^{p/2}\big)^{\frac{2(p-1)}p}=u\,v^{p-1},
\]
which proves \eqref{eq:pointwise}. With Step 1,
\begin{equation}\label{eq:F-decay}
\partial_tF(t,p)\le-(p-1)\,\En_{\lambda_t}\big(u_t^{p/2}\big).
\end{equation}

\emph{Step 3: a time-dependent exponent.} Let $p(\cdot)$ solve
\begin{equation}\label{eq:p-ode}
p'=\frac{p(p-1)}{C_0},\qquad p(t_r)=2.
\end{equation}
Then $\frac{\de}{\de t}\log(1-\frac1p)=\frac{p'}{p(p-1)}=\frac1{C_0}$, so $1-\frac1{p(t)}=\frac12 e^{-(t_r-t)/C_0}$, and $p$ increases from $p(0)=p_0\in(1,2)$ to $2$. Let $N(t)=F(t,p(t))$. Since $\partial_pF=\lambda_t[u_t^p\log u_t]$,
\begin{align*}
\frac{\de}{\de t}\log\|u_t\|_{L^{p(t)}(\lambda_t)}
&=\frac{\de}{\de t}\Big[\frac1p\log N\Big]
=\frac{p'}{p^2N}\Ent_{\lambda_t}(u_t^p)+\frac{\partial_tF}{pN}\\
&\le\frac{\En_{\lambda_t}(u_t^{p/2})}{pN}\Big(\frac{p'C_0}p-(p-1)\Big)=0,
\end{align*}
by $\Ent_{\lambda_t}(u_t^p)\le C_0\,\En_{\lambda_t}(u_t^{p/2})$, \eqref{eq:F-decay}, and \eqref{eq:p-ode}.

\emph{Step 4: integrate.} Integrating over $[\epsilon,t_r]$ gives
$\|u_{t_r}\|_{L^2(\lambda_{t_r})}\le\|u_\epsilon\|_{L^{p(\epsilon)}(\lambda_\epsilon)}$. Let
$\epsilon\downarrow0$. If $\lambda(\vy)>0$, then $\lambda_\epsilon(\vy)\to\lambda(\vy)$ and
$u_\epsilon(\vy)\to g(\vy)$. If $\lambda(\vy)=0$, then $\lambda_\epsilon(\vy)\to0$ and
$0\le u_\epsilon(\vy)\le\max g$. So the right side tends to $\|g\|_{L^{p_0}(\lambda)}$. For
general $g$ use $|\cexp_{t_r} g|\le \cexp_{t_r}(|g|+\epsilon')$ and let $\epsilon'\downarrow0$.
\end{proof}

The argument is a jump-process analogue of hypercontractivity under simultaneous heat flow
\citep[Section~3]{KV}.

For a pair $(\rmX,\rmY)$ let $\lambda$ be the law of $\rmX$ and $P_\lambda$ the law of $\rmY$, and put
\[
\cexp g=\E[g(\rmX)\mid \rmY],\qquad \cexp^*f=\E[f(\rmY)\mid \rmX].
\]
These operators are adjoint: $\lambda[(\cexp^*f)\,g]=\E[f(\rmY)g(\rmX)]=P_\lambda[f\,\cexp g]$.

\begin{lemma}[Duality]\label{lem:duality}
If $\|\cexp g\|_{L^2(P_\lambda)}\le\|g\|_{L^p(\lambda)}$ for all $g\ge0$ and some $1\le p<2$, then
\[
\Ent_\lambda(\cexp^*f)\le\tfrac p2\,\Ent_{P_\lambda}(f)\qquad\text{for all }f\ge0\text{ with }
\Ent_{P_\lambda}(f)<\infty.
\]
\end{lemma}

\begin{proof}[Proof of Lemma~\ref{lem:duality}]
By homogeneity (the case $P_\lambda f=0$ is trivial), assume $P_\lambda f=1$, so $\lambda \cexp^*f=1$. Let $\varphi$ be a function on $\sS$ with
$\lambda e^\varphi\le1$. We compute
\begin{align*}
P_\lambda\exp\Big(\frac2p\cexp\varphi\Big)
&=P_\lambda\Big[\exp\Big(\cexp\frac\varphi p\Big)^2\Big]
\le P_\lambda\Big[\big(\cexp e^{\varphi/p}\big)^2\Big] &&\text{(conditional Jensen)}\\
&\le\big\|e^{\varphi/p}\big\|_{L^p(\lambda)}^2=(\lambda e^\varphi)^{2/p}\le1.
&&\text{(hypothesis)}
\end{align*}
So $\varphi_1=\frac2p\cexp\varphi$ is admissible in Lemma~\ref{lem:entropy-facts}\ref{it:var}, and
\[
\lambda[(\cexp^*f)\,\varphi]=P_\lambda[f\,\cexp\varphi]=\frac p2\,P_\lambda[f\varphi_1]\le\frac p2\,\Ent_{P_\lambda}(f).
\]
Take the supremum over $\varphi$ and use Lemma~\ref{lem:entropy-facts}\ref{it:var} for $\lambda$
and $\cexp^*f$.
\end{proof}

\begin{proof}[Proof of Theorem~\ref{thm:transfer}]
\emph{Step 1: contraction.} Set $C_0=\Cgrad(\lambda)+\kk$, $t_r=-\frac12\log r$, and $I=t_r/C_0$. By Proposition~\ref{prop:domination} and Lemma~\ref{lem:posterior-contraction} (with Proposition~\ref{prop:survival}\ref{it:surv-lsi}),
\[
\|\E[g(\rmX)\mid \rmY]\|_2\le\|\cexp_{t_r} g\|_{L^2(\lambda_{t_r})}\le\|g\|_{L^{p_0}(\lambda)},\qquad
p_0=\frac2{2-e^{-I}}.
\]
Lemma~\ref{lem:duality} with $p=p_0$ gives \eqref{eq:contraction} with $\contr=p_0/2=1/(2-e^{-I})$.

\emph{Step 2: factorization and explicit bound.} By the chain rule and \eqref{eq:contraction}, $(1-\contr)\Ent(f(\rmY))\le\E[\Ent(f(\rmY)\mid \rmX)]$, which is \eqref{eq:factorization} with
\[
\K=\frac1{1-\contr}=1+\frac1{1-e^{-I}}=2+\frac1{e^I-1}\le2+\frac1I=2+\frac{C_0}{t_r}.
\]
With $\gamma=(1-r)/r$, we have $t_r=\frac12\log(1+\gamma)$ and $\gamma(1+\gamma)=1/\strg$. Since $\log(1+\gamma)\ge\gamma/(1+\gamma)$,
\[
\frac1{2t_r}=\frac1{\log(1+\gamma)}\le1+\frac1\gamma=1+\strg\,(1+\gamma)=1+\strg+\frac1{1+\gamma}\le \strg+2 .
\]
Hence $\K\le2+2(\strg+2)(\Cgrad(\lambda)+\kk)$.
\end{proof}

\subsection{Proof of Proposition~\ref{prop:poincare-noisy} (Poincar\'e constant under Gaussian noise)}\label{app:poincare-noisy}
For the Poincar\'e constant one can condition directly on the clean sequence, as \citet{GMP} do. The bound involves the function
\begin{equation}\label{eq:Thf}
\Thf(z)=\sum_{k\ge1}\frac{z^k}{k\cdot k!}\le e^z-1\qquad(z\ge0).
\end{equation}

\begin{proposition}[Poincar\'e inequality for noisy discrete data]\label{prop:poincare-noisy}
Let $\lambda$ be a law on $\sS$ with $\CgradP(\lambda)<\infty$, let $\sigma>0$, and let $q$ be the law of $(\vv_{\rX_i}+\sigma \rmG_i)_{i\le d}$ with $\rmX\sim\lambda$. Then for every smooth compactly supported function $f$
\[
\Var_q(f)\le\sigma^2\Big[1+\frac{2(|\sA|-1)}{|\sA|}\,\Thf\big(\Rmax^2/\sigma^2\big)\,\CgradP(\lambda)\Big]\,\E_q|\nabla f|^2 .
\]
In particular, $\CP(q)\le\sigma^2+2.64\,\Rmax^2\,\CgradP(\lambda)$ for every $\sigma\ge\Rmax$.
\end{proposition}

\begin{proof}[Proof of Proposition~\ref{prop:poincare-noisy}]
By Lemma~\ref{lem:test-functions} it is enough to consider a smooth function $f$ on $\R^{dm}$ with compact support. Write $\vv_\vx=(\vv_{\evx_i})_{i\le d}$, let $\rmG$ be a standard Gaussian vector in $\R^{dm}$ with the blocks $\rmG_i\in\R^m$, and put $F(\vx,\vg)=f(\vv_\vx+\sigma \vg)$ and $u(\vx)=\E F(\vx,\rmG)$. Conditioning on $\rmX$,
\[
\Var_q(f)=\E\big[\Var(F(\rmX,\rmG)\mid \rmX)\big]+\Var_\lambda(u)\le\sigma^2\,\E_q|\nabla f|^2+\CgradP(\lambda)\,\En_\lambda(u),
\]
by the Gaussian Poincar\'e inequality for $\vg\mapsto F(\vx,\vg)$, whose gradient is $\sigma\nabla f(\vv_\vx+\sigma \vg)$, and by \eqref{eq:grad}.

\emph{One replacement.} Fix $\vx$, a coordinate $i$ and a letter $a\ne \evx_i$, and let $\vw=(\vv_a-\vv_{\evx_i})/\sigma\in\R^m$, so that $|\vw|^2\le \Rmax^2/\sigma^2$. Let $\phi(\vg_i)$ be the mean of $F(\vx,\vg)$ over the blocks $\vg_j$, $j\ne i$. Then $u(\vx)=\E\phi(\rmG_i)$ and $u(\vx^{i,a})=\E\phi(\rmG_i+\vw)$.
The density of the law of $\rmG_i+\vw$ with respect to that of $\rmG_i$ is $\varrho_\vw(\vg)=e^{\vw\cdot \vg-|\vw|^2/2}$, so
\[
u(\vx^{i,a})-u(\vx)=\E\big[\phi(\rmG_i)\,(\varrho_\vw(\rmG_i)-1)\big].
\]
Let $\Pi_k$ be the orthogonal projection of $L^2$ of the standard Gaussian law on $\R^m$ onto the Hermite polynomials of degree $k$. The generating function of the Hermite polynomials gives $\|\Pi_k\varrho_\vw\|^2=|\vw|^{2k}/k!$, and $\E|\nabla\phi|^2=\sum_{k\ge1}k\,\|\Pi_k\phi\|^2$.
By the Cauchy--Schwarz inequality,
\begin{align*}
\big(u(\vx^{i,a})-u(\vx)\big)^2&=\Big(\sum_{k\ge1}\langle\Pi_k\phi,\Pi_k\varrho_\vw\rangle\Big)^2\le\sum_{k\ge1}k\,\|\Pi_k\phi\|^2\cdot\sum_{k\ge1}\frac{|\vw|^{2k}}{k\cdot k!}\\
&=\E|\nabla\phi(\rmG_i)|^2\,\Thf(|\vw|^2)\le \Thf\big(\Rmax^2/\sigma^2\big)\,\E\big|\nabla_{\vg_i}F(\vx,\rmG)\big|^2,
\end{align*}
where the last step uses that $\Thf$ increases, and Jensen's inequality for the mean over the other blocks.

\emph{The sum.} There are $|\sA|-1$ letters $a\ne \evx_i$, so
\begin{align*}
\En_\lambda(u)&\le\frac{2(|\sA|-1)}{|\sA|}\,\Thf\big(\Rmax^2/\sigma^2\big)\sum_i\E\big|\nabla_{\vg_i}F(\rmX,\rmG)\big|^2\\
&=\frac{2(|\sA|-1)}{|\sA|}\,\Thf\big(\Rmax^2/\sigma^2\big)\,\sigma^2\,\E_q|\nabla f|^2 .
\end{align*}
For $\sigma\ge\Rmax$, since $\Thf(z)/z$ increases on $(0,\infty)$, $\frac{2(|\sA|-1)}{|\sA|}\le2$, and $2\,\Thf(1)\le2.64$, we get $\sigma^2\cdot\frac{2(|\sA|-1)}{|\sA|}\,\Thf(\Rmax^2/\sigma^2)\le2\Rmax^2\Thf(1)\le2.64\,\Rmax^2$.
\end{proof}

\end{document}